\pdftrailerid{}
\documentclass[10pt,twocolumn,letterpaper]{article}

\usepackage{preprint}
\usepackage{cuted}
\usepackage{caption}
\usepackage{graphicx}
\usepackage{booktabs}
\usepackage{multirow}
\usepackage{amsmath,amssymb}
\usepackage{xcolor}

\usepackage{microtype}
\usepackage{enumitem}
\graphicspath{{./figures/}}

\usepackage{pifont}
\usepackage{tabularx}
\usepackage{colortbl}
\definecolor{oursbg}{rgb}{0.90,0.94,0.99}
\usepackage{xspace}
\xspaceaddexceptions{\%}
\newcommand*{\clsSel}{C2 ensemble (FT ConvNeXt-T + C1)\xspace}
\newcommand*{\clsSelAP}{83.3\xspace}
\newcommand*{\clsSelAUROC}{94.9\xspace}

\newcommand*{\clsDiffCI}{[-1.3, +1.8]\xspace}
\newcommand*{\clsCTwoW}{0.3\xspace}

\newcommand*{\clsTies}{C1, ViT-S lattice, ViT-B lattice\xspace}

\newcommand*{\ioDetSel}{YOLO11n\xspace}
\newcommand*{\ioDetMap}{14.8\xspace}
\newcommand*{\ioDetMapFifty}{35.9\xspace}

\newcommand*{\pxDetSel}{YOLO11m\xspace}
\newcommand*{\pxDetMap}{14.1\xspace}
\newcommand*{\pxDetMapFifty}{26.7\xspace}

\newcommand*{\pxDetHead}{30.3\xspace}
\newcommand*{\pxDetMed}{19.1\xspace}
\newcommand*{\pxDetTail}{2.4\xspace}
\newcommand*{\pxDetTailN}{13\xspace}
\newcommand*{\pxDetSizeGain}{+2.8\xspace}
\newcommand*{\pxDetMedium}{14.1\xspace}
\newcommand*{\pxDetPlanned}{13.5\xspace}
\newcommand*{\pxDetPlannedSeeds}{2\xspace}
\newcommand*{\pxSegSel}{YOLO11s\xspace}
\newcommand*{\pxSegMap}{8.7\xspace}
\newcommand*{\pxSegMapFifty}{20.3\xspace}

\newcommand*{\pxSegHead}{23.7\xspace}
\newcommand*{\pxSegMed}{10.2\xspace}
\newcommand*{\pxSegTail}{1.0\xspace}

\newcommand*{\pxSegSizeGain}{+1.3\xspace}
\newcommand*{\pxSegMedium}{7.8\xspace}

\newcommand*{\leakAbsShort}{0.8\xspace}
\newcommand*{\leakRel}{7.9\xspace}
\newcommand*{\leakClean}{10.12\xspace}
\newcommand*{\leakLeaky}{10.92\xspace}
\newcommand*{\leakSeeds}{2\xspace}
\newcommand*{\ltwoLin}{87.0\xspace}
\newcommand*{\ltwoHash}{96.5\xspace}
\newcommand*{\ltwoN}{132\xspace}
\newcommand*{\ltwoGain}{9.4\xspace}

\newcommand*{\samSegMap}{6.6\xspace}
\newcommand*{\samSegYolo}{9.0\xspace}

\newcommand*{\dentexCoco}{37.9\xspace}
\newcommand*{\dentexDU}{40.5\xspace}
\newcommand*{\dentexGain}{+2.6\xspace}
\newcommand*{\dentexSeeds}{2\xspace}
\newcommand*{\dentexKept}{50\xspace}

\newcommand*{\dOneGain}{0.0\xspace}
\newcommand*{\nPxAttempts}{10\xspace}

\newcommand{\suppref}[1]{\cref{#1}}

\definecolor{linkblue}{rgb}{0.21,0.49,0.74}
\usepackage[pagebackref,breaklinks,colorlinks,allcolors=linkblue]{hyperref}

\newcommand{\name}{DentUnity\xspace}
\newcommand{\cmark}{\ding{51}}
\newcommand{\xmark}{\ding{55}}
\usepackage{placeins}
\newcommand{\mainref}[2]{\cref{#1}}

\title{\name: One Deduplicated Dataset to Train and Evaluate Dental\\ Classification, Detection and Segmentation}

\author{Hamza Jasim \quad Zangir Iklassov \quad Yutong Xie \quad Ian Reid\\
Mohamed bin Zayed University of Artificial Intelligence (MBZUAI), Abu Dhabi, UAE}

\begin{document}
\maketitle
\begin{strip}
\centering
\vspace{-6mm}
\includegraphics[width=\linewidth]{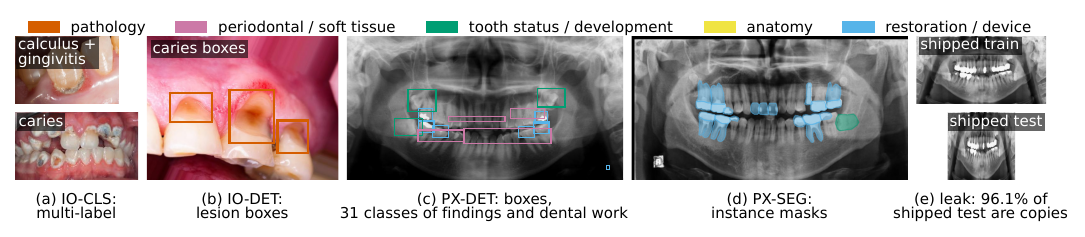}
\captionsetup{hypcap=false}
\captionof{figure}{\textbf{The four \name tasks under one taxonomy.} (a) IO-CLS multi-label photograph. (b) IO-DET lesion boxes. (c) PX-DET boxes over 31 classes. (d) PX-SEG instance masks. Colours mark the five clinical families. (e) A shipped panoramic test radiograph (bottom) and its training copy (top). No shown image has burned-in patient text, and no file name is used.}
\captionsetup{hypcap=true}
\label{fig:teaser}
\end{strip}

\begin{abstract}
Dental AI has no clean, multi-task dataset that can both train and evaluate models. Public
data are scattered over single-task releases, and their splits leak copies of test images
into training. We introduce \name, a unified dataset for training and evaluating dental
classification, detection and instance segmentation models on intraoral photographs and
panoramic radiographs. \name holds 10{,}456 distinct images with 64{,}226 annotations in
four tasks, mapped to one taxonomy of 36 clinical concepts, with ready-to-train splits in
standard formats. To our knowledge, it is the first dental dataset with one harmonised
taxonomy across tasks and modalities, and the first whose splits are drawn over copy
lineages jointly for every task, so no test image of any task has a detected copy in any task's
training data. We contribute (i) a unified multi-task training set and taxonomy, (ii)
copy-lineage-clean evaluation splits, (iii) a leakage audit of the source releases, and (iv)
reference models for every task, trained only on copy-lineage-disjoint splits. The audit shows why clean
splits matter: 96.1\% of the official panoramic test images are copies of training images,
28.5--91.0\% of the test images of a hash-deduplicated intraoral split still have a copy in
training, depending on how strictly copies are linked, and leaked splits inflate classification macro-AP by \ltwoGain points and detection mAP slightly
(+\leakAbsShort). Our reference models reach \clsSelAP macro-AP on classification,
significantly above fine-tuned networks alone, \ioDetMap and \pxDetMap mAP on intraoral and
panoramic detection, and \pxSegMap mask mAP on segmentation. As training data, \name points to a \dentexGain mAP gain on the external
DENTEX benchmark over standard pretraining (two seeds, 50 images). We release the build kit, splits, code and
baselines.\footnote{Code, build kit, splits and models: \url{https://github.com/Zangir/dentunity}}
\end{abstract}

\section{Introduction}
\label{sec:intro}
\begin{table*}[t]
\centering\footnotesize
\setlength{\tabcolsep}{4pt}
\caption{\textbf{Comparison with public dental image datasets.} Modality: P panoramic, I intraoral photograph, R other radiographs, C CBCT. Cls/Det/Inst: classification, detection and instance segmentation. Key as in \suppref{tab:app_survey}: \cmark{} stated, \xmark{} checked and not stated, -- not stated. Copy-free: \cmark{} audited across splits, $\pm$ duplicates removed within one source. Quotes for every cell: \suppref{tab:app_survey}.}
\label{tab:compare}
\begin{tabularx}{\textwidth}{l*{7}{>{\centering\arraybackslash}X}}
\toprule
Dataset & Modality & Images & Cls & Det & Inst & Classes & Lineage-disjoint \\
\midrule
DENTEX~\cite{hamamci2023dentex} & P & 1{,}005 & -- & \cmark & -- & 4 & \xmark \\
Tufts~\cite{panetta2021tufts} & P & 1{,}000 & \cmark & -- & -- & -- & -- \\
OdontoAI~\cite{silva2022odontoai} & P & 4{,}000 & -- & -- & \cmark & -- & $\pm$ \\
STS-Tooth (2D)~\cite{wang2025multi} & P+C & 4{,}000 & -- & -- & -- & -- & $\pm$ \\
Dual-labeled~\cite{zhou2024dual} & P & 5{,}000 & \cmark & -- & \cmark & 7 & \xmark \\
OralXrays-9~\cite{chen2025oralxrays} & P & 12{,}688 & -- & \cmark & -- & 9 & -- \\
AKUDENTAL~\cite{oz2026akudental} & P & 333 & -- & \cmark & \cmark & 35 & \xmark \\
AlphaDent~\cite{sosnin2025alphadent} & I & $>$1{,}200 & -- & -- & \cmark & 9 & \xmark \\
Intraoral caries~\cite{ahmed2025annotated} & I & 6{,}313 & -- & \cmark & -- & 2 & \xmark \\
COde~\cite{lv2026benchmark} & I+R & 58{,}056 & \cmark & -- & -- & 6 & $\pm$ \\
DinoDental~\cite{tang2026dinodental} & P+I & -- & \cmark & \cmark & \cmark & -- & \xmark \\
\midrule
\rowcolor{oursbg}\textbf{\name (ours)} & P+I & 10{,}456 & \cmark & \cmark & \cmark & 36 & \cmark \\
\bottomrule
\end{tabularx}
\end{table*}

Dentists read intraoral photographs and panoramic radiographs to find caries, periapical
lesions, bone loss and failing restorations, and each finding can be handed to a vision
model as an image label, a box or a mask. Public dental data have grown quickly, and a
recent review counts 49 dataset papers~\cite{zhou2025deep}. What is missing is a public
dataset on which one model can be trained for several dental tasks and then scored
without doubt about the split. Each release serves one task on one
modality~\cite{hamamci2023dentex,chen2025oralxrays,sosnin2025alphadent}.

The usual workaround is to pool what is public. Community uploads are merged and
re-shared on data platforms, and recent studies train or evaluate one model across several
public sets~\cite{nistelrooij2024combining,tang2026dinodental}. Two problems survive the
pooling. The first is fragmentation: each source keeps its own label names, format and
split, so a caries classifier, a caries detector and a caries segmenter cannot be compared
on one footing. The second is hidden copies. Community releases store one image several
times, as re-exports (the same radiograph saved again by the annotation tool), resized
versions and augmentations, and their splits put the copies on both sides. In the widely shared 31-class panoramic release, 96.1\% of the official test
images have a copy in the training split. In the intraoral release, 745 of the 1{,}373
detection images are byte-identical to classification images, and a hash-deduplicated
classification split still leaves 28.5\% of its test images with a training copy under strict
links (91.0\% including recall links)
(\cref{tab:audit}). Scores on such splits partly measure memory.

A dental dataset for training and evaluating multi-task models should therefore meet three
requirements. \textbf{(1) One taxonomy.} All tasks and modalities name a finding the same
way, whether it is a photograph label, a radiograph box or a mask. \textbf{(2) Copy-lineage-disjoint
evaluation.} No validation or test image of any task has a copy in the training data of any
task. \textbf{(3) Ready to train and rebuild.} Splits come in standard formats, and the
release respects the sources' terms and the patients' privacy. None of the eleven public
datasets in \cref{tab:compare} reports an audit of copies across its splits, and none
harmonises one label space across tasks and modalities.

We introduce \name, a dataset built to meet these requirements. It turns two widely shared
community releases into four tasks on two modalities: multi-label classification of
intraoral photographs (IO-CLS), intraoral lesion detection (IO-DET), 31-class panoramic
detection (PX-DET) and panoramic instance segmentation (PX-SEG). \name holds 10{,}456
distinct images with 64{,}226 annotations, mapped to 36 clinical concepts in five families.
A graph links every file to its exact, re-exported, resized and registered copies. Each
connected group of copies is a \emph{lineage}, and whole lineages are split jointly for all
tasks, so the splits are copy-lineage-disjoint: no evaluation image has a detected copy in
training. On these splits
we train and select models for every task under one frozen protocol, measure how much a
controlled leak inflates scores, and test \name as pretraining data on the external DENTEX
benchmark. Our contributions are (i) a unified multi-task training set and taxonomy, (ii)
copy-lineage-clean evaluation splits, (iii) a leakage audit of the source releases, and (iv)
reference models for every task, trained only on copy-lineage-disjoint splits. We release \name as an audit and split-manifest
framework: a build kit with splits, labels and code (\cref{sec:release}).

\section{Related work}
\label{sec:related}
\begin{figure*}[t]
\centering
\includegraphics[width=\linewidth]{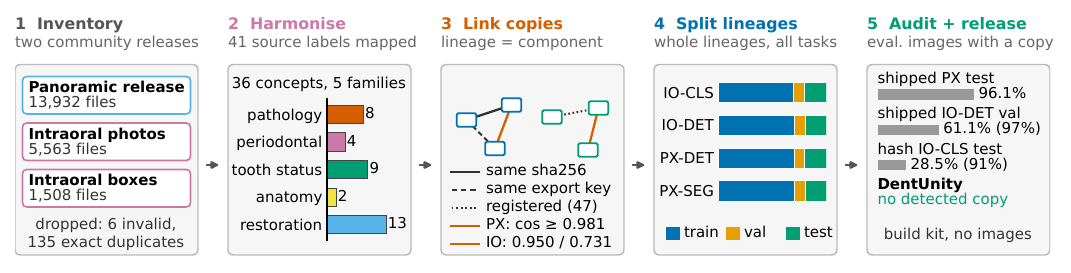}
\caption{\textbf{Construction of \name.} (1) \emph{Inventory}: files of the two releases, keyed by content hash, with invalid and duplicate files dropped. (2) \emph{Harmonise}: source labels mapped to 36 concepts, counted per clinical family. (3) \emph{Link copies}: four rules link files, and each connected component is a lineage. (4) \emph{Split lineages}: training, validation and test shares of the images of each task, with whole lineages assigned jointly for all tasks. (5) \emph{Audit}: share of evaluation images with a training copy in earlier splits (photographs: strict links, all links in brackets) and in \name, which is released as a build kit.}
\label{fig:pipeline}
\end{figure*}

We review dental datasets, the models built on them, and duplicates in evaluation data.

\paragraph{Dental image datasets.}
Early public sets cover one task on panoramic radiographs: tooth and anatomy segmentation in
Tufts~\cite{panetta2021tufts}, UFBA-UESC~\cite{silva2018automatic} and
OdontoAI~\cite{silva2022odontoai}, hierarchical diagnosis detection in
DENTEX~\cite{hamamci2023dentex}, and semi-supervised tooth segmentation in the STS
challenges~\cite{wang2024sts,wang2025miccai,wang2025multi}. Hospital collections then scaled
anomaly detection to thousands of radiographs, as in OralXrays-9~\cite{chen2025oralxrays} and
CariesXrays~\cite{chen2024cariesxrays}, and smaller sets added children's
panoramics~\cite{zhang2023children}, dual tooth-state labels~\cite{zhou2024dual}, multi-centre
data~\cite{li2024multi}, periapical lesions~\cite{do2024dataset} and tooth
instances~\cite{oz2026akudental}. Colour photographs are rarer:
AlphaDent~\cite{sosnin2025alphadent}, an annotated caries set~\cite{ahmed2025annotated}, oral
screening images~\cite{liu2024oral} and FDTooth~\cite{liu2025fdtooth}. Periapical
radiographs~\cite{zhou2025prad}, CBCT~\cite{cui2022ctooth,bolelli2024segmenting,bolelli2026multi}
and intraoral scans~\cite{benhamadou2023dteethseg} complete the picture. Every release has
its own label space, format and split, and none of the datasets we compare reports a check
for copies across its splits (\cref{tab:compare}). Reviews survey the
field~\cite{hwang2019overview,schwendicke2019convolutional,uribe2024publicly,mohammadrahimi2022deep}, and
\suppref{tab:app_survey} extends \cref{tab:compare} to every dataset we surveyed
(\suppref{sec:app_related}).

\paragraph{Models and multi-source benchmarks.}
Dental detectors and segmenters are usually trained per
dataset~\cite{lee2018detection,krois2019deep,ekert2019deep,tuzoff2019tooth,jader2018deep,cui2019toothnet,lian2020deep,hamamci2023diffusion}. Van Nistelrooij~\etal pool
OdontoAI masks with DENTEX diagnoses to train one panoramic model~\cite{nistelrooij2024combining}.
COde~\cite{lv2026benchmark}, MetaDent~\cite{li2026metadent} and panoramic VQA
benchmarks~\cite{hao2025towards,jha2026dentiask} evaluate vision-language models. The closest
work, DinoDental~\cite{tang2026dinodental}, benchmarks one frozen encoder for classification,
detection and instance segmentation on public panoramic and intraoral sets, keeping each
source's labels and its official or random split. Their scores cannot be compared across label
spaces, and on leaked splits they are not reliable. \name adds one taxonomy shared by every task
and splits drawn over copy lineages.

\paragraph{Unified label spaces.}
Composite datasets outside medicine merge label spaces, as MSeg does for semantic
segmentation~\cite{lambert2020mseg}, and multi-dataset detectors learn over several label sets
such as Objects365 and Open Images~\cite{wang2019towards,zhou2022simple,shao2019objects,kuznetsova2020open}. Large medical collections pool chest radiographs,
dermoscopy images or CT scans under one task each~\cite{irvin2019chexpert,wang2017chestx,tschandl2018ham,antonelli2022medical,wasserthal2023totalsegmentator,ji2022amos}.

\paragraph{Duplicates and leakage.}
Copies distort benchmarks outside dentistry too. CIFAR test images have near-copies in
training~\cite{barz2019we}, re-collected ImageNet test sets shift
rankings~\cite{recht2019imagenet,beyer2020we}, label errors destabilise test
sets~\cite{northcutt2021pervasive}, and leakage affects hundreds of papers across
fields~\cite{kapoor2023leakage,varoquaux2022machine}. Medical models exploit site and duplicate
shortcuts~\cite{zech2018variable,roberts2021common}, including slice-level MRI leaks~\cite{yagis2021effect}
and dermatology duplicates~\cite{abhishek2025investigating}. Copy-detection
descriptors~\cite{pizzi2022self,douze2021image} and pretrained
embeddings~\cite{truong2023benchmarking,abbas2023semdedup} can find such copies, and unified medical
collections~\cite{yang2023medmnist,woerner2024comprehensive,aydin2024medsegbench} keep one
split per source.

Building on this work, we document \name with a
datasheet~\cite{gebru2018datasheets,pushkarna2022data} (\suppref{sec:datasheet}) and model
cards~\cite{mitchell2019model} and measure what a
leaked split costs on dental tasks.

\section{The \name dataset}
\label{sec:dataset}

\name has four tasks on two modalities (\cref{fig:teaser}), built in the five stages of
\cref{fig:pipeline}, and doubles as a data-integrity benchmark for copies and label conflicts.

\subsection{Data collection and standardisation}
\label{sec:collect}
\begin{table*}[t]
\centering\footnotesize
\setlength{\tabcolsep}{4pt}
\caption{\textbf{Sources and tasks of \name.} Files as published, images after de-duplication, copy lineages, annotations (PX-SEG masks outline PX-DET objects and are not added to the total) and train / val / test images. IO-CLS (six condition folders) and IO-DET (a detection subset) come from one Kaggle page that states ``multiple hospitals and reputable dental websites'' as origin. PX-DET and PX-SEG share one Kaggle release of radiographs whose metadata names Roboflow, with no project. Upstream owners and consent are not documented, and no source gives patient IDs, so patients cannot be counted. $^\ast$Declared by the re-publisher. Per-class counts: \suppref{tab:app_pxclasses,tab:app_ioclasses}.}
\label{tab:sources}
\begin{tabularx}{\textwidth}{ll*{3}{>{\raggedleft\arraybackslash}X}r>{\raggedleft\arraybackslash}Xr}
\toprule
Task & Licence & Files & Images & Lineages & Annotations & Classes & Train / val / test \\
\midrule
IO-CLS & unknown & 5{,}563 & 3{,}899 & 520 & 4{,}307 labels & 6 & 2{,}697 / 394 / 808 \\
IO-DET & unknown & 1{,}508 & 1{,}373 & 318 & 3{,}129 boxes & 4 & 963 / 137 / 273 \\
PX-DET & Apache 2.0$^\ast$ & 13{,}932 & 5{,}929 & 5{,}253 & 56{,}790 boxes & 31 & 4{,}150 / 593 / 1{,}186 \\
PX-SEG &  &  & 5{,}297 & as PX-DET & 50{,}754 masks & 29 & 3{,}710 / 532 / 1{,}055 \\
\midrule
\rowcolor{oursbg}\textbf{\name} & & & 10{,}456 & & 64{,}226 & 36 & \\
\bottomrule
\end{tabularx}
\end{table*}

\paragraph{Sources.}
We collected two community releases that are widely re-shared on Kaggle, then
de-duplicated, cleaned and harmonised them (\cref{tab:sources}). The panoramic
release holds 13{,}932 radiograph files exported by an annotation tool, with boxes and
polygons for 31 classes of findings, tooth states, anatomy and dental work. The intraoral
release holds 5{,}563 colour photographs filed in six condition folders, plus a 4-class
detection subset of 1{,}508 labelled files. Neither release documents its upstream
sources, consent or a duplicate check (licence evidence: \suppref{sec:licence}; datasheet:
\suppref{sec:datasheet}). This version of \name unifies these two releases only and adds no
other data.

\paragraph{Inventory and filtering.}
Every file is identified by its sha256 hash, and by design the manifests are keyed by content,
never by file name, so no upstream file name enters the release. Panoramic images are stored once at 640 pixels on the long side, the input
size of every model. Three rules then remove unusable or redundant files: (1) six panoramic
files with out-of-bounds coordinates are dropped, leaving 13{,}926; (2) 135 exact duplicates
inside the detection subset are dropped, keeping the copy with the most boxes, which leaves
1{,}373 distinct images; (3) the augmented folders of the intraoral release are excluded
from the benchmark and used only to calibrate copy detection.

\paragraph{One taxonomy.}
Source labels name the same finding in different ways, so we map every label to one of 36
unified concepts. For example, the detection label ``Ulcer'' and the folder ``mouth ulcer''
both become \emph{mouth ulcer}, ``Fracture teeth'' becomes \emph{tooth fracture}, and
``TAD'' becomes \emph{temporary anchorage device}. The concepts form five clinical families:
pathology, periodontal and soft tissue, tooth status and development, anatomy, and
restorations and devices. Caries occurs in all three sources, and gingivitis, mouth ulcer and
tooth discoloration occur in both intraoral tasks. The intraoral folders overlap (392
files sit in two or more), so each distinct file is labelled with every folder that holds it,
and labels are never copied to near-duplicates. All labels are
inherited from the sources and mapped, not re-annotated. Copies expose their noise: 79 of the
101 exact-duplicate groups of the detection subset (78.2\%) carry conflicting boxes, a lower
bound on the label noise of the sources.

Pooling the sources gives 10{,}456 distinct images and 64{,}226 annotations, but the pool is
full of copies: the 13{,}926 usable panoramic files hold only 5{,}929 distinct radiographs, and
745 IO-DET images are IO-CLS photographs. A split drawn per task would leak, so we split over
copy lineages.

\subsection{Copy lineages and joint splits}
\label{sec:lineage}

\paragraph{Linking copies.}
Two files are linked when any of four rules fires: (1) identical sha256; (2) the same export
source key, the file stem before the random suffix the annotation tool appends; (3) one of 47
cross-stem copies confirmed by geometric registration while we built \name;
(4) an embedding edge. Embedding edges use the DINOv2 ViT-S/14~\cite{oquab2023dinov} class
token of the image plus that of its horizontal flip, and connect mutual nearest neighbours
above the 99.9th percentile of random-pair cosine similarity: 0.981 for radiographs and 0.950
for photographs. Photographs also get recall-oriented edges at 0.731, the 5th percentile of
the similarity between images and augmented copies of themselves. Connected components are
lineages.

\paragraph{Quality control of the graph.}
Look-alike radiographs of different patients can be merged, which only coarsens the split,
and a heavily edited copy can be missed, which would leak. Within each copy family we keep one canonical file, preferably the
full-resolution radiograph with polygon outlines (5{,}350 of 5{,}929 families), so a merge
never discards a distinct radiograph. Families are then split by merged lineage, which turns
5{,}929 families into 5{,}253 lineages. On a synthetic set with planted copies, the lineage
split leaves no test image with a planted copy in training, against 76.2\% for a random split. Every link
threshold is set from random pairs and known copies, never tuned by hand (\suppref{tab:app_linkqc}).

\paragraph{Joint splits.}
Whole lineages go to training, validation or test (70/10/20), placed by greedy iterative
stratification~\cite{sechidis2011stratification} so that rare labels reach every split. IO-CLS and IO-DET share one graph of
544 lineages and one split, and PX-DET and PX-SEG share radiographs and hence splits. The
7{,}997 re-exported panoramic files ship as optional training data that inherit the split of
their lineage, so using them never adds a copy of an evaluation image.

As a result, the splits are copy-lineage-disjoint: no validation or test image of any task has a
detected copy in the training data of any task (\suppref{fig:linkqc}). Splits follow copy lineages, not
patients: no source gives patient IDs, so undetected copies and different radiographs of one
patient can still cross splits.

\begin{figure*}[t]
\centering
\includegraphics[width=\linewidth]{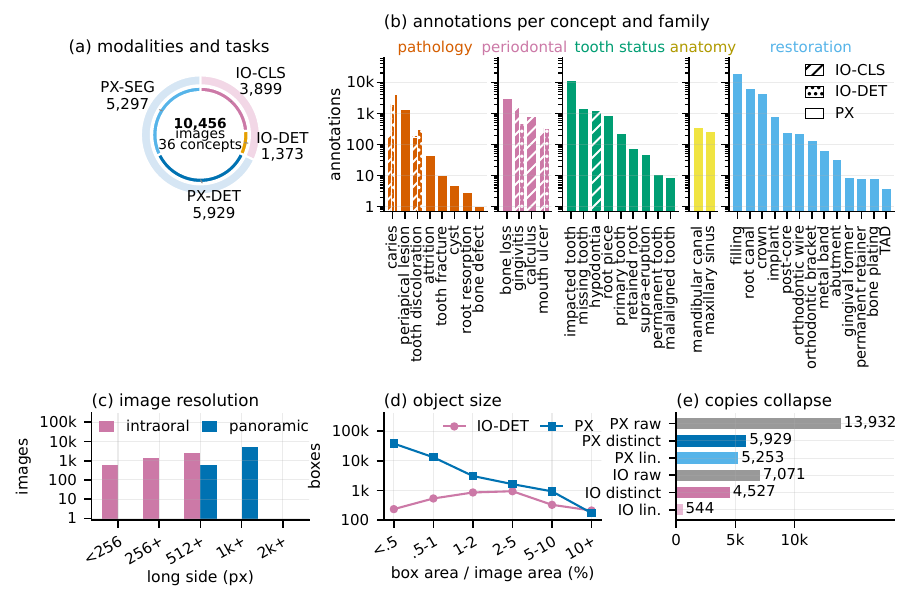}
\caption{\textbf{Overview of \name.} (a) Images per modality (outer ring) and task (inner ring). (b) Annotations per unified concept in the five clinical families, hatched by task (log scale). (c) Image resolution by modality. (d) Box size relative to the image. (e) Raw files, distinct images and lineages per modality.}
\label{fig:overview}
\end{figure*}

\subsection{Statistics and analysis}
\label{sec:stats}

\paragraph{Data scale.}
\Cref{tab:sources} lists the sources and tasks, and \cref{fig:overview}a summarises them:
16{,}498 task images over 10{,}456 distinct images. Lineage counts matter most for intraoral
evaluation: the 808 IO-CLS test images come from only 153 lineages and the 273 IO-DET test
images from 72, so IO-CLS intervals resample lineages, not images. \name
is not the largest dental collection, but to our knowledge it is the only dataset in \cref{tab:compare} with one
taxonomy across four tasks and two modalities and copy-lineage-disjoint splits.

\paragraph{Diversity and distributions.}
The 36 concepts cover all five families (\cref{fig:overview}b). Panoramic classes range from 1 instance (bone defect) to 20{,}391
(filling), and 28 of the 31 PX-DET classes occur in test; the other three have at most 8 boxes. Intraoral photographs have a long side below 1{,}024 pixels, while
5{,}350 radiographs are 1{,}615 pixels wide (\cref{fig:overview}c). Panoramic objects are small
and dense: 95.2\% of PX boxes cover less than 2\% of the image, against 52.3\% of IO-DET boxes
(\cref{fig:overview}d), with a median of 8 boxes per radiograph.
De-duplication and linking shrink each modality by more than half (\cref{fig:overview}e).

\begin{table}[t]
\centering\small
\setlength{\tabcolsep}{3pt}
\caption{\textbf{Split audit.} Share of evaluation images whose copy lineage also occurs in the training data. All: every link rule; strict: no recall edges (photographs) and no embedding edges (radiographs).}
\label{tab:audit}
\resizebox{\columnwidth}{!}{%
\begin{tabular}{llrr}
\toprule
Split & Comparison & All & Strict \\
\midrule
Shipped panoramic split & test vs train & 96.1\% & 96.1\% \\
Shipped panoramic split & val vs train & 54.2\% & 43.3\% \\
Shipped IO-DET split & val vs train & 97.2\% & 61.1\% \\
Hash-deduplicated IO-CLS split & test vs train & 91.0\% & 28.5\% \\
Per-task splits, cross-task & IO-DET val vs IO-CLS train & 63.9\% & 63.9\% \\
Per-task splits, cross-task & IO-CLS test vs IO-DET train & 49.9\% & 23.8\% \\
\midrule
\rowcolor{oursbg}\name, every task & val/test vs any train & none & none \\
\bottomrule
\end{tabular}}
\end{table}

\paragraph{Split quality.}
We audit the shipped and earlier splits with our final lineages (\cref{tab:audit}). The shipped
panoramic split places training copies in 96.1\% of its test images, from export keys alone. For
photographs, strict links give a lower bound and recall links an upper bound that may chain
look-alikes (largest lineage 19 vs 1{,}789 images): 61.1\% of the shipped IO-DET validation images
have a training copy under strict links (97.2\% with recall links).
Per-task intraoral splits also leak into each other. The link thresholds separate copies
from random pairs (\suppref{fig:linkqc}): 0.08\% of random radiograph pairs reach 0.981, while 99.1\% of re-export
pairs do. We therefore replace every shipped split, and confine re-exports to the training
side of their lineage.

\paragraph{Release.}
\label{sec:release}
We release \name as an audit and split-manifest framework, not as images: download scripts
for the two upstream pages, sha256 manifests keyed by content, and the unified labels, splits and
lineage ids. Code, result files and the build kit (manifests, splits, labels) are available at
\url{https://github.com/Zangir/dentunity}. Users rebuild the exact dataset from the
upstream pages and verify it against the manifests (\suppref{sec:supp_build}). We do not re-host images, because 2{,}774 of the 13{,}932 panoramic
file names (19.9\%) contain apparent personal-name tokens and neither source documents a clear
upstream licence (\suppref{tab:licence}).

\section{Reference models for every task}
\label{sec:models}

\subsection{Model design}
We evaluate \name with state-of-the-art foundation models, DINOv2 read-outs~\cite{oquab2023dinov},
zero-shot CLIP~\cite{radford2021learning} and SAM~\cite{kirillov2023segment}, and with widely used
YOLO11 detectors~\cite{khanam2024yolov}, although transformer detectors such as RT-DETR were reported
to beat the YOLO detectors of their time~\cite{zhao2023detrs}. Our reference models are baselines,
not the state of the art, trained on a single GPU with 16\,GB of memory (20--40 passes for the
detectors, one or two seeds); stronger models are future work, as the paper's contribution is the
audit, the splits and the build kit. Intraoral classification uses frozen-encoder read-outs and
fine-tuned networks, combined in candidates declared before any test run, and the dense tasks use
YOLO11 detectors and segmenters configured on validation from a fixed set of attempts.

Model size is set by compute. YOLO11s at 640 pixels is the largest detector that fits the
GPU memory at the planned batch of 8, so it is the main dense model, with YOLO11n as a
smaller reference and YOLO11m, at batch 4, as a larger candidate. For IO-CLS we read out
frozen DINOv2 ViT-S/14 and ViT-B/14~\cite{oquab2023dinov} and an ImageNet
ConvNeXt-T~\cite{liu2022convnet} in three ways: the last-layer class token, the DINOv2
linear-evaluation descriptor, and a \emph{full-depth lattice}, the pooled tokens of every
layer concatenated, in the spirit of~\cite{evci2022head}. Each is followed by one logistic
regression per label. We also
fine-tune ConvNeXt-T and ViT-S/14. Two candidates were declared in advance: a multi-encoder
lattice that concatenates the three lattices (C1), and a validation-weighted ensemble of
fine-tuned ConvNeXt-T with C1 (C2). For PX-DET we also declared a data recipe, D1, which adds
the re-exported copies of \emph{training} radiographs at equal compute. DINOv2 was reported to
give frozen features that surpass earlier general-purpose ones~\cite{oquab2023dinov} and ConvNeXt
to compete with vision transformers~\cite{liu2022convnet}, while the closest dental benchmark
uses the successor DINOv3~\cite{tang2026dinodental}.

\subsection{Experiment configuration}
\label{sec:protocol}
\begin{table*}[t]
\centering\small
\setlength{\tabcolsep}{4.5pt}
\caption{\textbf{Detection and segmentation on the copy-lineage-disjoint test splits} (COCO mAP, \%, classes present in test). Bold: best mean. Two-seed mAP$_{50:95}$ cells: mean [min, max]; mAP$_{50}$: mean (all runs: \suppref{tab:app_runs}). --: not trained for this task. $^\ast$One seed (run stopped). $^\dagger$One seed, as planned. $^\circ$One seed: not selected on validation (\cref{sec:protocol}). + SAM: YOLO11s boxes with box-prompted SAM ViT-B masks~\cite{kirillov2023segment}.}
\label{tab:det}
\begin{tabular}{lcccccc}
\toprule
 & \multicolumn{2}{c}{IO-DET (box)} & \multicolumn{2}{c}{PX-DET (box)} & \multicolumn{2}{c}{PX-SEG (mask)} \\
\cmidrule(lr){2-3}\cmidrule(lr){4-5}\cmidrule(lr){6-7}
Model & mAP$_{50:95}$ & mAP$_{50}$ & mAP$_{50:95}$ & mAP$_{50}$ & mAP$_{50:95}$ & mAP$_{50}$ \\
\midrule
YOLO11n & 14.8\,{\scriptsize[14.4, 15.1]} & 35.9 & 10.7$^\dagger$ & 20.7$^\dagger$ & 7.4$^\dagger$ & 17.1$^\dagger$ \\
YOLO11s & \textbf{14.9}\,{\scriptsize[14.5, 15.3]} & \textbf{36.8} & 13.5\,{\scriptsize[13.4, 13.5]} & 25.5 & \textbf{8.7}\,{\scriptsize[8.4, 9.0]} & \textbf{20.3} \\
YOLO11m & -- & -- & \textbf{14.1}\,{\scriptsize[14.0, 14.3]} & \textbf{26.7} & 7.8$^\circ$ & 18.8$^\circ$ \\
YOLO11s boxes + SAM & -- & -- & -- & -- & 6.6$^\ast$ & 16.4$^\ast$ \\
\bottomrule
\end{tabular}
\end{table*}

\paragraph{Protocol and selection.}
We froze the plan, including models, schedules, metrics and the rule for a winner, before any
test evaluation, and logged every later change as a dated amendment. All choices use the
validation split, and each final model is tested once. RT-DETR-l~\cite{zhao2023detrs} was planned for PX-DET but exceeded the memory cap and was
not run. YOLO11m was added by an amendment made after the YOLO11s
test scores were known, as were two training-free references: zero-shot CLIP-family
prompts for IO-CLS and box-prompted SAM~\cite{kirillov2023segment} masks for PX-SEG, each chosen
on validation and tested once. The YOLO11m second seed is trained only when its first seed beats YOLO11s
seed 0 on validation, and every attempt is reported (\suppref{tab:supp_attempts};
\nPxAttempts panoramic attempts). The family with the best validation score is the
task's selected model.

\paragraph{Training setting.}
Dense models start from COCO weights and train at 640 pixels: 40 full passes for IO-DET and 20
for PX-DET and PX-SEG, with batch 8 or smaller where memory requires,
and the checkpoint with the best validation fitness. Read-outs choose their regularisation on
validation, and fine-tuned classifiers keep the epoch with the best validation macro-AP
(details in \suppref{sec:training}).

\subsection{Evaluation data}
\label{sec:evaldata}

\paragraph{Evaluation data and metrics.}
In-distribution evaluation uses the copy-lineage-disjoint test splits of \cref{tab:sources}. For external evaluation we use
DENTEX~\cite{hamamci2023dentex} (three institutions, four diagnosis classes), training on its 705
official training images and evaluating on its official validation images, because its released
test labels follow a different clinical scheme (\suppref{sec:supp_dentex}). IO-CLS uses macro average precision over
the six labels (macro-AP) with macro-AUROC as a secondary metric, and the dense tasks use COCO
mAP$_{50:95}$ and mAP$_{50}$ over the classes present in test~\cite{lin2014microsoft,maierhein2024metrics}.

\section{Results}
\label{sec:results}

\begin{table}[t]
\centering\small
\setlength{\tabcolsep}{1.5pt}
\caption{\textbf{IO-CLS read-outs and models} (test macro-AP and macro-AUROC in \%, with 95\% intervals from a bootstrap over test lineages). Bold: best macro-AP, the primary metric. Read-outs with more than 1{,}024 features (lattices, linear eval) use a 1{,}024-d PCA; feature sizes and every seed are in \suppref{tab:app_cls_full}. Zero-shot: model and prompts chosen on validation, no training.}
\label{tab:cls}
\begin{tabular*}{\columnwidth}{@{\extracolsep{\fill}}lccc}
\toprule
Model & macro-AP & 95\% CI & AUROC \\
\midrule
\multicolumn{4}{l}{\textit{Frozen encoder, logistic read-out per label}} \\
ViT-B/14, last layer & 69.3 & [63.3, 77.7] & 90.8 \\
ViT-B/14, linear eval & 78.9 & [71.9, 85.9] & 93.4 \\
ViT-B/14, full-depth lattice & 81.4 & [74.7, 88.1] & 95.0 \\
ViT-S/14, full-depth lattice & 82.3 & [75.4, 88.9] & 94.7 \\
ConvNeXt-T, full-depth lattice & 79.9 & [72.8, 86.3] & 94.3 \\
\midrule\multicolumn{4}{l}{\textit{Fine-tuned (seed-averaged probabilities)}} \\
ConvNeXt-T & 78.2 & [71.2, 85.5] & 94.4 \\
DINOv2 ViT-S/14 & 71.3 & [64.7, 79.9] & 92.5 \\
\midrule\multicolumn{4}{l}{\textit{Candidates declared in advance}} \\
C1: multi-encoder lattice & 83.1 & [76.3, 89.6] & 94.4 \\
C2: FT ConvNeXt-T + C1 & \textbf{83.3} & [76.3, 90.1] & 94.9 \\
\midrule\multicolumn{4}{l}{\textit{Zero-shot vision-language, no training}} \\
CLIP ViT-B/16~\cite{radford2021learning} & 21.0 & [19.1, 23.9] & 43.4 \\
\bottomrule
\end{tabular*}
\end{table}

\subsection{Main results}
\label{sec:main}

\paragraph{Classification and dense tasks.}
\Cref{tab:cls,tab:det} report every model on the copy-lineage-disjoint test splits with one evaluator. On IO-CLS the model selected on validation is the
\clsSel, with \clsSelAP macro-AP and \clsSelAUROC macro-AUROC, significantly above the
fine-tuned ConvNeXt-T alone (paired interval [1.2, 8.6], \suppref{tab:app_cls_paired}). Depth of read-out explains most of
the spread among frozen encoders: the full-depth lattice improves on the last-layer probe of the
same encoder by 16.3 macro-AP for ViT-S/14 (paired 95\% interval [11.2, 19.9]), 12.1 for ViT-B/14
[6.3, 16.2] and 6.2 for ConvNeXt-T [2.8, 9.0]. Without training, the zero-shot
reference chosen on validation, CLIP ViT-B/16 with label prompts, reaches only 21.0 macro-AP
against 17.6 for a constant score. On the dense tasks the selected
families reach \ioDetMap mAP$_{50:95}$ on IO-DET, \pxDetMap on PX-DET with the post-plan YOLO11m
(planned YOLO11s: \pxDetPlanned, \pxDetPlannedSeeds{} seeds) and \pxSegMap mask mAP$_{50:95}$ on PX-SEG (all results: \suppref{sec:app_results}). Box-prompted SAM masks on the
same YOLO11s boxes score lower (validation 8.8 vs 11.7, seed-0 test \samSegMap vs \samSegYolo;
run stopped before seed 1).

\begin{figure*}[t]
\centering
\includegraphics[width=\linewidth]{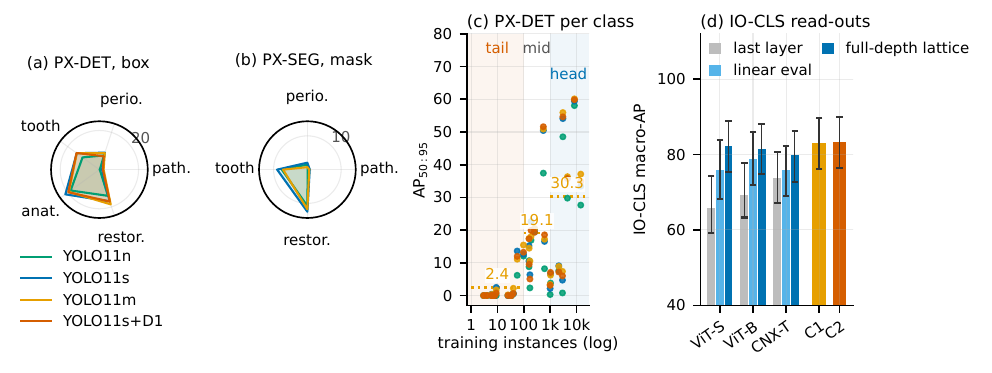}
\caption{\textbf{Results by clinical family, class frequency and read-out.} (a) PX-DET box and (b) PX-SEG mask AP$_{50:95}$ per clinical family present in test (path., perio., tooth, anat., restor.: the five families), for each model. (c) PX-DET AP$_{50:95}$ per class against training instances, with bin means of the selected PX-DET model (\pxDetSel). (d) IO-CLS macro-AP of three read-outs per encoder and of the two declared candidates, with 95\% intervals.}
\label{fig:analysis}
\end{figure*}

\paragraph{Breakdown.}
\Cref{fig:analysis} splits these scores. Across clinical families (a, b), anatomy and restorations score
highest and pathologies lowest for every model. Per class (c), the selected
PX-DET model reaches \pxDetHead mAP$_{50:95}$ on head classes with at least 1{,}000 training
instances, \pxDetMed on medium classes and \pxDetTail on the \pxDetTailN tail classes with fewer
than 100 instances present in test. PX-SEG shows the same pattern (\pxSegHead, \pxSegMed and
\pxSegTail), so the low overall mAP comes mostly from the tail and possibly from inherited
label noise. Caries and periapical lesions stay low despite 2{,}918 and 995 training boxes, and
masks score below boxes for nearly every class (\suppref{tab:app_pxdet_ap,tab:app_pxseg_ap}).

\begin{figure*}[t]
\centering
\includegraphics[width=\linewidth]{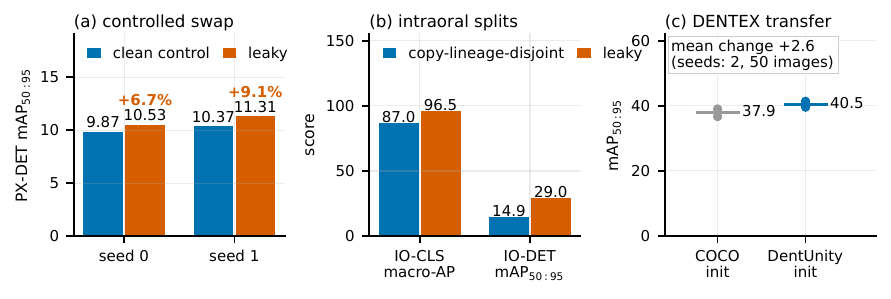}
\caption{\textbf{What leaked splits and \name pretraining change.} (a) PX-DET mAP$_{50:95}$ with a copy-lineage-disjoint training split and with copies of test images swapped in, per seed. (b) The same frozen read-out (IO-CLS) and recipe (IO-DET) trained on a leaky and on our copy-lineage-disjoint split; the IO-DET bars use different evaluation images and are shown for scale. Differences are computed from unrounded scores. (c) DENTEX mAP$_{50:95}$ after COCO or \name initialisation, per seed.}
\label{fig:leak}
\end{figure*}

\paragraph{Tiers, not winners.}
The intraoral results form tiers of statistically tied entries rather than a single winner: on
IO-CLS the selected \clsSel is tied with \clsTies (paired intervals include zero), and on IO-DET the seed ranges of YOLO11n and YOLO11s overlap (\cref{tab:det}). Repeated
lineage-level 5-fold CV of the frozen read-outs keeps their ordering and puts C1 first
(87.4 $\pm$ 3.2), 1.2 points above the ViT-B/14 lattice (\suppref{tab:app_cls_cv}).

\subsection{Leaked splits inflate scores}
\label{sec:leak}

We perturb the training split while keeping the test set fixed (\cref{fig:leak};
protocols in \suppref{sec:supp_leak}, per-class results in \suppref{sec:app_leak}). In the
controlled swap, 1{,}602 of the 4{,}150 training radiographs are replaced by re-exports of test
radiographs, so that 1{,}127 of the 1{,}186 test images have a copy in training at equal set size. A YOLO11n trained on the leaky set gains a small +\leakAbsShort{}
mAP$_{50:95}$ (\leakClean{} to \leakLeaky, \leakRel\% relative; seeds: \leakSeeds), which we read as a
direction (\suppref{tab:supp_leak}). In this dataset copies inflate classification (+\ltwoGain{}
macro-AP, below) far more than detection (per class: \suppref{tab:app_leak_px}). On IO-CLS, the
ViT-B/14 lattice trained on the hash-deduplicated split scores \ltwoHash macro-AP on the
\ltwoN test images both splits share, against \ltwoLin when trained on our split (b), and every other frozen read-out is
inflated too, by +6.6 to +17.3 macro-AP (\suppref{tab:app_leak_cls}).

\subsection{\name as training data}
\label{sec:transfer}
We test whether \name helps on data it has never seen. YOLO11s is fine-tuned on
DENTEX~\cite{hamamci2023dentex} from COCO weights or from our PX-DET checkpoint, with the same
recipe of 40 epochs and the last checkpoint. No DENTEX image has a copy in \name, so all
\dentexKept evaluation images are kept. Initialising from \name changes DENTEX
mAP$_{50:95}$ from \dentexCoco to \dentexDU, a change of \dentexGain (seeds: \dentexSeeds)
(\cref{fig:leak}c). With only 50 evaluation images we read this as a direction, not a
measured gain (per seed and class: \suppref{tab:supp_dentex,tab:app_dentex}).

\subsection{Ablation}
\label{sec:ablation}

\paragraph{Training on re-exports.}
Adding training-radiograph re-exports at equal compute (D1) changes PX-DET mAP$_{50:95}$ by
\dOneGain.

\paragraph{Combining encoders.}
C1 ties with the best single lattice (ViT-S/14; paired interval [-1.8, +4.0]), and C2,
which mixes in the fine-tuned ConvNeXt-T with weight \clsCTwoW, ties with C1 (\clsDiffCI).

\paragraph{Model size and read-out depth.}
Going from YOLO11n to YOLO11s changes mAP$_{50:95}$ by \pxDetSizeGain on PX-DET and
\pxSegSizeGain on PX-SEG, and YOLO11m reaches \pxDetMedium and \pxSegMedium. For IO-CLS, depth
helps every encoder (\cref{fig:analysis}d) at little cost.

\subsection{Limitations}
\label{sec:limits}
The public sources document no patient, device or demographic metadata. A later version will add subgroup evaluation by the available acquisition proxies (image resolution,
export source) to the appendix. Intraoral leak estimates depend on the link rule
(28.5--91.0\%), the reference models are baselines with one or two seeds, 78.2\% of the duplicate
groups of the detection subset carry conflicting boxes, and upstream provenance is undocumented.

\section{Conclusion}
\label{sec:conclusion}
\name turns two leaky community releases into one dental dataset for training and
evaluating classification, detection and instance segmentation on intraoral photographs and
panoramic radiographs. It holds 10{,}456 distinct images with 64{,}226
annotations in four tasks, one taxonomy of 36 clinical concepts, and splits drawn over copy
lineages jointly for every task, so no test image has a detected copy in any training set. Our audit
shows why this matters: 96.1\% of the official panoramic test images are copies of training
images, and leaked splits inflate classification macro-AP by \ltwoGain points and detection
mAP slightly (+0.8). Its reference models reach \clsSelAP macro-AP on
classification, \ioDetMap and \pxDetMap mAP on intraoral and panoramic detection (post-plan
YOLO11m; planned YOLO11s: \pxDetPlanned), and
\pxSegMap mask mAP on segmentation, and \name pretraining points to a gain on
the DENTEX benchmark (two seeds, 50 images). We release the build kit, splits, code and models.

\clearpage
\section*{LLM Usage Statement}
Claude (Anthropic), used through the Claude Code tool, assisted the authors with writing and running experiment code, producing figures and tables, and drafting and editing the text, under author supervision. The authors designed the study, checked every reported number and reference, and take full responsibility for the content.

{
    \small
    \bibliographystyle{ieeenat_fullname}
    \bibliography{references}
}

\makeappendixtitle
\appendix
\counterwithin{table}{section}
\counterwithin{figure}{section}
\setcounter{topnumber}{4}\setcounter{bottomnumber}{2}\setcounter{totalnumber}{6}\setcounter{dbltopnumber}{3}
\renewcommand{\topfraction}{0.92}\renewcommand{\bottomfraction}{0.6}\renewcommand{\textfraction}{0.06}
\renewcommand{\dbltopfraction}{0.92}\renewcommand{\floatpagefraction}{0.8}\renewcommand{\dblfloatpagefraction}{0.8}
\section{Extended related work}
\label{sec:app_related}
This section widens \mainref{sec:related}{Sec.~2} to the work that shaped the design of
\name, and \cref{tab:app_survey} lists every public dental dataset we surveyed with the
evidence behind each field.

\paragraph{Dental image analysis.}
Reviews survey deep learning across dental imaging
tasks~\cite{hwang2019overview,schwendicke2019convolutional} and, for the most studied finding,
across caries detection studies~\cite{mohammadrahimi2022deep}. Typical task papers detect caries on periapical
radiographs~\cite{lee2018detection}, periodontal bone loss~\cite{krois2019deep} and apical
lesions~\cite{ekert2019deep}, number teeth on panoramic~\cite{tuzoff2019tooth} and
periapical films~\cite{chen2019deep}, segment teeth instance by instance on
panoramics~\cite{jader2018deep,silva2020study}, segment the mandible~\cite{abdi2015automatic},
and detect hierarchical diagnoses with a diffusion detector~\cite{hamamci2023diffusion}.
Older benchmarks scored bitewing caries and cephalometric landmarks~\cite{wang2016benchmark}. The 2024 STS challenge extended semi-supervised tooth segmentation to instances on
panoramic and CBCT images~\cite{wang2025miccai}.
Three-dimensional work segments teeth and bone in CBCT~\cite{cui2019toothnet,cui2022fully} and
labels intraoral scan meshes~\cite{lian2020deep,benhamadou2022teeth}, and newer releases pair
CBCT with medical records~\cite{wang2025mmdental}. Colour photographs carry caries
detection~\cite{kuhnisch2021caries}, plaque around orthodontic appliances~\cite{anh2026airc},
gingivitis captions~\cite{duy2024dental} and paediatric caries on mixed-dentition
panoramics~\cite{rahimi2026detection}. A checklist for dental AI research asks authors to
report how their data were sourced and partitioned~\cite{schwendicke2021artificial}, and
an account of data use in dentistry discusses how data are changing dental care and
research~\cite{schwendicke2021data}. A review of public dental image datasets for AI
catalogues what is openly available~\cite{uribe2024publicly}. \name adds documented
splits whose test images have no copy in training.

\paragraph{One label space from many datasets.}
Merging label spaces is an old problem outside medicine. MSeg reconciles the taxonomies of
several semantic segmentation datasets into one~\cite{lambert2020mseg}, universal and
multi-dataset detectors train one model over datasets with different label
sets~\cite{wang2019towards,zhou2022simple}, and Open Images, Objects365 and LVIS define large
label spaces with long-tailed classes~\cite{kuznetsova2020open,shao2019objects,gupta2019lvis}.
The evaluation conventions we follow come from ImageNet, PASCAL VOC and
COCO~\cite{deng2009imagenet,everingham2009pascal,lin2014microsoft}. The \name mapping is
simpler than MSeg's: every source label maps to exactly one concept, two labels merge only
when they name the same finding, and no image is relabelled (\cref{tab:taxonomy}). The
36 concepts inherit a long tail, which \cref{tab:app_pxclasses} shows per split.

\paragraph{Multi-source medical datasets.}
Large medical collections are usually single-modality and single-task: chest radiograph sets
with image labels~\cite{wang2017chestx,irvin2019chexpert,johnson2019mimic}, dermoscopy images
from several sources~\cite{tschandl2018ham}, and multi-organ CT
segmentation~\cite{ji2022amos,wasserthal2023totalsegmentator}. Multi-task collections gather
segmentation tasks under one evaluation~\cite{antonelli2022medical} or many small
classification tasks under one format~\cite{yang2020medmnist,yang2023medmnist}, and keep the
split of each source. Self-configuring segmentation~\cite{isensee2020nnu} built on
U-Net~\cite{ronneberger2015u} and promptable segmentation models adapted to medical
images~\cite{kirillov2023segment,ma2024segment} are trained on such pools, which makes the
independence of their evaluation images a property of the pooled splits. Guidance on
preparing medical imaging data for machine learning covers curation, annotation and access
to the data~\cite{willemink2020preparing}.

\paragraph{Leakage, shortcuts and evaluation practice.}
Medical models can learn the acquisition site instead of the finding~\cite{zech2018variable},
fail on hidden subgroups~\cite{oakdenrayner2020hidden}, and reach optimistic scores through
duplicated or confounded data, as a review of COVID-19 imaging models
found~\cite{roberts2021common}. Methodological reviews of medical imaging list leakage between
training and test data among the recurring failures~\cite{varoquaux2022machine}, challenge
rankings are fragile to evaluation choices~\cite{maierhein2018rankings}, and metric selection
needs its own care~\cite{maierhein2024metrics}. An analysis of the ISIC dermoscopy archives
reports duplicate images across its releases~\cite{cassidy2022analysis}. Outside medicine,
de-duplicating training data improves language models~\cite{lee2022deduplicating}, semantic
de-duplication removes near-copies found with embeddings~\cite{abbas2023semdedup}, and
diffusion models replicate training images that occur many
times~\cite{somepalli2023diffusion}. Benchmarks of distribution shift separate in-distribution
from out-of-distribution test data~\cite{koh2020wilds}. Our lineage graph applies the
embedding route of these works to dental copies, and our controlled swap measures their effect
with the test set held fixed (\cref{sec:supp_leak}).

\paragraph{Pretraining and transfer.}
Better ImageNet models tend to transfer better~\cite{kornblith2019better}, but medical tasks
gain less from ImageNet features than expected~\cite{raghu2019transfusion}, and in-domain
self-supervised or radiology pretraining helps medical
classification~\cite{azizi2021big,mei2022radimagenet}. Our IO-CLS read-outs use
self-supervised ViTs~\cite{caron2021emerging,oquab2023dinov,dosovitskiy2020image} and an
ImageNet ConvNeXt~\cite{liu2022convnet}, and the DENTEX experiment tests whether in-domain
detection pretraining on \name transfers to an external panoramic dataset.

\paragraph{Detectors.}
Our dense models are single-stage YOLO detectors~\cite{redmon2016you,khanam2024yolov}.
Transformer detectors~\cite{carion2020end,zhang2022dino,zhao2023detrs}, two-stage instance
segmentation~\cite{he2017mask} and focal-loss detectors~\cite{lin2017focal} are natural
extensions that our memory budget did not allow (\cref{sec:training}).

\paragraph{Splits and documentation.}
Our splits use greedy iterative stratification for multi-label data~\cite{sechidis2011stratification},
applied to whole lineages instead of single images, and IO-CLS is a multi-label task in the
sense of~\cite{zhang2013review}. The datasheet (\cref{sec:datasheet}) follows Datasheets for
Datasets~\cite{gebru2018datasheets} and Data Cards~\cite{pushkarna2022data}, the model cards
(\cref{sec:app_cards}) follow~\cite{mitchell2019model}, and data statements~\cite{bender2018data}
motivate the explicit statement of what the sources do not document.

\begin{table*}[t]
\centering\scriptsize
\setlength{\tabcolsep}{2.5pt}
\caption{\textbf{Survey of public dental image datasets} (built 2026-11-11 from the papers and official pages, every non-empty field backed by a quoted source in \texttt{results/comparison\_matrix.json}). CLS: classification, DET: detection, ISEG / SSEG: instance / semantic segmentation, Dup.: the paper reports duplicate removal, a leak check or a patient-level split. \cmark: stated, \xmark: checked and not stated, --: not stated. Licence is the verbatim data licence, never the article licence.}
\label{tab:app_survey}
\begin{tabularx}{\textwidth}{>{\raggedright\arraybackslash}p{3.6cm}>{\raggedright\arraybackslash}p{2.5cm}rrccccr>{\raggedright\arraybackslash}Xcc}
\toprule
Dataset & Modality & Images & Annot. & CLS & DET & ISEG & SSEG & Classes & Licence & Dup. & Split \\
\midrule
DENTEX~\cite{hamamci2023dentex} & panoramic radiograph & 1{,}005 & -- & -- & \cmark & -- & -- & 4 & Creative Commons Attribution (CC-BY) license & \xmark & \cmark \\
Tufts Dental Database~\cite{panetta2021tufts} & panoramic radiograph & 1{,}000 & -- & \cmark & -- & -- & \cmark & -- & -- & -- & -- \\
UFBA-UESC Dental Images~\cite{silva2018automatic} & panoramic radiograph & 1{,}500 & -- & -- & -- & -- & \cmark & -- & -- & -- & -- \\
OdontoAI (O2PR)~\cite{silva2022odontoai} & panoramic radiograph & 4{,}000 & -- & -- & -- & \cmark & \cmark & -- & -- & \cmark & \cmark \\
Children's dental panoramic radiographs~\cite{zhang2023children} & panoramic radiograph & 193 & -- & -- & \cmark & -- & \cmark & -- & -- & \xmark & \cmark \\
STS-Tooth ~\cite{wang2025multi} & panoramic radiograph + CBCT & 4{,}000 & 900 & -- & -- & -- & \cmark & -- & CC-BY & \cmark & -- \\
Dual-labeled panoramic dataset~\cite{zhou2024dual} & panoramic radiograph & 5{,}000 & -- & \cmark & -- & \cmark & -- & 7 & -- & \xmark & -- \\
Multi-center panoramic dataset (impacted teeth, periodontitis, caries)~\cite{li2024multi} & panoramic radiograph & 6{,}580 & -- & \cmark & -- & -- & \cmark & 3 & -- & \xmark & \cmark \\
OralXrays-9~\cite{chen2025oralxrays} & panoramic radiograph & 12{,}688 & 84{,}113 & -- & \cmark & -- & -- & 9 & -- & -- & -- \\
CariesXrays~\cite{chen2024cariesxrays} & panoramic radiograph & 6{,}000 & 13{,}783 & -- & \cmark & -- & -- & 1 & -- & -- & -- \\
Apical periodontitis lesions in panoramic radiographs~\cite{do2024dataset} & panoramic radiograph & 3{,}926 & -- & \cmark & \cmark & -- & -- & -- & -- & \xmark & -- \\
AKUDENTAL~\cite{oz2026akudental} & panoramic radiograph & 333 & 9{,}956 & -- & \cmark & \cmark & \cmark & 35 & publicly available for non-commercial academic research & \xmark & \xmark \\
MD-OPG (Mixed Dentition Orthopantomogram Dataset)~\cite{rahimi2026detection} & panoramic radiograph (pediatric) & 170 & -- & \cmark & -- & -- & \cmark & -- & -- & \cmark & \cmark \\
ISBI 2015 bitewing caries + cephalometric challenge~\cite{wang2016benchmark} & bitewing radiograph + cephalometric radiograph & -- & -- & \cmark & -- & -- & -- & -- & -- & -- & -- \\
PRAD-10K~\cite{zhou2025prad} & periapical radiograph & 10{,}000 & -- & \cmark & -- & -- & \cmark & 9 & -- & -- & -- \\
ToothFairy2~\cite{bolelli2026multi} & CBCT & 530 & -- & -- & -- & -- & \cmark & 42 & -- & -- & \cmark \\
CTooth~\cite{cui2022ctooth} & CBCT & 22 & -- & -- & -- & -- & \cmark & -- & -- & -- & -- \\
Teeth3DS+ / 3DTeethSeg'22~\cite{benhamadou2023dteethseg} & intraoral 3D scan & 1{,}800 & -- & -- & \cmark & -- & \cmark & -- & -- & -- & \cmark \\
AlphaDent~\cite{sosnin2025alphadent} & intraoral photograph (DSLR) & $>$1{,}200 & -- & -- & -- & \cmark & -- & 9 & -- & \xmark & \cmark \\
Annotated intraoral image dataset for dental caries detection~\cite{ahmed2025annotated} & intraoral photograph & 6{,}313 & -- & -- & \cmark & -- & -- & 2 & -- & \xmark & \cmark \\
FDTooth~\cite{liu2025fdtooth} & intraoral photograph + CBCT & 241 & 1{,}800 & -- & \cmark & -- & -- & -- & -- & \xmark & \cmark \\
Oral screening intraoral images (calculus, gingivitis, caries)~\cite{liu2024oral} & intraoral photograph (oral endoscope / web-sourced) & 3{,}365 & -- & -- & -- & -- & \cmark & 3 & -- & \xmark & \cmark \\
Gingivitis intraoral image captioning dataset~\cite{duy2024dental} & intraoral photograph & 1{,}096 & -- & -- & -- & -- & -- & -- & -- & \xmark & -- \\
COde (multimodal oro-dental dataset)~\cite{lv2026benchmark} & intraoral photograph + radiographs + text & 58{,}056 & -- & \cmark & -- & -- & -- & 6 & -- & \cmark & \cmark \\
DinoDental (benchmark)~\cite{tang2026dinodental} & panoramic radiograph + intraoral photograph & -- & -- & \cmark & \cmark & \cmark & -- & -- & -- & \xmark & \cmark \\
\bottomrule
\end{tabularx}
\end{table*}

\paragraph{Survey of public dental datasets.}
\Cref{tab:app_survey} extends \mainref{tab:compare}{Tab.~1} to every dataset we surveyed. It
covers panoramic, periapical, bitewing and cephalometric radiographs, CBCT, intraoral scans and
intraoral photographs. Each field is filled only when a quoted sentence of the paper or of the
official page supports it, and a dash means that we found no such sentence. Three patterns
follow from the table. First, no listed dataset serves classification, detection and instance
segmentation on two modalities under one label space; the benchmark of
DinoDental~\cite{tang2026dinodental} evaluates several tasks but keeps the label space and split
of each source. Second, where a duplicate check or patient-level split is reported, it applies
within one release, and none is an audit of copies across the splits of several tasks. Third,
many entries state no data licence, which is the same gap we found for the two community
releases behind \name (\cref{sec:licence}).

\section{Datasheet}
\label{sec:datasheet}
We answer the questions of Datasheets for Datasets~\cite{gebru2018datasheets} in short form.

\paragraph{Motivation.}
\name was built to compare dental vision models on classification, detection and
instance segmentation under one label taxonomy and under splits in which no copy of a test
image reaches training. It was created by the authors of this paper.

\begin{figure*}[!htbp]
\centering
\includegraphics[width=\linewidth]{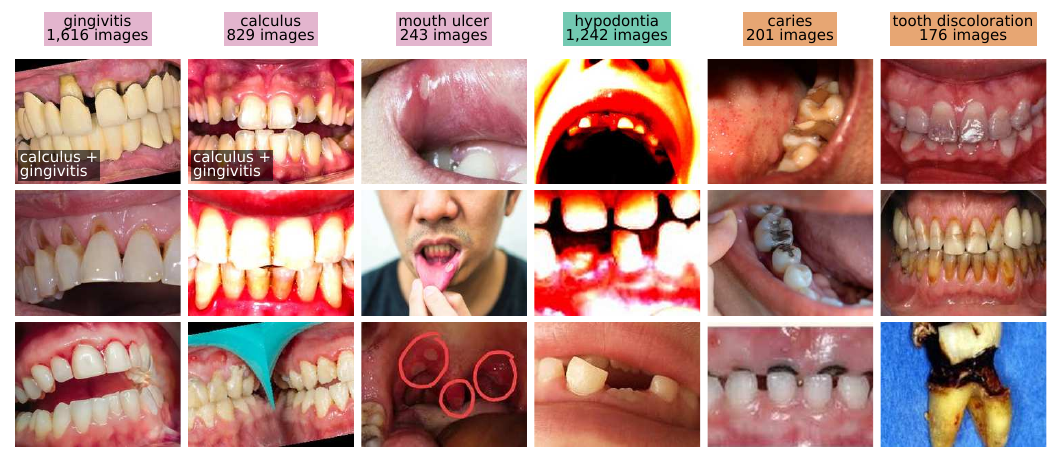}
\caption{\textbf{IO-CLS examples per label.} Three photographs per label from different lineages, centre-cropped to a common aspect; the header gives the number of images that carry the label. Tags list all labels of a multi-label photograph (here calculus and gingivitis, the most common pair, \cref{fig:supp_boxstats}c). No shown image has burned-in patient text, and no file name is used.}
\label{fig:supp_iocls}
\end{figure*}

\begin{figure}[!htbp]
\centering
\includegraphics[width=\linewidth]{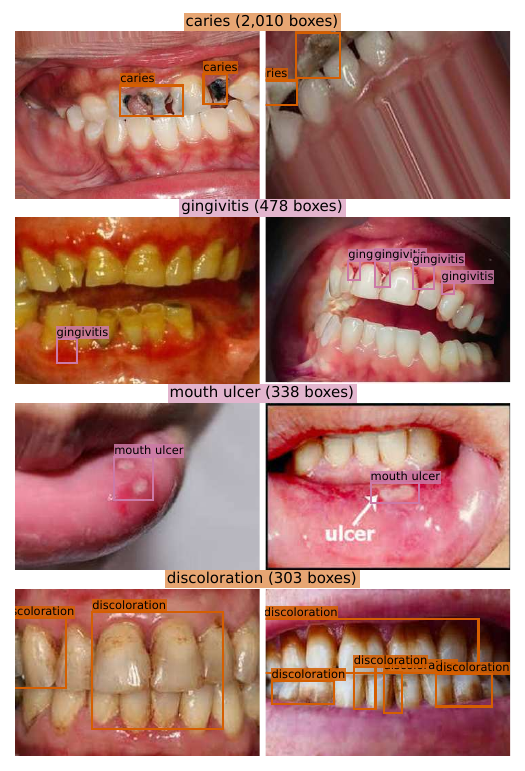}
\caption{\textbf{IO-DET examples per class.} Two photographs per class from different lineages with all their boxes; the header gives the boxes of the class. Caries and tooth discoloration are pathologies, gingivitis and mouth ulcer periodontal or soft-tissue findings. No shown image has burned-in patient text, and no file name is used.}
\label{fig:supp_iodet}
\end{figure}

\paragraph{Composition.}
Instances are images: 3{,}899 intraoral photographs for IO-CLS, 1{,}373 for IO-DET (745 of
them byte-identical to IO-CLS photographs), and 5{,}929 panoramic radiographs for PX-DET, of
which 5{,}297 carry polygon outlines for PX-SEG. In total there are 10{,}456 distinct images.
Labels are 36 unified concepts (\cref{tab:taxonomy}). Every image belongs to one copy
lineage and one split. The panoramic release also holds 7{,}997 re-exported copies that are
listed as optional training-side files. The data are a sample of two community uploads, not
of any clinical population. No demographic or clinical metadata exist. Labels are noisy:
the intraoral folders are not mutually exclusive, 79 exact-duplicate groups in the
detection subset carry conflicting boxes, and some panoramic classes have fewer than ten
instances. The data contain medical images. Some panoramic file names contain apparent
personal names, and in a manual spot check 2 of 18 radiographs showed burned-in text
(one with a date of birth). Some intraoral photographs show lips and parts of faces, and
one of 8 inspected detection images carried a stock-photo watermark.
Examples of every intraoral label and class are shown in \cref{fig:supp_iocls,fig:supp_iodet}, and
annotated radiographs in \cref{fig:supp_pxdet,fig:supp_pxseg} (\cref{sec:app_stats}).

\paragraph{Collection.}
We collected nothing new. Both sources are public Kaggle uploads (\cref{sec:licence}). The
intraoral uploader states that the photographs were ``sourced from multiple hospitals and
reputable dental websites''. The panoramic uploader names an annotation-tool export as its
source. Neither source documents consent, ethics approval, capture devices, annotators or
annotation protocols.

\paragraph{Preprocessing.}
We hash every file, keep one file per exact duplicate, merge intraoral folder labels per
distinct file, derive boxes from polygon labels, link copies into lineages and split
lineages (\cref{sec:construction}). Panoramic training images are stored at 640 pixels on
the long side for speed; evaluation uses the same size. The raw upstream files are
untouched and remain the reference.

\paragraph{Uses.}
Intended: benchmarking and studying dental vision models for research. Not intended:
clinical diagnosis, any decision about a person, or re-identification. The images come from
unknown populations and devices, so scores do not transfer to clinical performance.

\paragraph{Distribution.}
We distribute the build kit (sha256 manifests, unified labels, lineage ids and splits) under
CC BY-NC 4.0, the code, including the evaluation code, under MIT, and the released model
weights under AGPL-3.0, following the licence of the Ultralytics code used to train them. We do not re-host images.
Users obtain the images from the upstream pages under the upstream terms.

\paragraph{Maintenance.}
The authors will maintain the kit and version the manifests (contact address and permanent hosting
will be given after review). If an upstream page changes, the manifests show
which files are missing. On request of a rights holder or data subject we will remove the
affected entries from the manifests.

\section{Licences, provenance and release}
\label{sec:licence}

\begin{table*}[t]
\centering\scriptsize
\setlength{\tabcolsep}{3pt}
\caption{\textbf{Per-source licence and provenance status} (accessed 2026-11-11 through the public Kaggle metadata API, without downloading any image). Verbatim quotes and URLs are in \texttt{release/licence\_inventory.json} of the code.}
\label{tab:licence}
\begin{tabularx}{\textwidth}{>{\raggedright\arraybackslash}p{2.3cm}>{\raggedright\arraybackslash}p{2.4cm}>{\raggedright\arraybackslash}p{2.6cm}>{\raggedright\arraybackslash}p{2.2cm}>{\raggedright\arraybackslash}X>{\raggedright\arraybackslash}p{1.9cm}>{\raggedright\arraybackslash}p{1.9cm}}
\toprule
Source & Used for & Publisher page & Declared licence & Upstream chain & Identifiers & Release \\
\midrule
Panoramic radiographs (13{,}932 images) & PX-DET, PX-SEG & Kaggle \texttt{lokisilvres/}\allowbreak\texttt{dental-disease-}\allowbreak\texttt{panoramic-}\allowbreak\texttt{detection-}\allowbreak\texttt{dataset} & ``Apache 2.0'' (re-publisher) & Annotation-tool export (file names end in a Roboflow export hash, metadata source ``Roboflow''). Original projects, owners and licences not identified & 2{,}774 file names hold apparent personal-name tokens, and burned-in text was seen & Build kit only \\
Intraoral condition folders (six folders) & IO-CLS & Kaggle \texttt{salmansajid05/}\allowbreak\texttt{oral-diseases} & ``Unknown'' & ``sourced from multiple hospitals and reputable dental websites'', no upstream named & None in file names; stock-photo watermark seen & Build kit only \\
Intraoral 4-class detection subset (1{,}542 image files, 1{,}508 labelled) & IO-DET & same page & ``Unknown'' & Matches the dataset described in a 2023 arXiv paper (same class order and instance counts), and which came first is unverified & None in file names & Build kit only \\
\bottomrule
\end{tabularx}
\end{table*}

\paragraph{Release rule.}
An image may be re-hosted only when a clear licence allows redistribution, its upstream
chain is documented, and it carries no identifiers. No source meets all three conditions:
the panoramic licence is declared by a re-publisher without a documented upstream and the
files carry identifiers, and the intraoral licence is unknown. We therefore release only the
build kit (\cref{tab:licence}), which identifies files by content hash and never by
original file name.

\paragraph{Rights and release.}
We release a build kit only and re-host no image. The manifests point to the upstream files by
their sha256 hash, so every image is downloaded from its original page under that page's terms.
The 2{,}774 panoramic file names flagged for apparent personal-name tokens are never written to a
released file, because no released file stores an original file name. Neither source documents
upstream consent or ethics approval (\cref{tab:licence}).

\paragraph{Consent and ethics.}
Neither source states patient consent, ethics approval or de-identification. This study
analyses public data in place, collects no new data, contacts no patient and obtained no new
consent. We list the open
questions for the rights holders in the code release.

\section{Construction details}
\label{sec:construction}
This section gives the full category table and the exact construction rules behind
\mainref{sec:dataset}{Sec.~3}.

\begin{table*}[t]
\centering\scriptsize
\caption{\textbf{Unified taxonomy.} Each concept, its clinical family and the source label it absorbs in each task, with the number of annotations (images for IO-CLS, instances on canonical images for IO-DET and PX).}
\label{tab:taxonomy}
\begin{tabular}{rlllll}
\toprule
id & concept & family & IO-CLS label / n & IO-DET label / n & PX label / n \\
\midrule
0 & caries & pathology & caries / 201 & Caries / 2{,}010 & Caries / 4{,}125 \\
1 & calculus & periodontal / soft tissue & calculus / 829 & -- / -- & -- / -- \\
2 & gingivitis & periodontal / soft tissue & gingivitis / 1{,}616 & Gingivitis / 478 & -- / -- \\
3 & mouth ulcer & periodontal / soft tissue & mouth ulcer / 243 & Ulcer / 338 & -- / -- \\
4 & tooth discoloration & pathology & tooth discoloration / 176 & Tooth Discoloration / 303 & -- / -- \\
5 & hypodontia & tooth status / development & hypodontia / 1{,}242 & -- / -- & -- / -- \\
6 & periapical lesion & pathology & -- / -- & -- / -- & Periapical lesion / 1{,}384 \\
7 & bone loss & periodontal / soft tissue & -- / -- & -- / -- & Bone Loss / 3{,}019 \\
8 & bone defect & pathology & -- / -- & -- / -- & bone defect / 1 \\
9 & cyst & pathology & -- / -- & -- / -- & Cyst / 5 \\
10 & tooth fracture & pathology & -- / -- & -- / -- & Fracture teeth / 10 \\
11 & attrition & pathology & -- / -- & -- / -- & attrition / 44 \\
12 & root resorption & pathology & -- / -- & -- / -- & Root resorption / 3 \\
13 & missing tooth & tooth status / development & -- / -- & -- / -- & Missing teeth / 1{,}502 \\
14 & impacted tooth & tooth status / development & -- / -- & -- / -- & impacted tooth / 11{,}873 \\
15 & malaligned tooth & tooth status / development & -- / -- & -- / -- & Malaligned / 9 \\
16 & supra-eruption & tooth status / development & -- / -- & -- / -- & Supra Eruption / 48 \\
17 & retained root & tooth status / development & -- / -- & -- / -- & Retained root / 77 \\
18 & root piece & tooth status / development & -- / -- & -- / -- & Root Piece / 892 \\
19 & permanent tooth & tooth status / development & -- / -- & -- / -- & Permanent Teeth / 11 \\
20 & primary tooth & tooth status / development & -- / -- & -- / -- & Primary teeth / 228 \\
21 & mandibular canal & anatomy & -- / -- & -- / -- & Mandibular Canal / 362 \\
22 & maxillary sinus & anatomy & -- / -- & -- / -- & maxillary sinus / 270 \\
23 & crown & restoration / device & -- / -- & -- / -- & Crown / 4{,}428 \\
24 & filling & restoration / device & -- / -- & -- / -- & Filling / 20{,}391 \\
25 & root canal treatment & restoration / device & -- / -- & -- / -- & Root Canal Treatment / 6{,}558 \\
26 & post-core & restoration / device & -- / -- & -- / -- & post - core / 253 \\
27 & implant & restoration / device & -- / -- & -- / -- & Implant / 803 \\
28 & abutment & restoration / device & -- / -- & -- / -- & abutment / 33 \\
29 & gingival former & restoration / device & -- / -- & -- / -- & gingival former / 9 \\
30 & orthodontic bracket & restoration / device & -- / -- & -- / -- & orthodontic brackets / 136 \\
31 & orthodontic wire & restoration / device & -- / -- & -- / -- & wire / 231 \\
32 & metal band & restoration / device & -- / -- & -- / -- & metal band / 65 \\
33 & permanent retainer & restoration / device & -- / -- & -- / -- & permanent retainer / 8 \\
34 & temporary anchorage device & restoration / device & -- / -- & -- / -- & TAD / 4 \\
35 & bone plating & restoration / device & -- / -- & -- / -- & plating / 8 \\
\bottomrule
\end{tabular}
\end{table*}

\paragraph{Inventory.}
The panoramic release declares 13{,}932 images. Our local copy combines a downloaded
snapshot with files recovered from the same public page while we built \name, so all
13{,}932 are present. Six files with out-of-bounds coordinates are excluded, leaving
13{,}926 usable files. For the intraoral release we use the six original condition folders
(5{,}563 files, 3{,}899 distinct) and the 4-class detection subset (1{,}508 labelled files,
1{,}373 distinct). The augmented intraoral folders are excluded from the benchmark.

\paragraph{Copy edges.}
(i) Identical sha256. (ii) Panoramic export source key: the annotation tool appends a
random suffix to the original file stem, so files with the same stem are exports of one
radiograph. (iii) 47 cross-stem copies confirmed by geometric registration during the
construction of \name. (iv) Embedding edges between mutual nearest neighbours. The
descriptor is the DINOv2 ViT-S/14 class token of the image resized to $224\times224$, summed
with that of its horizontal flip and L2-normalised. For panoramic files we keep mutual
3-NN pairs above the 99.9th percentile of 40{,}000 random-pair similarities (0.981), which
adds 11{,}375 edges. For intraoral photographs we keep the cached graph of the earlier
composite (530 lineages, recall-oriented size-matched mutual 10-NN edges at 0.731 plus
precision edges at 0.950) and add 6{,}690 edges that touch detection images under the same
two rules.

\paragraph{Canonical files and splits.}
Within each panoramic copy family the canonical file is the full-resolution radiograph with
polygon labels when one exists, then the file with most instances, then a shipped
validation or test file, then the smallest hash. Lineages are split by greedy iterative
stratification: lineages that hold the rarest labels are placed first, each into the split
with the largest remaining deficit for its rarest label. Intraoral classification and
detection share one graph and one split. Panoramic detection and segmentation share
images and therefore splits. The re-exported panoramic files inherit the split of their
lineage, so using them for training never adds a copy of a validation or test image.

\paragraph{Earlier and shipped splits.}
The leak audit of \mainref{tab:audit}{Tab.~3} measures the shipped panoramic split, the shipped IO-DET
split, the hash-deduplicated split of a preliminary intraoral composite built in this work
(md5 plus dHash groups) and the cross-task overlap of per-task splits, all under our final lineages.

\paragraph{Label fix.}
The preliminary composite propagated labels across dHash near-duplicate groups, which gave
all six labels to a group of rotated photographs with black borders. We use folder
membership only: 3{,}507 images have one label, 377 two, 14 three and one has four.

\begin{figure}[!htbp]
\centering
\includegraphics[width=\linewidth]{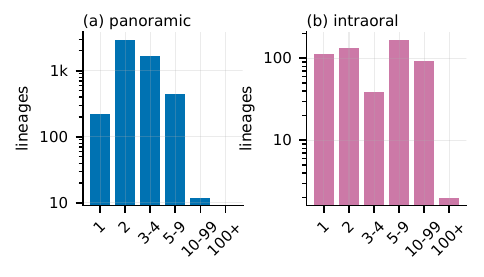}
\caption{\textbf{Lineage sizes.} (a) Usable panoramic files per lineage, re-exports included. (b) Intraoral images per lineage, both tasks together.}
\label{fig:supp_lineage}
\end{figure}

\paragraph{Lineage sizes.}
Most panoramic lineages hold two to four files, one canonical radiograph and its
re-exports (\cref{fig:supp_lineage}a). Intraoral lineages are more uneven, because the
photographs were re-used across folders and tasks, and one lineage is very large
(\cref{fig:supp_lineage}b; discussed in \cref{sec:app_linking}). The distributions of similarity behind the linking
thresholds are shown in \cref{fig:linkqc}.
The check on planted copies is in \cref{sec:app_linking}.

\begin{figure*}[!htbp]
\centering
\includegraphics[width=\linewidth]{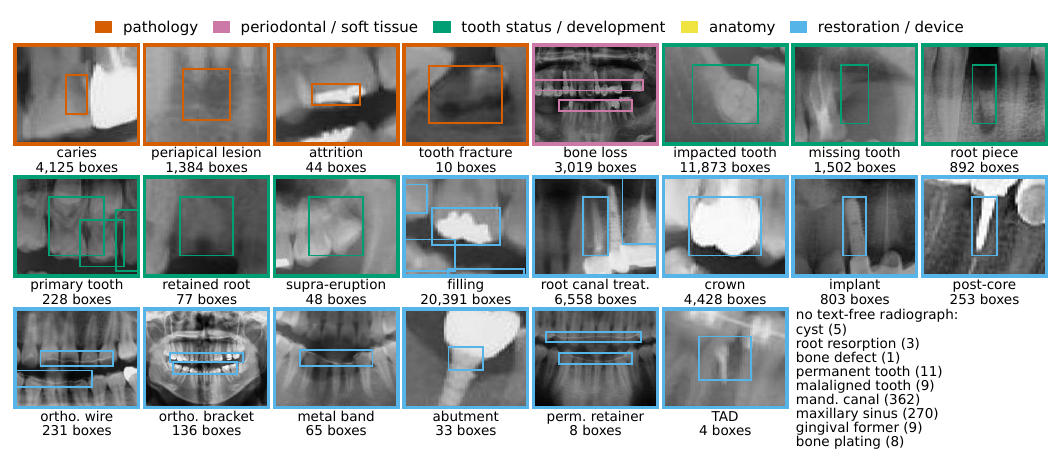}
\caption{\textbf{One example per panoramic concept.} A crop around one box of each concept (a box close to the median size of the concept), framed in its family colour, with the number of boxes over all canonical radiographs. Concepts for which no radiograph without detected text was found are listed without an example. No shown image has burned-in patient text, and no file name is used.}
\label{fig:supp_pxconcepts}
\end{figure*}

\section{Dataset statistics}
\label{sec:app_stats}
All counts in this section are computed from the released manifests by
\texttt{scripts/split\_class\_stats.py}, so a user who rebuilds the dataset obtains the same
numbers. They extend \mainref{sec:stats}{Sec.~3.3}.

\begin{table*}[t]
\centering\small
\setlength{\tabcolsep}{4pt}
\caption{\textbf{Split statistics per task}, counted from the released manifests: images, copy lineages and annotations in the training, validation and test splits, and the median image size (width$\times$height in pixels). PX-SEG uses the radiographs of PX-DET that carry polygon outlines, so its lineages are those of PX-DET. Re-exported panoramic files inherit the split of their lineage and are optional training data; those that fall in validation or test lineages are never used.}
\label{tab:app_splits}
\begin{tabular}{llccccccccccc}
\toprule
 & & \multicolumn{3}{c}{images} & \multicolumn{3}{c}{lineages} & \multicolumn{3}{c}{annotations} & \\
\cmidrule(lr){3-5}\cmidrule(lr){6-8}\cmidrule(lr){9-11}
Task & unit & train & val & test & train & val & test & train & val & test & median size \\
\midrule
IO-CLS & labels & 2{,}697 & 394 & 808 & 277 & 90 & 153 & 3{,}022 & 430 & 855 & 612$\times$319 \\
IO-DET & boxes & 963 & 137 & 273 & 198 & 48 & 72 & 2{,}216 & 308 & 605 & 303$\times$198 \\
PX-DET & boxes & 4{,}150 & 593 & 1{,}186 & 3{,}665 & 526 & 1{,}062 & 39{,}657 & 5{,}531 & 11{,}602 & 1{,}615$\times$840 \\
PX-SEG & masks & 3{,}710 & 532 & 1{,}055 & \multicolumn{3}{c}{as PX-DET} & 35{,}444 & 4{,}993 & 10{,}317 & 1{,}615$\times$840 \\
PX re-exports & optional & 5{,}611 & 784 & 1{,}602 & \multicolumn{3}{c}{inherited} & \multicolumn{3}{c}{--} & 640$\times$640 \\
\bottomrule
\end{tabular}
\end{table*}

\begin{figure}[!htbp]
\centering
\includegraphics[width=\linewidth]{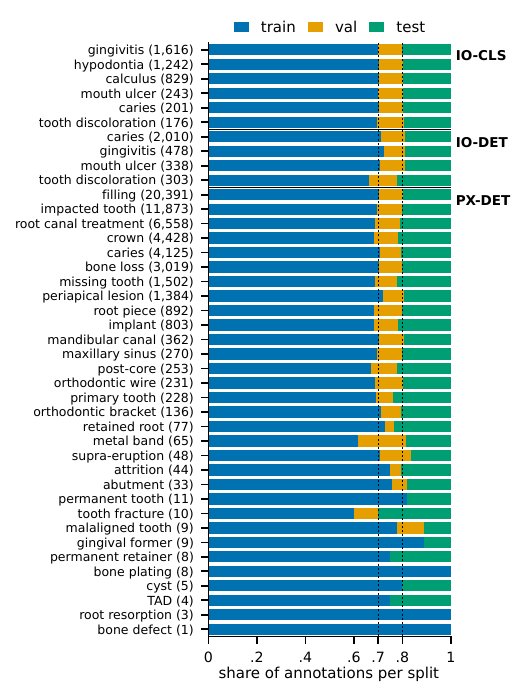}
\caption{\textbf{Every concept follows the 70/10/20 split.} Share of annotations in training, validation and test per concept and task (total in brackets; IO-CLS counts image labels). Dashed lines mark 70\% and 80\%. Concepts with fewer than ten annotations cannot reach the target and some sit in training only (\cref{tab:app_pxclasses}).}
\label{fig:supp_splitshare}
\end{figure}

\paragraph{Splits.}
\Cref{tab:app_splits} gives images, lineages and annotations per split. The image shares follow
the 70/10/20 target closely for the panoramic tasks (4{,}150 / 593 / 1{,}186 PX-DET
radiographs), because most panoramic lineages hold one canonical radiograph. The intraoral
lineages are larger and fewer, so the lineage counts are far from the image counts: the 808
IO-CLS test images come from 153 lineages, and the 273 IO-DET test images from 72. This is
why every IO-CLS interval in the paper resamples lineages, not images. The largest intraoral
lineage (\cref{sec:app_linking}) is forced into training before the greedy pass, which
is one reason why IO-CLS training holds 2{,}697 images in only 277 lineages.
\Cref{fig:supp_splitshare} shows the resulting share of each concept in every split.

\begin{table}[!htbp]
\centering\scriptsize
\setlength{\tabcolsep}{2pt}
\caption{\textbf{Panoramic concepts.} Unified id and name, family, boxes and images on the 5{,}929 canonical radiographs, and boxes per split, sorted by boxes. Source labels are in \cref{tab:taxonomy}.}
\label{tab:app_pxclasses}
\begin{tabular}{rllrrrrr}
\toprule
id & concept & fam. & boxes & images & train & val & test \\
\midrule
24 & filling & restor. & 20{,}391 & 4{,}179 & 14{,}373 & 1{,}966 & 4{,}052 \\
14 & impacted tooth & tooth & 11{,}873 & 4{,}847 & 8{,}272 & 1{,}189 & 2{,}412 \\
25 & root canal treatment & restor. & 6{,}558 & 2{,}289 & 4{,}502 & 677 & 1{,}379 \\
23 & crown & restor. & 4{,}428 & 1{,}603 & 3{,}021 & 436 & 971 \\
0 & caries & path. & 4{,}125 & 1{,}264 & 2{,}918 & 361 & 846 \\
7 & bone loss & perio. & 3{,}019 & 1{,}434 & 2{,}119 & 291 & 609 \\
13 & missing tooth & tooth & 1{,}502 & 701 & 1{,}029 & 136 & 337 \\
6 & periapical lesion & path. & 1{,}384 & 864 & 995 & 122 & 267 \\
18 & root piece & tooth & 892 & 365 & 609 & 102 & 181 \\
27 & implant & restor. & 803 & 267 & 549 & 78 & 176 \\
21 & mandibular canal & anat. & 362 & 187 & 255 & 37 & 70 \\
22 & maxillary sinus & anat. & 270 & 136 & 188 & 28 & 54 \\
26 & post-core & restor. & 253 & 140 & 170 & 27 & 56 \\
31 & orthodontic wire & restor. & 231 & 136 & 159 & 26 & 46 \\
20 & primary tooth & tooth & 228 & 47 & 158 & 16 & 54 \\
30 & orthodontic bracket & restor. & 136 & 75 & 97 & 11 & 28 \\
17 & retained root & tooth & 77 & 34 & 56 & 3 & 18 \\
32 & metal band & restor. & 65 & 36 & 40 & 13 & 12 \\
16 & supra-eruption & tooth & 48 & 39 & 34 & 6 & 8 \\
11 & attrition & path. & 44 & 15 & 33 & 2 & 9 \\
28 & abutment & restor. & 33 & 22 & 25 & 2 & 6 \\
19 & permanent tooth & tooth & 11 & 4 & 9 & 0 & 2 \\
10 & tooth fracture & path. & 10 & 9 & 6 & 1 & 3 \\
15 & malaligned tooth & tooth & 9 & 6 & 7 & 1 & 1 \\
29 & gingival former & restor. & 9 & 5 & 8 & 0 & 1 \\
33 & permanent retainer & restor. & 8 & 5 & 6 & 0 & 2 \\
35 & bone plating & restor. & 8 & 2 & 8 & 0 & 0 \\
9 & cyst & path. & 5 & 5 & 4 & 0 & 1 \\
34 & temporary anchorage device & restor. & 4 & 3 & 3 & 0 & 1 \\
12 & root resorption & path. & 3 & 2 & 3 & 0 & 0 \\
8 & bone defect & path. & 1 & 1 & 1 & 0 & 0 \\
\bottomrule
\end{tabular}
\end{table}

\begin{figure*}[!htbp]
\centering
\includegraphics[width=\linewidth]{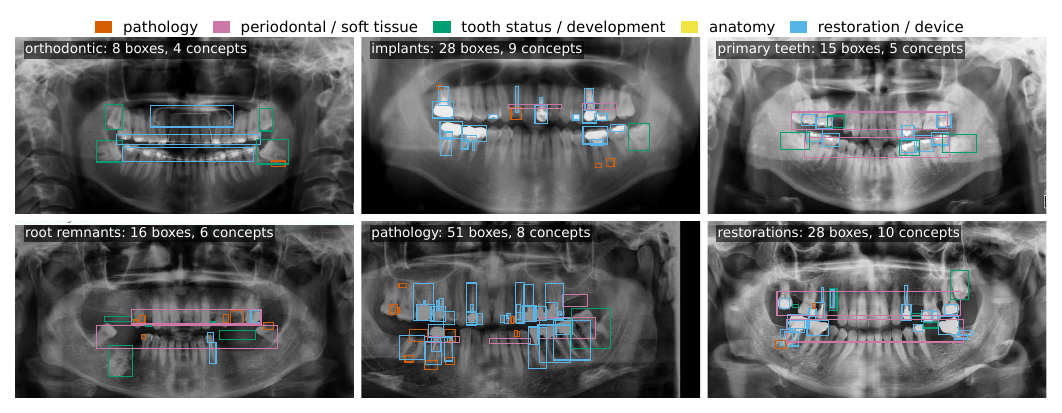}
\caption{\textbf{PX-DET examples.} Canonical radiographs with all their boxes, coloured by clinical family; each tag gives the number of boxes and of distinct concepts. Radiographs were drawn in a seeded random order among those that contain the named findings, and the outer 3\% of each border is cropped as in \cref{fig:teaser}. No shown image has burned-in patient text, and no file name is used.}
\label{fig:supp_pxdet}
\end{figure*}

\begin{figure}[!htbp]
\centering
\includegraphics[width=\linewidth]{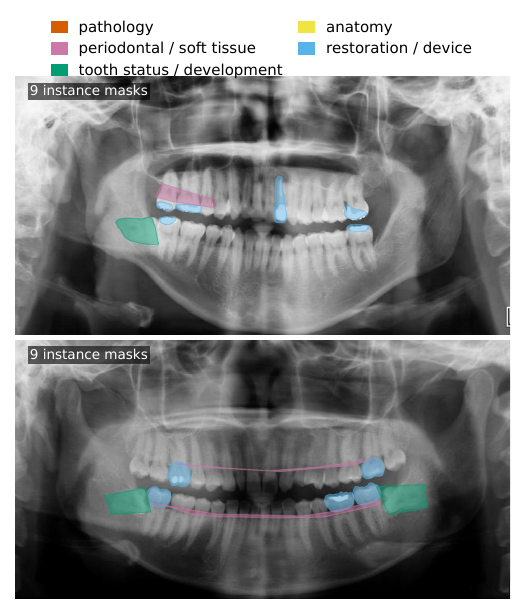}
\caption{\textbf{PX-SEG examples.} Radiographs with their polygon instance masks, coloured by clinical family. No shown image has burned-in patient text, and no file name is used.}
\label{fig:supp_pxseg}
\end{figure}

\paragraph{Panoramic concepts.}
\Cref{tab:app_pxclasses} lists the 31 panoramic concepts with their boxes per split. The head
is dominated by dental work and tooth status: filling (20{,}391 boxes), impacted tooth
(11{,}873) and root canal treatment (6{,}558). Caries (4{,}125) and periapical lesion (1{,}384)
are the most frequent pathologies, while bone defect, root resorption and cyst have 1, 3 and 5
boxes in total. The stratified split places at least one test instance for 28 of the 31
concepts. The three concepts without a test instance (bone plating, root resorption and bone
defect) have at most 8 boxes and occur only in training, so they never enter a test mAP.
\Cref{fig:supp_pxdet} shows annotated radiographs, \cref{fig:supp_pxconcepts} one example of
every concept with a text-free radiograph, and \cref{fig:supp_pxseg} the instance masks of PX-SEG.

\begin{table}[!htbp]
\centering\scriptsize
\setlength{\tabcolsep}{3pt}
\caption{\textbf{Intraoral labels per split.} IO-CLS counts images that carry a label (an image can carry several), IO-DET counts boxes. Folder pairs (files): calculus \& gingivitis (368), calculus \& hypodontia (18), gingivitis \& hypodontia (18), calculus \& caries (7), caries \& gingivitis (7), calculus \& discoloration (3), discoloration \& gingivitis (3), discoloration \& hypodontia (1). Labels per IO-CLS image: 1 label: 3{,}507, 2 labels: 377, 3 labels: 14, 4 labels: 1.}
\label{tab:app_ioclasses}
\begin{tabular}{llrrrr}
\toprule
Task & source label & id & train & val & test \\
\midrule
IO-CLS & calculus & 1 & 584 & 81 & 164 \\
IO-CLS & caries & 0 & 141 & 20 & 40 \\
IO-CLS & gingivitis & 2 & 1{,}131 & 162 & 323 \\
IO-CLS & hypodontia & 5 & 874 & 122 & 246 \\
IO-CLS & tooth discoloration & 4 & 122 & 20 & 34 \\
IO-CLS & mouth ulcer & 3 & 170 & 25 & 48 \\
\midrule
IO-DET & Caries & 0 & 1{,}429 & 199 & 382 \\
IO-DET & Ulcer & 3 & 239 & 35 & 64 \\
IO-DET & Tooth Discoloration & 4 & 201 & 34 & 68 \\
IO-DET & Gingivitis & 2 & 347 & 40 & 91 \\
\bottomrule
\end{tabular}
\end{table}

\paragraph{Intraoral labels.}
IO-CLS is close to single-label: 3{,}507 of the 3{,}899 photographs carry one label, and the
multi-label cases are almost all photographs filed under both calculus and gingivitis (368
files). Gingivitis (1{,}616 images) and hypodontia (1{,}242) dominate, and tooth discoloration
(176) and caries (201) are the rarest labels, with 34 and 40 test images
(\cref{tab:app_ioclasses}). IO-DET is dominated by caries, with 2{,}010 of its 3{,}129 boxes.
The same concept therefore has very different frequencies in the two intraoral tasks:
caries is the second-rarest IO-CLS label and the most frequent IO-DET class.
Examples of every label and class are in \cref{fig:supp_iocls,fig:supp_iodet}.
\begin{table}[!htbp]
\centering\scriptsize
\setlength{\tabcolsep}{3pt}
\caption{\textbf{Annotations per image} on the released images of each task: minimum, median, 90th percentile, maximum, mean, and images with no annotation.}
\label{tab:app_perimage}
\begin{tabular}{llcccccc}
\toprule
Task & unit & min & median & p90 & max & mean & empty \\
\midrule
IO-CLS & labels & 1 & 1 & 2 & 4 & 1.10 & 0 \\
IO-DET & boxes & 1 & 2 & 4 & 11 & 2.28 & 0 \\
PX-DET & boxes & 0 & 8 & 19 & 60 & 9.58 & 43 \\
\bottomrule
\end{tabular}
\end{table}

\begin{figure*}[!htbp]
\centering
\includegraphics[width=\linewidth]{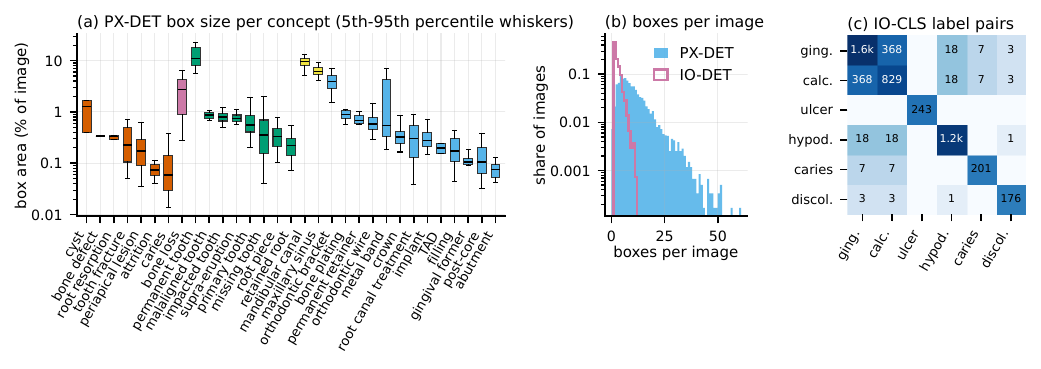}
\caption{\textbf{Annotation geometry.} (a) Area of PX-DET boxes relative to the radiograph per concept, coloured by family (median, quartiles and 5th--95th percentiles; log scale). (b) Boxes per image for canonical radiographs and IO-DET photographs (share of images, log scale; 60 or more boxes in the last bin). (c) Number of IO-CLS images per pair of labels; the diagonal counts every image that carries the label.}
\label{fig:supp_boxstats}
\end{figure*}

\paragraph{Annotations per image.}
Panoramic radiographs are dense: the median canonical radiograph carries 8 boxes, the 90th
percentile 19 and the maximum 60, and 43 radiographs carry no box (\cref{tab:app_perimage}).
They stay in the dataset as negatives. Intraoral detection images carry 2 boxes at the median,
and no intraoral image is empty. \Cref{fig:supp_boxstats} gives the full distributions and the
size of the boxes of every panoramic concept.

\paragraph{Image sizes.}
The canonical radiographs are 1{,}615$\times$840 pixels at the median, and the re-exports
640$\times$640. IO-CLS photographs have a median size
of 612$\times$319 pixels and IO-DET photographs 303$\times$198, so intraoral objects are seen at
low resolution whatever the input size of the model.

\section{Copy linking and splitting in detail}
\label{sec:app_linking}
This section gives the algorithms behind \mainref{sec:lineage}{Sec.~3.2} step by step and the
quality-control numbers of the graph (\cref{tab:app_linkqc}).

\begin{table}[!htbp]
\centering\scriptsize
\setlength{\tabcolsep}{3pt}
\caption{\textbf{Copy-linking quality control.} Thresholds, edge counts and the share of random and known-copy pairs on each side of the thresholds (40{,}000 sampled pairs per modality, seed 0). The descriptor check re-embeds the cached files and reports the lowest cosine to the cached vector.}
\label{tab:app_linkqc}
\begin{tabularx}{\columnwidth}{lXr}
\toprule
Group & quantity & value \\
\midrule
Panoramic & embedding threshold (99.9th pct. of random pairs) & 0.981 \\
 & random pairs sampled & 39{,}991 \\
 & random pairs above threshold & 0.08\% \\
 & re-export pairs & 7{,}997 \\
 & re-export pairs above threshold & 99.1\% \\
 & median similarity of a re-export pair & 0.9997 \\
 & embedding edges added & 11{,}375 \\
 & registered cross-stem copies & 47 \\
 & families from hash, source key and registration & 5{,}931 \\
 & copy families with a usable file & 5{,}929 \\
 & lineages after embedding edges (all files) & 5{,}255 \\
 & lineages with a usable radiograph (released) & 5{,}253 \\
\midrule
Intraoral & precision threshold & 0.950 \\
 & recall threshold (5th pct. of augmented copies) & 0.731 \\
 & random pairs sampled & 39{,}978 \\
 & random pairs above precision threshold & 0.06\% \\
 & random pairs above recall threshold & 37.6\% \\
 & augmented files & 6{,}757 \\
 & augmented files above recall threshold & 88.7\% \\
 & augmented files above precision threshold & 19.8\% \\
 & IO-DET images byte-identical to IO-CLS & 745 \\
 & IO-DET images above precision threshold to IO-CLS & 782 \\
 & edges touching IO-DET images & 6{,}690 \\
 & cached IO-CLS lineages / joint lineages & 530 / 544 \\
 & largest lineage (assigned to training) & 1{,}789 \\
 & IO-DET exact-duplicate files removed & 135 \\
 & duplicate groups with conflicting boxes & 79 \\
\midrule
Check & descriptor reproduction, min. cosine to cache & 1.000000 \\
 & planted-copy set: files / sources / lineages & 84 / 40 / 23 \\
 & planted-copy test contamination, lineage / random split & 0.0\% / 76.2\% \\
\midrule
DENTEX & similarity to the nearest \name file: median / 90th / 99th pct. & 0.963 / 0.973 / 0.978 \\
\bottomrule
\end{tabularx}
\end{table}

\begin{figure}[!htbp]
\centering
\includegraphics[width=\linewidth]{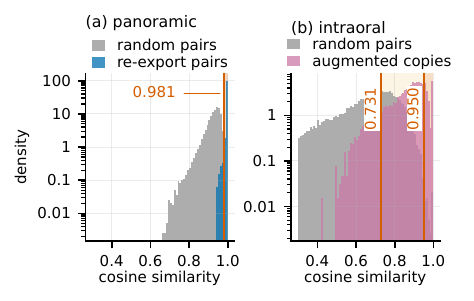}
\caption{\textbf{Copy-link thresholds.} Cosine similarity of random pairs and of known copies; shading marks the linked region. (a) Panoramic re-exports. (b) Augmented intraoral files and their nearest original, with the precision (0.950) and recall (0.731) thresholds.}
\label{fig:linkqc}
\end{figure}

\paragraph{Descriptor.}
Each image is resized to $224\times224$ and embedded with the DINOv2 ViT-S/14 class
token~\cite{oquab2023dinov}. The token of the horizontally flipped image is added, so that a
mirrored copy maps to the same vector, and the sum is L2-normalised. Cosine similarity is the
dot product of two such vectors. Re-embedding the cached files reproduces the cache to a
minimum cosine of 1.000000 when rounded to six decimals, so the thresholds below are stable across runs.

\begin{figure}[!htbp]
\centering
\includegraphics[width=\linewidth]{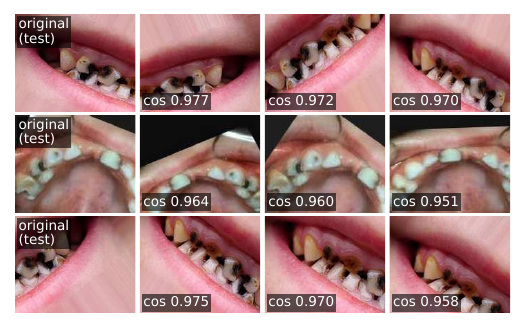}
\caption{\textbf{Augmented intraoral copies.} Each row shows an original IO-DET test photograph and three augmented files of the intraoral release whose nearest original it is, with their cosine similarity (highest, middle and lowest of its copies). The files differ in their bytes, so hashing does not link them, while all reach the precision threshold of 0.950. No shown image has burned-in patient text, and no file name is used.}
\label{fig:supp_augio}
\end{figure}

\paragraph{Thresholds from data.}
No threshold is tuned by hand. For each modality we draw 40{,}000 random pairs with seed 0
and drop self-pairs. The precision threshold is the 99.9th percentile of their similarity:
0.981 for radiographs and 0.950 for photographs. Only 0.08\% of random radiograph pairs and
0.06\% of random photograph pairs lie above it. For photographs we add a recall threshold from
the augmented folders of the intraoral release, which hold rotated, flipped and colour-shifted
copies of known originals: 0.731 is the 5th percentile of the similarity between an image and
augmented copies of itself. Measured against the nearest original in the pool instead, 88.7\%
of the 6{,}757 augmented files reach it. Because 37.6\% of random photograph pairs also reach
0.731, recall edges are only allowed between mutual nearest neighbours of the same image size.
\Cref{fig:supp_augio} shows augmented files next to their nearest original.

\paragraph{Linking procedure.}
The graph is built in the following order, and lineages are its connected components.
\begin{enumerate}[leftmargin=*,nosep]
\item Hash every file with sha256 and connect files with the same hash.
\item Panoramic only: connect files with the same export source key, the file stem before
the random suffix of the annotation tool. The key is used in memory and never written to a
manifest.
\item Panoramic only: add the 47 cross-stem copies confirmed by geometric registration.
\item Embed every file and connect $i$ and $j$ when each is among the other's $k$ nearest
neighbours and their similarity reaches the precision threshold ($k=3$ for radiographs).
\item Intraoral only: within each group of images of equal size, connect mutual
10-nearest neighbours above the recall threshold.
\item Take connected components with union-find. Each component is one lineage.
\end{enumerate}
On the panoramic side, steps 1--3 group the usable files into 5{,}929 copy families, and the
11{,}375 embedding edges of step 4 merge them into 5{,}253 lineages. The graph over all 13{,}932
files has 5{,}255 components, and 2 of them hold only the six dropped files. On the intraoral side, the IO-CLS graph of the preliminary composite
(530 lineages) and the 6{,}690 edges that touch IO-DET images give 544 joint lineages.

\paragraph{Split procedure.}
Splits are drawn per graph, over whole lineages, with targets of 70\%, 10\% and 20\% of the
images for training, validation and test.
\begin{enumerate}[leftmargin=*,nosep]
\item Shuffle the lineages with a fixed seed per graph, so the split is reproducible.
\item Place lineages that must be in training first. Only the largest intraoral lineage is
forced.
\item For every label, count its images in the whole pool and the number of lineages that
hold it. Sort the remaining lineages by the rarest label they hold.
\item For each lineage in that order, take its rarest label and compute, per split, the
deficit between the target share of that label and what the split already holds. Put the
lineage in the split with the largest deficit, breaking ties by the overall image deficit.
Lineages without labels go to the split with the largest image deficit.
\end{enumerate}
This is the greedy iterative stratification of~\cite{sechidis2011stratification} applied to
groups instead of single images. IO-CLS and IO-DET share one graph and are split together, and
the PX-SEG radiographs take the split of their PX-DET lineage.

\paragraph{Contamination measure.}
For a split, the contamination of an evaluation set is the share of its images whose lineage
also has a member in the training set. The audit of \mainref{tab:audit}{Tab.~3} applies this
measure to the shipped and earlier splits under our final lineages, and the same measure gives
0.0\% for every \name evaluation split. It is measured with the graph, so a missed copy is not
counted and a false link counts a look-alike as a copy.

\paragraph{What the graph merges.}
A false link joins two lineages that should be separate. It never discards an image, it only
makes the split coarser, so we accept false links in exchange for recall. The largest intraoral
lineage, 1{,}789 photographs, shows the cost of this choice: one component of this size takes
all its photographs out of evaluation. Assigning it to training costs evaluation images but
cannot add a leak. On the panoramic side the distribution of lineage
sizes is narrow, with a maximum of 15 files including re-exports (\cref{fig:supp_lineage}a).

\paragraph{Planted copies.}
Before the real build, the pipeline ran on 84 synthetic files drawn from 40 sources with copies
made by known transformations. It recovered 23 lineages. A split over them left 0.0\% of test
images with a copy of the same source in training, against 76.2\% for a random split of the same
files. The test fixes the direction of the error: lineages may merge sources, which only coarsens
the split, while no planted copy crossed the split.

\paragraph{Validating the lineage detector.}
Three checks in this section bound the errors of the copy graph. On planted copies, no copy
crossed the lineage split (Planted copies, above). The threshold diagnostics give, for each
threshold, the share of random pairs and of known copies above it: 0.08\% of random radiograph
pairs and 99.1\% of re-export pairs reach 0.981 (\cref{tab:app_linkqc,fig:linkqc}). The largest
intraoral lineage shows how far chaining can merge photographs, and it only coarsens the split
(What the graph merges, above). A hand-labelled validation on real image pairs is planned for a later version.

\paragraph{Strict-link re-audit.}
A dated plan amendment recomputed every intraoral leak with strict links only (identical files and
mutual nearest neighbours above 0.950, without the 0.731 recall edges or the preliminary graph). The
strict graph has 3{,}051 intraoral lineages, the largest with 19 images, against 544 and 1{,}789 with
all links, so recall links chain look-alikes. The leak shares fall to 28.5\% (hash-deduplicated
IO-CLS test), 61.1\% (shipped IO-DET validation) and 23.8\% (IO-CLS test against IO-DET training),
while the share that rests on byte-identical files stays at 63.9\%. With export keys, hashes and
registration only, the shipped panoramic test leak stays at 96.1\%. \name's splits have no
detected copy under either graph (\mainref{tab:audit}{Tab.~3}).

\paragraph{DENTEX against \name.}
Every DENTEX image is compared with all 13{,}932 panoramic files of \name. Over the DENTEX
images, the similarity to the most similar \name file is 0.963 at the median, 0.973 at the 90th
percentile and 0.978 at the 99th percentile, and even the maximum stays below the 0.981
threshold. No DENTEX image is therefore linked to \name, and all 50 evaluation images are kept.

\section{Training and evaluation details}
\label{sec:training}

\paragraph{Hardware and budget.}
Every model was trained on a single GPU with 16\,GB of memory
under a guard that runs one job at a time in chunks of at most ten minutes and caps memory
at 5\,GB. Training resumes from the last epoch checkpoint after each chunk. This limit sets
the model sizes: YOLO11m (batch 8) and RT-DETR-l (batch 4) exceed the memory cap, and
YOLO11s at 1024 pixels runs at about half the speed of 640 pixels.

\paragraph{Detection and segmentation.}
Ultralytics YOLO11~\cite{khanam2024yolov} with COCO-pretrained weights, input size 640,
batch 8 where memory allows; Ultralytics falls back to a smaller batch when the memory cap is
hit (YOLO11s-seg: 4, YOLO11m-seg: 2; \cref{tab:supp_attempts} lists the effective batch of every run), and the
nominal batch of 64 is kept by gradient accumulation, default optimiser schedule and augmentation (mosaic switched off for the last
passes), 2 dataloader workers. PX-DET and PX-SEG train for 20 full passes over the
training set. So that each epoch fits one chunk, each logged epoch covers one fixed half of
the training images, alternating, and two logged epochs make one pass. IO-DET trains for 40
passes. The checkpoint with the best validation fitness ($0.1\,\mathrm{mAP}_{50} +
0.9\,\mathrm{mAP}_{50:95}$) is evaluated once on test.

\paragraph{Classification.}
Frozen read-outs use cached features of DINOv2 ViT-S/14 and ViT-B/14~\cite{oquab2023dinov}
and an ImageNet ConvNeXt-T~\cite{liu2022convnet}, at $224\times224$. The full-depth
lattice read-out concatenates, for every layer, the L2-normalised class token and mean patch
token (for ConvNeXt, max- and mean-pooled block outputs), re-normalises, standardises,
projects to 1{,}024 dimensions with PCA fitted on training images, and fits one logistic
regression per label, with the inverse regularisation $C$ chosen on validation macro-AP.
The multi-encoder read-out concatenates the three per-encoder 1{,}024-dimensional
projections. Fine-tuning uses AdamW (ConvNeXt-T $2\times10^{-4}$, ViT-S/14 $5\times10^{-5}$),
weight decay 0.05, a cosine schedule, 15 epochs, batch 32, random resized crops, flips and
colour jitter, and the epoch with the best validation macro-AP.

\paragraph{Uncertainty.}
Detection and segmentation report training-seed variation. Classification reports 95\%
intervals from 1{,}000 bootstrap resamples of whole test lineages, so correlated images are
resampled together, and paired intervals for differences between models.

\paragraph{Frozen plan and amendments.}
The plan was frozen on 2026-11-11 before any test evaluation and is released with the
code. Every later change is a dated amendment, and none changed the validation-only selection
rule or a metric. Amendments 1--4 were made on 2026-11-11, before any test evaluation.
Amendments 5--7 were made on 2026-11-14, after the test scores of YOLO11s and the IO-CLS
read-outs were known, and amendment 8 on 2026-11-15, after the
seed-0 IO-DET test scores were known. Amendments 9 and 10 were made on 2026-11-16, after every
other test score was known. We list them so that readers can discount them.
\begin{enumerate}[leftmargin=*,nosep]
\item Fixed the intraoral labels to folder membership before any split was drawn.
\item Recorded that YOLO11m and RT-DETR-l exceeded the memory cap at the planned batch, and
that PX-SEG runs at a reduced batch (4 for YOLO11s-seg).
\item Added the DENTEX transfer experiment and, after inspecting the release, moved its
evaluation to the official validation images.
\item Fixed a rule for naming a per-task winner; the final paper reports the selected models
without such a claim.
\item Added YOLO11m candidates for PX-DET and PX-SEG, requested at batch 4 (YOLO11m-seg fell back to batch 2). A second seed is trained
only if the first beats YOLO11s seed 0 on validation.
\item Added a post-hoc, descriptive analysis by copy subset of the test radiographs, which
selects no model and is not used in this paper.
\item Dropped RT-DETR-l, which exceeds the memory cap at batch 4 and could not finish at
batch 2 before the stop, and stated that IO-CLS has no external comparator, so its verdict
names the group of our models that are statistically tied instead of ``not met''.
\item Applied the same tie rule to IO-DET, which also has no external comparator, and
relabelled the verdicts of both intraoral tasks as ``best (ours)'' or ``tied (ours)''. PX-DET
and PX-SEG keep the original rule.
\item Added a zero-shot vision-language reference for IO-CLS (two CLIP-family models, four
prompt sets, selected on validation, tested once) and a box-prompted SAM reference for PX-SEG
(fixed configuration, tested once per seed), both run locally and reported whatever the result.
\item Discarded the first zero-shot run, which loaded CLIP ViT-B/16 with the wrong activation
function, and re-ran the whole zero-shot procedure.
\end{enumerate}
Queue-order changes are also logged.

\section{Evaluation protocol and compute}
\label{sec:app_protocol}
This section states the metrics, the uncertainty estimates and the decision rules of the frozen
plan in full, and the compute probe that fixed the model sizes.

\paragraph{Dense metrics.}
Detection and segmentation use the COCO evaluator of Ultralytics~\cite{lin2014microsoft}.
AP$_{50:95}$ of a class is its average precision averaged over ten IoU thresholds from 0.50
to 0.95, AP$_{50}$ uses the single threshold 0.50, and mAP is the mean over the classes that
occur in the evaluated split. A class absent from the test split therefore never enters the
test mAP, and the per-class tables mark it with a dash. PX-SEG reports mask AP from the
predicted instance masks. All dense models are evaluated at 640 pixels, the training size.

\paragraph{Classification metrics.}
IO-CLS has six labels and each image can carry several. For each label we compute the average
precision of its probability over the test images, and macro-AP is the mean over the labels
with at least one positive and one negative test image (all six on the \name test split).
Macro-AUROC is defined in the same way with the area under the ROC curve.

\paragraph{Lineage bootstrap.}
Test images of one lineage are correlated, so intervals resample lineages. One replicate draws
the 153 test lineages with replacement and keeps all images of every drawn lineage, and a
replicate in which some label has no positive or no negative image is redrawn. We keep 1{,}000
replicates with a fixed seed. The 95\% interval of a model is the 2.5th to 97.5th percentile of
its replicate scores. For a difference between two models we subtract their scores on the same
replicates and take the percentiles of the difference, which is the paired interval used
throughout the paper.

\paragraph{Decision rules.}
The frozen plan fixed three rules before any test evaluation. (1) Selection: every
hyperparameter, checkpoint, regularisation strength and ensemble weight is chosen on the
validation split, and each final configuration is scored on test once. (2) Dense tasks: a model
family is called best only if it has the best mean over two seeds and every seed of it is above
every seed of the runner-up; otherwise the result is a tie. (3) Classification: a model wins
only if the paired 95\% interval of its difference to the runner-up excludes zero. The
selected models of \mainref{sec:main}{Sec.~5.1} follow rule (1), and rules (2) and (3) decide
whether the paper calls a difference a win or a tie.

\paragraph{Checkpoint and operating point.}
Dense models keep the checkpoint with the best validation fitness,
$0.1\,\mathrm{mAP}_{50}+0.9\,\mathrm{mAP}_{50:95}$, except the DENTEX runs, which keep the last
epoch of a fixed schedule because DENTEX has no separate selection split in our protocol. The
precision and recall in \cref{tab:app_runs} are read at the confidence that Ultralytics
chooses to maximise F1, and they are reported for completeness only.

\begin{table}[!htbp]
\centering\scriptsize
\caption{\textbf{Training-speed probe} before the plan was frozen: images per second for a short training run on the GPU under the memory cap. The probe set the model sizes of the frozen plan.}
\label{tab:app_speed}
\begin{tabular}{lcrrr}
\toprule
Model & input & images & seconds & images/s \\
\midrule
YOLO11n & 640 & 249 & 45.6 & 5.47 \\
YOLO11s & 640 & 249 & 58.4 & 4.27 \\
YOLO11m & 640 & \multicolumn{3}{c}{out of memory under the cap} \\
YOLO11s & 1024 & 249 & 114.3 & 2.18 \\
YOLO11s-seg & 640 & 222 & 84.3 & 2.63 \\
YOLO11m-seg & 640 & 222 & 115.9 & 1.92 \\
RT-DETR-l & 640 & \multicolumn{3}{c}{out of memory under the cap} \\
\bottomrule
\end{tabular}
\end{table}

\paragraph{Compute probe.}
Before the plan was frozen we timed a short training run of every candidate on the GPU
under the memory cap (\cref{tab:app_speed}). YOLO11n and YOLO11s trained at 5.47 and 4.27
images per second at 640 pixels, YOLO11s at 1{,}024 pixels at 2.18, and YOLO11m and RT-DETR-l
ran out of memory at the probe batch. These numbers fixed YOLO11s at 640 pixels as the main
dense model. The larger YOLO11m was added later at batch 4, where it fits for detection, and
its segmentation variant fell back to batch 2 (\cref{sec:training}).

\section{Full results}
\label{sec:fullresults}
This section holds the results that the main text summarises. \Cref{tab:supp_cls} lists
every IO-CLS read-out, \cref{tab:supp_px} the panoramic per-class AP$_{50}$ for every
trained model and seed, \cref{tab:supp_attempts} every detection and segmentation attempt
with the validation score used for selection, \cref{tab:supp_io} the IO-DET per-class
AP$_{50}$, and \cref{tab:supp_tail} the long-tail breakdown. All values are generated from
the released result files.

\begin{table*}[t]
\centering\scriptsize
\caption{\textbf{IO-CLS, all read-outs} (\%): validation and test macro-AP, and test AP per label. Fine-tuned rows average the probabilities of the available seeds.}
\label{tab:supp_cls}
\begin{tabular}{lcccccccc}
\toprule
Model & val & test & calculus & caries & gingivitis & hypodontia & discoloration & mouth ulcer \\
\midrule
ViT-S/14, last layer & 76.9 & 65.9 & 47.4 & 42.6 & 76.2 & 93.7 & 44.2 & 91.5 \\
ViT-S/14, DINOv2 linear eval & 80.4 & 75.9 & 62.4 & 66.9 & 83.9 & 96.6 & 50.2 & 95.4 \\
ViT-S/14, full-depth lattice & 83.7 & 82.3 & 62.8 & 83.1 & 87.8 & 97.6 & 67.0 & 95.2 \\
ViT-B/14, last layer & 76.0 & 69.3 & 55.6 & 48.9 & 81.2 & 97.4 & 35.5 & 97.3 \\
ViT-B/14, DINOv2 linear eval & 82.2 & 78.9 & 61.2 & 78.7 & 86.2 & 96.7 & 53.2 & 97.3 \\
ViT-B/14, full-depth lattice & 85.9 & 81.4 & 64.1 & 83.4 & 87.9 & 97.2 & 59.3 & 96.9 \\
ConvNeXt-T, last layer & 79.4 & 73.7 & 52.1 & 73.2 & 80.0 & 97.1 & 49.7 & 90.4 \\
ConvNeXt-T, DINOv2 linear eval & 80.4 & 75.9 & 52.8 & 75.0 & 81.9 & 97.4 & 56.9 & 91.5 \\
ConvNeXt-T, full-depth lattice & 82.1 & 79.9 & 62.9 & 74.1 & 84.8 & 97.7 & 64.4 & 95.4 \\
Multi-encoder lattice (C1) & 86.6 & 83.1 & 63.4 & 76.5 & 87.1 & 97.5 & 75.8 & 98.4 \\
FT ConvNeXt-T (seed avg.) & 85.4 & 78.2 & 57.4 & 63.1 & 84.9 & 98.2 & 68.5 & 97.0 \\
FT ViT-S/14 (seed avg.) & 75.4 & 71.3 & 59.7 & 44.8 & 83.3 & 96.9 & 47.0 & 96.2 \\
C2 ensemble & 88.0 & 83.3 & 61.4 & 79.0 & 87.8 & 97.9 & 74.5 & 98.9 \\
\bottomrule
\end{tabular}
\end{table*}

\begin{table*}[t]
\centering\scriptsize
\caption{\textbf{Panoramic per-class test AP$_{50}$} (\%), classes sorted by PX-DET training instances (n). Classes are the source labels. DET: PX-DET boxes, SEG: PX-SEG masks, 11n/11s/11m: YOLO11 sizes, +D1: with re-exports, s0/s1: seeds. --: class absent from that test split. $^\dagger$Fewer than 10 PX-DET test boxes (low support).}
\label{tab:supp_px}
\setlength{\tabcolsep}{3pt}
\resizebox{\textwidth}{!}{%
\begin{tabular}{lrcccccccccc}
\toprule
Class & n & DET 11m s0 & DET 11m s1 & DET 11n s0 & DET 11s s0 & DET 11s s1 & DET 11s+D1 s0 & SEG 11m s0 & SEG 11n s0 & SEG 11s s0 & SEG 11s s1 \\
\midrule
Filling & 14{,}373 & 65.6 & 66.2 & 53.9 & 59.6 & 62.3 & 62.9 & 49.4 & 41.9 & 50.5 & 48.6 \\
impacted tooth & 8{,}272 & 95.2 & 94.7 & 93.1 & 94.1 & 94.1 & 94.2 & 91.9 & 93.1 & 94.4 & 94.8 \\
Root Canal Treatment & 4{,}502 & 69.9 & 69.0 & 62.5 & 69.0 & 69.2 & 69.4 & 60.3 & 57.4 & 65.6 & 63.9 \\
Crown & 3{,}021 & 79.4 & 80.2 & 74.9 & 79.0 & 79.3 & 80.5 & 73.4 & 70.0 & 75.0 & 75.1 \\
Caries & 2{,}918 & 21.8 & 21.9 & 2.5 & 15.7 & 12.6 & 17.3 & 9.8 & 0.6 & 9.5 & 6.0 \\
Bone Loss & 2{,}119 & 19.7 & 20.3 & 19.2 & 18.3 & 22.3 & 17.2 & 4.0 & 7.4 & 9.1 & 8.9 \\
Missing teeth & 1{,}029 & 21.9 & 20.7 & 12.4 & 22.9 & 20.8 & 22.7 & 2.8 & 1.1 & 3.5 & 3.4 \\
Periapical lesion & 995 & 12.3 & 10.2 & 1.1 & 7.5 & 7.8 & 10.8 & 1.8 & 0.7 & 4.4 & 5.9 \\
Root Piece & 609 & 41.0 & 42.9 & 21.5 & 43.4 & 40.6 & 47.7 & 8.7 & 4.2 & 19.1 & 15.8 \\
Implant & 549 & 92.2 & 91.1 & 77.7 & 92.0 & 91.1 & 93.3 & 96.5 & 83.6 & 92.1 & 91.3 \\
Mandibular Canal & 255 & 36.2 & 38.3 & 33.9 & 35.0 & 37.5 & 34.2 & -- & -- & -- & -- \\
maxillary sinus & 188 & 30.7 & 27.7 & 29.7 & 35.2 & 36.9 & 32.0 & -- & -- & -- & -- \\
post - core & 170 & 27.0 & 22.8 & 6.4 & 15.7 & 16.7 & 16.0 & 6.2 & 2.8 & 13.9 & 7.2 \\
wire & 159 & 32.7 & 29.5 & 28.9 & 23.9 & 25.6 & 22.1 & 26.0 & 26.3 & 24.2 & 31.5 \\
Primary teeth & 158 & 31.7 & 42.1 & 18.9 & 31.9 & 31.5 & 32.3 & 7.7 & 22.9 & 27.9 & 25.0 \\
orthodontic brackets & 97 & 34.1 & 26.6 & 27.1 & 30.2 & 28.8 & 27.3 & 26.7 & 26.8 & 38.5 & 32.5 \\
Retained root & 56 & 35.0 & 20.1 & 14.4 & 36.5 & 20.5 & 23.8 & 6.9 & 0.8 & 6.8 & 4.7 \\
metal band & 40 & 3.1 & 7.0 & 1.9 & 1.4 & 1.3 & 2.5 & 6.2 & 4.0 & 4.1 & 1.5 \\
Supra Eruption$^\dagger$ & 34 & 0.7 & 0.3 & 0.0 & 0.2 & 0.4 & 0.1 & 0.3 & 0.0 & 0.2 & 0.3 \\
attrition$^\dagger$ & 33 & 0.0 & 0.0 & 0.0 & 0.0 & 0.0 & 0.0 & 0.0 & 0.0 & 0.0 & 0.0 \\
abutment$^\dagger$ & 25 & 0.1 & 3.2 & 0.0 & 0.0 & 0.0 & 0.0 & 1.6 & 0.0 & 0.0 & 0.0 \\
Permanent Teeth$^\dagger$ & 9 & 4.4 & 2.2 & 0.0 & 2.4 & 10.2 & 1.4 & 0.0 & 0.0 & 0.8 & 0.3 \\
gingival former$^\dagger$ & 8 & 1.0 & 0.0 & 0.0 & 0.0 & 0.0 & 0.0 & 8.3 & 0.0 & 0.0 & 0.0 \\
plating$^\dagger$ & 8 & -- & -- & -- & -- & -- & -- & -- & -- & -- & -- \\
Malaligned$^\dagger$ & 7 & 0.0 & 0.0 & 0.0 & 0.0 & 0.0 & 0.0 & 0.0 & 0.0 & 0.0 & 0.0 \\
Fracture teeth$^\dagger$ & 6 & 0.0 & 0.0 & 0.0 & 0.0 & 0.0 & 0.0 & 0.0 & 0.0 & 0.0 & 0.0 \\
permanent retainer$^\dagger$ & 6 & 0.6 & 0.8 & 0.0 & 1.1 & 0.7 & 0.2 & 0.3 & 0.0 & 0.3 & 0.2 \\
Cyst$^\dagger$ & 4 & 0.0 & 0.0 & 0.0 & 0.0 & 0.0 & 0.0 & 0.0 & 0.0 & 0.0 & 0.0 \\
TAD$^\dagger$ & 3 & 0.0 & 0.0 & 0.0 & 0.0 & 0.0 & 0.0 & 0.0 & 0.0 & 0.0 & 0.0 \\
Root resorption$^\dagger$ & 3 & -- & -- & -- & -- & -- & -- & -- & -- & -- & -- \\
bone defect$^\dagger$ & 1 & -- & -- & -- & -- & -- & -- & -- & -- & -- & -- \\
\bottomrule
\end{tabular}}
\end{table*}

\begin{table*}[t]
\centering\small
\caption{\textbf{Every detection and segmentation training attempt} (mAP$_{50:95}$ in \%, boxes for IO-DET and PX-DET, masks for PX-SEG). Selection uses the validation column only, and each run is tested once. \checkmark: the family selected on validation for that task. Passes: full passes over the training set.}
\label{tab:supp_attempts}
\begin{tabular}{llcccccc}
\toprule
Task & Model & Seed & Passes & Batch & Val & Test & Selected \\
\midrule
IO-DET & YOLO11n & 0 & 40 & 8 & 12.3 & 14.4 & \checkmark \\
IO-DET & YOLO11n & 1 & 40 & 8 & 12.8 & 15.1 & \checkmark \\
IO-DET & YOLO11s & 0 & 40 & 8 & 13.0 & 15.3 &  \\
IO-DET & YOLO11s & 1 & 40 & 8 & 11.1 & 14.5 &  \\
\midrule
PX-DET & YOLO11s + re-exports (D1) & 0 & 9 & 8 & 16.7 & 13.5 &  \\
PX-DET & YOLO11m & 0 & 20 & 2 & 19.3 & 14.3 & \checkmark \\
PX-DET & YOLO11m & 1 & 20 & 2 & 18.8 & 14.0 & \checkmark \\
PX-DET & YOLO11n & 0 & 20 & 8 & 14.9 & 10.7 &  \\
PX-DET & YOLO11s & 0 & 20 & 8 & 17.2 & 13.5 &  \\
PX-DET & YOLO11s & 1 & 20 & 8 & 17.3 & 13.4 &  \\
\midrule
PX-SEG & YOLO11m & 0 & 20 & 2 & 11.5 & 7.8 &  \\
PX-SEG & YOLO11n & 0 & 20 & 4 & 9.9 & 7.4 &  \\
PX-SEG & YOLO11s & 0 & 20 & 4 & 11.7 & 9.0 & \checkmark \\
PX-SEG & YOLO11s & 1 & 20 & 4 & 10.3 & 8.4 & \checkmark \\
PX-SEG & YOLO11m & 1 & -- & -- & \multicolumn{2}{c}{not trained: seed 0 below YOLO11s on val} & \\
\midrule\multicolumn{8}{p{0.95\textwidth}}{\footnotesize IO-DET YOLO11n seed 1 was added by the amendment of 2026-11-15 14:50, made after the seed-0 test scores of YOLO11n and YOLO11s were known.} \\
\bottomrule
\end{tabular}
\end{table*}

\begin{table}[!htbp]
\centering\small
\caption{\textbf{IO-DET per-class test AP$_{50}$} (\%).}
\label{tab:supp_io}
\resizebox{\columnwidth}{!}{%
\begin{tabular}{lccc}
\toprule
Class & YOLO11s s0 & YOLO11s s1 & YOLO11n \\
\midrule
Caries & 36.5 & 36.2 & 36.7 \\
Ulcer & 45.6 & 44.2 & 42.3 \\
Tooth Discoloration & 32.2 & 28.5 & 28.2 \\
Gingivitis & 34.6 & 36.4 & 33.2 \\
\bottomrule
\end{tabular}}
\end{table}

\begin{table}[!htbp]
\centering\small
\setlength{\tabcolsep}{2pt}
\caption{\textbf{The long tail.} Test mAP$_{50:95}$ (\%) averaged over panoramic classes grouped by training instances: head $\geq$1{,}000 (7), medium 100--999 (8) and tail $<$100 (16) of the 31 classes in PX-DET training. PX-SEG classes are binned by their PX-SEG training instances. Means use the classes present in test and are averaged over seeds.}
\label{tab:supp_tail}
\begin{tabular}{lcccccc}
\toprule
 & \multicolumn{3}{c}{PX-DET (box)} & \multicolumn{3}{c}{PX-SEG (mask)} \\
\cmidrule(lr){2-4}\cmidrule(lr){5-7}
Model & head & med. & tail & head & med. & tail \\
\midrule
YOLO11n & 25.2 & 13.0 & 1.4 & 21.1 & 8.2 & 0.6 \\
YOLO11s & 29.0 & 18.0 & 2.3 & 23.7 & 10.2 & 1.0 \\
YOLO11m & 30.3 & 19.1 & 2.4 & 21.4 & 8.4 & 1.1 \\
YOLO11s + re-exports (D1) & 29.4 & 18.1 & 2.1 & -- & -- & -- \\
\bottomrule
\end{tabular}
\end{table}

\section{Extended results}
\label{sec:app_results}
The tables of \cref{sec:fullresults} report AP$_{50}$ and the selection scores. This section adds
every metric of every dense run, per-class AP$_{50:95}$ on validation and test, the
per-family values behind \mainref{fig:analysis}{Fig.~4}, and the full IO-CLS picture with
per-seed values, paired differences and training curves. All tables are generated by
\texttt{scripts/make\_appendix\_tables.py} from the result files.

\begin{table*}[t]
\centering\scriptsize
\setlength{\tabcolsep}{3.2pt}
\caption{\textbf{Every dense training run} (\%, masks for PX-SEG, boxes otherwise). Passes: full passes over the training set; shards: equal parts of the training set, one per logged epoch, alternated; batch: effective batch. Validation is the split used for selection. DENTEX runs are not selected and keep the last checkpoint, so their test columns hold the score on the 50 DENTEX validation images. The L3 run (shipped split) has no copy-free evaluation, and both column groups hold its score on the shipped IO-DET validation split. P / R: precision and recall at the Ultralytics operating point.}
\label{tab:app_runs}
\begin{tabular}{lllcccc|cccc|ccccc}
\toprule
 & & & & & & & \multicolumn{4}{c|}{validation} & \multicolumn{5}{c}{test} \\
Task & Model & Arm & Seed & Passes & Shards & Batch & mAP$_{50:95}$ & mAP$_{50}$ & P & R & mAP$_{50:95}$ & mAP$_{50}$ & mAP$_{75}$ & P & R \\
\midrule
IO-DET & YOLO11n & main & 0 & 40 & 1 & 8 & 12.3 & 31.6 & 39.0 & 37.5 & 14.4 & 35.1 & 9.0 & 40.6 & 41.1 \\
IO-DET & YOLO11n & main & 1 & 40 & 1 & 8 & 12.8 & 34.2 & 38.1 & 36.5 & 15.1 & 36.8 & 8.1 & 41.1 & 40.7 \\
IO-DET & YOLO11s & main & 0 & 40 & 1 & 8 & 13.0 & 33.3 & 42.8 & 35.7 & 15.3 & 37.2 & 8.6 & 53.9 & 37.4 \\
IO-DET & YOLO11s & main & 1 & 40 & 1 & 8 & 11.1 & 31.0 & 37.8 & 31.1 & 14.5 & 36.3 & 8.0 & 44.6 & 41.4 \\
IO-DET & YOLO11s & shipped split & 0 & 40 & 1 & 8 & 29.0 & 69.3 & 67.3 & 65.6 & 29.0 & 69.3 & 16.3 & 67.3 & 65.6 \\
\midrule
PX-DET & YOLO11s & D1 & 0 & 9 & 4 & 8 & 16.7 & 30.8 & 40.1 & 40.9 & 13.5 & 25.3 & 13.3 & 41.0 & 34.6 \\
PX-DET & YOLO11m & main & 0 & 20 & 4 & 2 & 19.3 & 34.8 & 45.8 & 47.2 & 14.3 & 27.0 & 13.4 & 51.9 & 36.2 \\
PX-DET & YOLO11m & main & 1 & 20 & 4 & 2 & 18.8 & 35.7 & 49.8 & 44.2 & 14.0 & 26.3 & 13.4 & 48.4 & 36.3 \\
PX-DET & YOLO11n & main & 0 & 20 & 1 & 8 & 14.9 & 27.1 & 42.5 & 34.6 & 10.7 & 20.7 & 9.7 & 33.3 & 27.9 \\
PX-DET & YOLO11s & main & 0 & 20 & 2 & 8 & 17.2 & 31.4 & 46.4 & 43.5 & 13.5 & 25.5 & 13.1 & 49.8 & 33.4 \\
PX-DET & YOLO11s & main & 1 & 20 & 2 & 8 & 17.3 & 32.5 & 36.2 & 42.1 & 13.4 & 25.4 & 12.6 & 39.8 & 36.1 \\
\midrule
PX-SEG & YOLO11m-seg & main & 0 & 20 & 4 & 2 & 11.5 & 25.5 & 28.9 & 32.4 & 7.8 & 18.8 & 5.6 & 35.0 & 23.6 \\
PX-SEG & YOLO11n-seg & main & 0 & 20 & 1 & 4 & 9.9 & 22.1 & 40.7 & 28.0 & 7.4 & 17.1 & 5.5 & 32.7 & 19.8 \\
PX-SEG & YOLO11s-seg & main & 0 & 20 & 2 & 4 & 11.7 & 26.0 & 39.5 & 32.5 & 9.0 & 20.8 & 6.9 & 32.7 & 26.3 \\
PX-SEG & YOLO11s-seg & main & 1 & 20 & 2 & 4 & 10.3 & 22.4 & 32.1 & 33.7 & 8.4 & 19.9 & 6.2 & 39.9 & 25.4 \\
\midrule
L1 swap & YOLO11n & clean & 0 & 15 & 1 & 8 & 13.4 & 24.5 & 31.5 & 33.2 & 9.9 & 19.4 & 9.1 & 25.2 & 25.6 \\
L1 swap & YOLO11n & clean & 1 & 15 & 1 & 8 & 13.9 & 25.9 & 36.3 & 35.7 & 10.4 & 20.4 & 9.5 & 26.4 & 28.8 \\
L1 swap & YOLO11n & leaky & 0 & 15 & 1 & 8 & 13.4 & 24.6 & 35.5 & 30.5 & 10.5 & 20.2 & 10.0 & 30.0 & 24.2 \\
L1 swap & YOLO11n & leaky & 1 & 15 & 1 & 8 & 13.6 & 25.9 & 37.2 & 33.7 & 11.3 & 21.6 & 10.9 & 35.7 & 29.1 \\
\midrule
DENTEX & YOLO11s & COCO init & 0 & 40 & 1 & 8 & -- & -- & -- & -- & 39.0 & 56.5 & 44.9 & 63.8 & 57.1 \\
DENTEX & YOLO11s & COCO init & 1 & 40 & 1 & 8 & -- & -- & -- & -- & 36.7 & 53.6 & 46.8 & 49.8 & 53.5 \\
DENTEX & YOLO11s & \name init & 0 & 40 & 1 & 8 & -- & -- & -- & -- & 39.6 & 59.8 & 48.0 & 60.1 & 61.9 \\
DENTEX & YOLO11s & \name init & 1 & 40 & 1 & 8 & -- & -- & -- & -- & 41.4 & 61.7 & 48.1 & 65.4 & 57.5 \\
\bottomrule
\end{tabular}
\end{table*}

\paragraph{All dense runs.}
\Cref{tab:app_runs} lists every dense run with its configuration and all metrics. Validation
and test scores differ in a consistent way per task. On PX-DET every model scores higher on
validation than on test (YOLO11s 17.2 and 17.3 against 13.5 and 13.4 mAP$_{50:95}$, YOLO11m 19.3
against 14.3), and on IO-DET the opposite holds (YOLO11n 12.3 and 12.8 against 14.4 and 15.1).
The validation splits are smaller and drawn from fewer lineages, so their class mix can differ
from test. The gap is not a sign of selection on test, because no test score fed back into a
choice. The
gap is a reason to read small validation differences, such as the IO-DET choice between YOLO11n
and YOLO11s, as ties.

\begin{table*}[t]
\centering\scriptsize
\setlength{\tabcolsep}{2.5pt}
\caption{\textbf{PX-DET box test AP$_{50:95}$ per class} (\%) for every run (11n/11s/11m: YOLO11 size, s0/s1: seed), sorted by PX-DET training instances (n). Classes absent from the test split are omitted. $^\dagger$Low support: fewer than 10 PX-DET test boxes, so the AP is unstable.}
\label{tab:app_pxdet_ap}
\begin{tabular}{llrcccccc}
\toprule
concept & fam. & n & D1 11s s0 & 11m s0 & 11m s1 & 11n s0 & 11s s0 & 11s s1 \\
\midrule
filling & restor. & 14{,}373 & 34.9 & 36.9 & 37.4 & 27.7 & 32.6 & 34.2 \\
impacted tooth & tooth & 8{,}272 & 59.9 & 60.3 & 60.0 & 58.1 & 59.5 & 59.4 \\
root canal treatment & restor. & 4{,}502 & 35.8 & 36.3 & 36.4 & 29.8 & 35.7 & 36.1 \\
crown & restor. & 3{,}021 & 54.6 & 55.7 & 56.2 & 48.5 & 53.7 & 54.5 \\
caries & path. & 2{,}918 & 6.0 & 7.1 & 7.6 & 0.8 & 5.3 & 4.1 \\
bone loss & perio. & 2{,}119 & 7.2 & 8.7 & 9.1 & 7.6 & 8.6 & 9.6 \\
missing tooth & tooth & 1{,}029 & 7.1 & 6.2 & 6.3 & 3.8 & 7.2 & 6.1 \\
periapical lesion & path. & 995 & 3.1 & 3.9 & 2.9 & 0.3 & 2.2 & 2.1 \\
root piece & tooth & 609 & 18.6 & 17.1 & 17.4 & 8.2 & 18.0 & 15.1 \\
implant & restor. & 549 & 51.6 & 51.9 & 49.9 & 37.4 & 49.8 & 51.1 \\
mandibular canal & anat. & 255 & 19.3 & 20.3 & 20.7 & 19.4 & 19.2 & 21.4 \\
maxillary sinus & anat. & 188 & 19.9 & 18.7 & 17.4 & 16.9 & 21.7 & 23.6 \\
post-core & restor. & 170 & 5.0 & 10.4 & 10.7 & 2.3 & 6.2 & 6.5 \\
orthodontic wire & restor. & 159 & 9.5 & 15.1 & 13.8 & 10.7 & 9.8 & 11.0 \\
primary tooth & tooth & 158 & 17.4 & 14.9 & 20.1 & 8.8 & 14.4 & 16.1 \\
orthodontic bracket & restor. & 97 & 13.2 & 17.6 & 13.3 & 12.1 & 13.5 & 11.7 \\
retained root & tooth & 56 & 12.0 & 14.1 & 8.1 & 6.2 & 19.1 & 8.1 \\
metal band & restor. & 40 & 0.6 & 0.9 & 3.5 & 0.6 & 0.6 & 0.5 \\
supra-eruption$^\dagger$ & tooth & 34 & 0.0 & 0.3 & 0.2 & 0.0 & 0.1 & 0.2 \\
attrition$^\dagger$ & path. & 33 & 0.0 & 0.0 & 0.0 & 0.0 & 0.0 & 0.0 \\
abutment$^\dagger$ & restor. & 25 & 0.0 & 0.1 & 0.3 & 0.0 & 0.0 & 0.0 \\
permanent tooth$^\dagger$ & tooth & 9 & 0.7 & 2.3 & 1.1 & 0.0 & 0.9 & 4.0 \\
gingival former$^\dagger$ & restor. & 8 & 0.0 & 0.6 & 0.0 & 0.0 & 0.0 & 0.0 \\
malaligned tooth$^\dagger$ & tooth & 7 & 0.0 & 0.0 & 0.0 & 0.0 & 0.0 & 0.0 \\
tooth fracture$^\dagger$ & path. & 6 & 0.0 & 0.0 & 0.0 & 0.0 & 0.0 & 0.0 \\
permanent retainer$^\dagger$ & restor. & 6 & 0.1 & 0.3 & 0.3 & 0.0 & 0.4 & 0.4 \\
cyst$^\dagger$ & path. & 4 & 0.0 & 0.0 & 0.0 & 0.0 & 0.0 & 0.0 \\
temporary anchorage device$^\dagger$ & restor. & 3 & 0.0 & 0.0 & 0.0 & 0.0 & 0.0 & 0.0 \\
\bottomrule
\end{tabular}
\end{table*}

\begin{table}[!htbp]
\centering\scriptsize
\setlength{\tabcolsep}{2.5pt}
\caption{\textbf{PX-SEG mask test AP$_{50:95}$ per class} (\%) for every run (11n/11s/11m: YOLO11 size, s0/s1: seed), sorted by PX-DET training instances (n). Classes absent from the test split are omitted. $^\dagger$Low support: fewer than 10 PX-DET test boxes, so the AP is unstable.}
\label{tab:app_pxseg_ap}
\begin{tabular}{llrcccc}
\toprule
concept & fam. & n & 11m s0 & 11n s0 & 11s s0 & 11s s1 \\
\midrule
filling & restor. & 14{,}373 & 16.5 & 14.5 & 18.1 & 18.0 \\
impacted tooth & tooth & 8{,}272 & 50.5 & 52.7 & 53.9 & 54.1 \\
root canal treatment & restor. & 4{,}502 & 22.0 & 23.1 & 26.7 & 26.8 \\
crown & restor. & 3{,}021 & 36.2 & 35.1 & 40.0 & 38.7 \\
caries & path. & 2{,}918 & 2.5 & 0.1 & 2.6 & 1.5 \\
bone loss & perio. & 2{,}119 & 0.7 & 1.5 & 2.1 & 2.0 \\
missing tooth & tooth & 1{,}029 & 0.7 & 0.3 & 0.7 & 0.8 \\
periapical lesion & path. & 995 & 0.3 & 0.4 & 1.3 & 1.5 \\
root piece & tooth & 609 & 2.5 & 0.8 & 5.5 & 4.9 \\
implant & restor. & 549 & 43.4 & 40.9 & 47.3 & 42.0 \\
post-core & restor. & 170 & 1.6 & 0.7 & 2.7 & 1.8 \\
orthodontic wire & restor. & 159 & 8.6 & 8.0 & 8.0 & 9.0 \\
primary tooth & tooth & 158 & 2.0 & 6.4 & 9.6 & 7.1 \\
orthodontic bracket & restor. & 97 & 4.9 & 6.0 & 10.0 & 7.7 \\
retained root & tooth & 56 & 1.6 & 0.4 & 3.3 & 2.6 \\
metal band & restor. & 40 & 1.6 & 1.3 & 1.1 & 0.5 \\
supra-eruption$^\dagger$ & tooth & 34 & 0.2 & 0.0 & 0.2 & 0.1 \\
attrition$^\dagger$ & path. & 33 & 0.0 & 0.0 & 0.0 & 0.0 \\
abutment$^\dagger$ & restor. & 25 & 0.2 & 0.0 & 0.0 & 0.0 \\
permanent tooth$^\dagger$ & tooth & 9 & 0.0 & 0.0 & 0.2 & 0.2 \\
gingival former$^\dagger$ & restor. & 8 & 5.8 & 0.0 & 0.0 & 0.0 \\
malaligned tooth$^\dagger$ & tooth & 7 & 0.0 & 0.0 & 0.0 & 0.0 \\
tooth fracture$^\dagger$ & path. & 6 & 0.0 & 0.0 & 0.0 & 0.0 \\
permanent retainer$^\dagger$ & restor. & 6 & 0.1 & 0.0 & 0.2 & 0.1 \\
cyst$^\dagger$ & path. & 4 & 0.0 & 0.0 & 0.0 & 0.0 \\
temporary anchorage device$^\dagger$ & restor. & 3 & 0.0 & 0.0 & 0.0 & 0.0 \\
\bottomrule
\end{tabular}
\end{table}

\begin{figure}[!htbp]
\centering
\includegraphics[width=\linewidth]{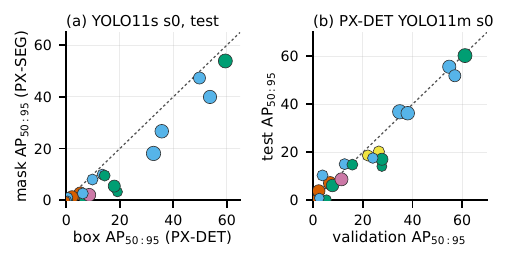}
\caption{\textbf{Per-class AP$_{50:95}$ of the panoramic models} (\%; one point per class present in test, coloured by family, size growing with training instances). (a) PX-SEG mask AP against PX-DET box AP (YOLO11s, seed 0). (b) Test against validation AP of PX-DET YOLO11m, seed 0. Values from \cref{tab:app_pxdet_ap,tab:app_pxseg_ap,tab:app_pxdet_val_ap}.}
\label{fig:supp_apscatter}
\end{figure}

\paragraph{Panoramic classes.}
Per class, PX-DET follows the frequency and size of the objects (\cref{tab:app_pxdet_ap}).
Large, high-contrast objects score highest for every run: impacted tooth (59.5 and 59.4
AP$_{50:95}$ for the two YOLO11s seeds), crown (53.7 and 54.5) and implant (49.8 and 51.1).
Caries (5.3 and 4.1) and periapical lesion (2.2 and 2.1) score low despite 2{,}918 and 995
training boxes, so frequency alone does not explain the gap. These findings are small and
subtle on a radiograph, and their labels come from a release with no documented annotation
protocol. YOLO11m gains on small dental work such as post-core (10.4 against 6.2 and 6.5),
orthodontic wire (15.1 against 9.8 and 11.0) and orthodontic bracket (17.6 against 13.5 and
11.7). Masks score below boxes for nearly every class (\cref{tab:app_pxseg_ap}). For YOLO11s
seed 0 the gap is small for implant (47.3 mask against 49.8 box AP$_{50:95}$) and impacted tooth
(53.9 against 59.5), and large for filling (18.1 against 32.6) and root piece (5.5 against
18.0).
\Cref{fig:supp_apscatter} plots these per-class values against each other.

\begin{table*}[t]
\centering\scriptsize
\setlength{\tabcolsep}{2.5pt}
\caption{\textbf{PX-DET box validation AP$_{50:95}$ per class} (\%) for every run (11n/11s/11m: YOLO11 size, s0/s1: seed), sorted by PX-DET training instances (n). Classes absent from the validation split are omitted. $^\dagger$Low support: fewer than 10 PX-DET validation boxes, so the AP is unstable.}
\label{tab:app_pxdet_val_ap}
\begin{tabular}{llrcccccc}
\toprule
concept & fam. & n & D1 11s s0 & 11m s0 & 11m s1 & 11n s0 & 11s s0 & 11s s1 \\
\midrule
filling & restor. & 14{,}373 & 34.0 & 34.9 & 35.3 & 26.1 & 31.6 & 32.6 \\
impacted tooth & tooth & 8{,}272 & 61.1 & 61.1 & 60.4 & 59.2 & 60.4 & 60.6 \\
root canal treatment & restor. & 4{,}502 & 38.9 & 38.1 & 38.8 & 31.1 & 37.0 & 37.2 \\
crown & restor. & 3{,}021 & 56.0 & 54.8 & 55.3 & 51.6 & 55.6 & 55.3 \\
caries & path. & 2{,}918 & 5.5 & 6.8 & 7.4 & 0.8 & 3.9 & 4.0 \\
bone loss & perio. & 2{,}119 & 7.9 & 11.4 & 10.5 & 9.0 & 10.4 & 10.2 \\
missing tooth & tooth & 1{,}029 & 6.6 & 7.8 & 6.2 & 4.1 & 5.4 & 5.9 \\
periapical lesion & path. & 995 & 3.4 & 2.3 & 2.8 & 0.3 & 1.6 & 1.5 \\
root piece & tooth & 609 & 24.2 & 27.7 & 25.2 & 12.2 & 21.6 & 18.4 \\
implant & restor. & 549 & 57.7 & 57.0 & 60.5 & 52.8 & 56.6 & 57.6 \\
mandibular canal & anat. & 255 & 24.5 & 26.5 & 19.2 & 24.7 & 30.6 & 32.6 \\
maxillary sinus & anat. & 188 & 23.3 & 22.0 & 23.6 & 20.6 & 32.2 & 21.3 \\
post-core & restor. & 170 & 4.3 & 3.8 & 8.3 & 0.1 & 3.4 & 5.8 \\
orthodontic wire & restor. & 159 & 7.8 & 12.7 & 12.0 & 11.4 & 9.7 & 10.9 \\
primary tooth & tooth & 158 & 10.0 & 15.8 & 14.4 & 21.3 & 12.1 & 10.6 \\
orthodontic bracket & restor. & 97 & 12.6 & 24.0 & 27.5 & 13.7 & 15.1 & 14.6 \\
retained root$^\dagger$ & tooth & 56 & 0.6 & 27.7 & 5.1 & 0.0 & 2.5 & 2.6 \\
metal band & restor. & 40 & 2.9 & 2.5 & 5.7 & 3.2 & 4.8 & 8.0 \\
supra-eruption$^\dagger$ & tooth & 34 & 2.3 & 5.4 & 11.6 & 0.0 & 2.4 & 8.8 \\
attrition$^\dagger$ & path. & 33 & 0.0 & 0.0 & 0.0 & 0.0 & 0.0 & 0.0 \\
abutment$^\dagger$ & restor. & 25 & 0.0 & 0.5 & 3.5 & 0.0 & 0.0 & 0.0 \\
malaligned tooth$^\dagger$ & tooth & 7 & 0.0 & 0.0 & 0.0 & 0.0 & 0.0 & 0.0 \\
tooth fracture$^\dagger$ & path. & 6 & 0.0 & 0.0 & 0.0 & 0.0 & 0.0 & 0.0 \\
\bottomrule
\end{tabular}
\end{table*}

\begin{table}[!htbp]
\centering\scriptsize
\setlength{\tabcolsep}{2.5pt}
\caption{\textbf{PX-SEG mask validation AP$_{50:95}$ per class} (\%) for every run (11n/11s/11m: YOLO11 size, s0/s1: seed), sorted by PX-DET training instances (n). Classes absent from the validation split are omitted. $^\dagger$Low support: fewer than 10 PX-DET validation boxes, so the AP is unstable.}
\label{tab:app_pxseg_val_ap}
\begin{tabular}{llrcccc}
\toprule
concept & fam. & n & 11m s0 & 11n s0 & 11s s0 & 11s s1 \\
\midrule
filling & restor. & 14{,}373 & 15.4 & 14.3 & 17.4 & 17.5 \\
impacted tooth & tooth & 8{,}272 & 51.8 & 54.5 & 55.4 & 55.5 \\
root canal treatment & restor. & 4{,}502 & 22.8 & 24.3 & 28.0 & 27.7 \\
crown & restor. & 3{,}021 & 37.5 & 33.5 & 40.0 & 35.5 \\
caries & path. & 2{,}918 & 1.9 & 0.1 & 2.7 & 1.6 \\
bone loss & perio. & 2{,}119 & 1.0 & 1.5 & 5.0 & 2.4 \\
missing tooth & tooth & 1{,}029 & 0.3 & 0.5 & 0.3 & 0.2 \\
periapical lesion & path. & 995 & 0.4 & 0.1 & 1.1 & 1.2 \\
root piece & tooth & 609 & 2.8 & 1.3 & 4.3 & 3.5 \\
implant & restor. & 549 & 40.5 & 31.4 & 35.7 & 40.9 \\
post-core & restor. & 170 & 1.0 & 0.3 & 0.6 & 0.5 \\
orthodontic wire & restor. & 159 & 4.2 & 9.2 & 13.3 & 5.0 \\
primary tooth & tooth & 158 & 3.9 & 16.5 & 15.7 & 4.7 \\
orthodontic bracket & restor. & 97 & 8.7 & 3.7 & 8.0 & 7.2 \\
retained root$^\dagger$ & tooth & 56 & 0.4 & 0.5 & 3.1 & 0.8 \\
metal band & restor. & 40 & 1.1 & 3.1 & 1.6 & 1.0 \\
supra-eruption$^\dagger$ & tooth & 34 & 1.1 & 3.9 & 1.5 & 1.7 \\
attrition$^\dagger$ & path. & 33 & 0.0 & 0.0 & 0.0 & 0.0 \\
abutment$^\dagger$ & restor. & 25 & 34.6 & 0.0 & 0.0 & 0.0 \\
tooth fracture$^\dagger$ & path. & 6 & 0.0 & 0.0 & 0.0 & 0.0 \\
\bottomrule
\end{tabular}
\end{table}

\paragraph{Validation per class.}
The validation tables (\cref{tab:app_pxdet_val_ap,tab:app_pxseg_val_ap}) are the scores that
selection saw. Rare classes swing strongly between runs on validation, where they have few
instances: retained root reaches 27.7 AP$_{50:95}$ for YOLO11m and 2.5 and 2.6 for the two
YOLO11s seeds. Selection by mean validation mAP over all classes therefore weighs such classes
as much as the head classes, which is one more reason why the frozen rule asks for two seeds
before a win is claimed.

\begin{table}[!htbp]
\centering\scriptsize
\setlength{\tabcolsep}{3pt}
\caption{\textbf{Test AP$_{50:95}$ per clinical family} (\%, class-mean over the classes of the family present in test, per-class values averaged over the available seeds), the values behind panels (a, b) of \mainref{fig:analysis}{Fig.~4}. --: no class of the family in the PX-SEG test split.}
\label{tab:app_families}
\begin{tabular}{llccccc}
\toprule
Task & Model & path. & perio. & tooth & anat. & restor. \\
\midrule
PX-DET box & YOLO11n & 0.2 & 7.6 & 10.6 & 18.2 & 14.1 \\
PX-DET box & YOLO11s & 1.4 & 9.1 & 14.3 & 21.5 & 17.0 \\
PX-DET box & YOLO11m & 2.2 & 8.9 & 14.3 & 19.3 & 18.6 \\
PX-DET box & YOLO11s + D1 & 1.8 & 7.2 & 14.5 & 19.6 & 17.1 \\
PX-SEG mask & YOLO11n & 0.1 & 1.5 & 7.6 & -- & 10.8 \\
PX-SEG mask & YOLO11s & 0.7 & 2.1 & 8.9 & -- & 12.5 \\
PX-SEG mask & YOLO11m & 0.6 & 0.7 & 7.2 & -- & 11.7 \\
\bottomrule
\end{tabular}
\end{table}

\begin{table}[!htbp]
\centering\scriptsize
\setlength{\tabcolsep}{2.5pt}
\caption{\textbf{IO-DET per class}, AP$_{50:95}$ / AP$_{50}$ (\%) on the validation and test splits for every run.}
\label{tab:app_io_ap}
\begin{tabular}{llcccc}
\toprule
split & class & 11n s0 & 11n s1 & 11s s0 & 11s s1 \\
\midrule
val & Caries & 18.0 / 53.1 & 15.1 / 49.7 & 14.6 / 46.2 & 13.1 / 44.7 \\
val & Ulcer & 17.5 / 40.0 & 20.0 / 46.2 & 20.2 / 47.1 & 19.2 / 48.5 \\
val & Tooth Discoloration & 11.2 / 27.2 & 14.1 / 33.8 & 15.1 / 33.4 & 11.0 / 27.2 \\
val & Gingivitis & 2.4 / 6.1 & 2.0 / 7.0 & 2.1 / 6.7 & 1.2 / 3.5 \\
\midrule
test & Caries & 12.0 / 36.7 & 12.0 / 37.6 & 12.0 / 36.5 & 11.8 / 36.2 \\
test & Ulcer & 18.4 / 42.3 & 18.8 / 43.6 & 17.8 / 45.6 & 18.6 / 44.2 \\
test & Tooth Discoloration & 12.9 / 28.2 & 14.1 / 29.2 & 15.2 / 32.2 & 13.0 / 28.5 \\
test & Gingivitis & 14.3 / 33.2 & 15.6 / 36.7 & 16.2 / 34.6 & 14.6 / 36.4 \\
\bottomrule
\end{tabular}
\end{table}

\paragraph{Families and intraoral classes.}
Averaged per family (\cref{tab:app_families}), pathology is the hardest family for both
panoramic tasks (1.4 box and 0.7 mask AP$_{50:95}$ for YOLO11s) and anatomy the easiest for
boxes (21.5). PX-SEG has no anatomy class, because the mandibular canal and maxillary sinus do not occur
in its test split. On IO-DET (\cref{tab:app_io_ap}) the four classes
are close on test, from 11.8 to 18.8 AP$_{50:95}$, but gingivitis scores near zero on validation
for every run (1.2 to 2.4) and near the other classes on test (14.3 to 16.2). Validation holds
only 40 gingivitis boxes, and the whole IO-DET validation split comes from 48 lineages, so a few
hard lineages can dominate it. This disagreement is one more reason to treat the IO-DET
selection as a tie.

\begin{table}[!htbp]
\centering\scriptsize
\setlength{\tabcolsep}{1.8pt}
\caption{\textbf{IO-CLS, every model and seed} (\%). Lattice: full-depth lattice read-out. Dim.: read-out feature size before PCA; $C$: inverse regularisation chosen on validation; CI: 95\% interval from 1{,}000 bootstrap resamples of the 153 test lineages.}
\label{tab:app_cls_full}
\begin{tabular}{lrrcccc}
\toprule
Model & Dim. & $C$ & val AP & test AP & 95\% CI & AUROC \\
\midrule
ViT-S/14, last layer & 384 & 1.0 & 76.9 & 65.9 & [59.3, 74.4] & 88.3 \\
ViT-S/14, linear eval & 1{,}920 & 1.0 & 80.4 & 75.9 & [68.2, 84.0] & 92.4 \\
ViT-S/14, lattice & 9{,}216 & 0.03 & 83.7 & 82.3 & [75.4, 88.9] & 94.7 \\
ViT-B/14, last layer & 768 & 0.1 & 76.0 & 69.3 & [63.3, 77.7] & 90.8 \\
ViT-B/14, linear eval & 3{,}840 & 0.01 & 82.2 & 78.9 & [71.9, 85.9] & 93.4 \\
ViT-B/14, lattice & 18{,}432 & 0.003 & 85.9 & 81.4 & [74.7, 88.1] & 95.0 \\
ConvNeXt-T, last layer & 768 & 0.003 & 79.4 & 73.7 & [67.0, 80.6] & 91.8 \\
ConvNeXt-T, linear eval & 3{,}072 & 0.001 & 80.4 & 75.9 & [68.9, 82.3] & 92.8 \\
ConvNeXt-T, lattice & 27{,}648 & 0.03 & 82.1 & 79.9 & [72.8, 86.3] & 94.3 \\
\midrule
C1 multi-enc. lattice & 3{,}072 & 0.03 & 86.6 & 83.1 & [76.3, 89.6] & 94.4 \\
\midrule
FT ConvNeXt-T, seed 0 & -- & -- & 80.5 & 75.0 & -- & 93.2 \\
FT ConvNeXt-T, seed 1 & -- & -- & 84.6 & 74.6 & -- & 93.8 \\
FT ConvNeXt-T, seed 2 & -- & -- & 85.2 & 79.8 & -- & 93.9 \\
FT ConvNeXt-T, seed avg. & -- & -- & 85.4 & 78.2 & [71.2, 85.5] & 94.4 \\
\midrule
FT ViT-S/14, seed 0 & -- & -- & 76.2 & 68.3 & -- & 91.9 \\
FT ViT-S/14, seed 1 & -- & -- & 74.9 & 68.3 & -- & 90.4 \\
FT ViT-S/14, seed 2 & -- & -- & 67.0 & 65.8 & -- & 90.4 \\
FT ViT-S/14, seed avg. & -- & -- & 75.4 & 71.3 & [64.7, 79.9] & 92.5 \\
C2 ensemble & -- & -- & 88.0 & 83.3 & [76.3, 90.1] & 94.9 \\
\bottomrule
\end{tabular}
\end{table}

\begin{table}[!htbp]
\centering\scriptsize
\setlength{\tabcolsep}{2.5pt}
\caption{\textbf{IO-CLS test AP per label} (\%) for every fine-tuning seed, the seed averages and the two declared candidates. calc.: calculus, ging.: gingivitis, hypo.: hypodontia, discol.: tooth discoloration.}
\label{tab:app_cls_labels}
\begin{tabular}{lcccccc}
\toprule
Model & calc. & caries & ging. & hypo. & discol. & ulcer \\
\midrule
FT ConvNeXt-T, seed 0 & 52.2 & 61.7 & 80.6 & 98.2 & 62.9 & 94.7 \\
FT ConvNeXt-T, seed 1 & 57.7 & 58.8 & 83.5 & 97.9 & 53.1 & 96.6 \\
FT ConvNeXt-T, seed 2 & 63.7 & 62.1 & 85.4 & 98.5 & 70.9 & 98.3 \\
FT ConvNeXt-T, seed avg. & 57.4 & 63.1 & 84.9 & 98.2 & 68.5 & 97.0 \\
FT ViT-S/14, seed 0 & 58.0 & 43.5 & 79.8 & 97.4 & 39.7 & 91.6 \\
FT ViT-S/14, seed 1 & 54.9 & 43.5 & 77.8 & 96.0 & 43.0 & 94.9 \\
FT ViT-S/14, seed 2 & 57.0 & 33.2 & 83.6 & 93.8 & 36.6 & 90.7 \\
FT ViT-S/14, seed avg. & 59.7 & 44.8 & 83.3 & 96.9 & 47.0 & 96.2 \\
C1 multi-enc. lattice & 63.4 & 76.5 & 87.1 & 97.5 & 75.8 & 98.4 \\
C2 ensemble & 61.4 & 79.0 & 87.8 & 97.9 & 74.5 & 98.9 \\
\bottomrule
\end{tabular}
\end{table}

\paragraph{IO-CLS per seed and per label.}
The three fine-tuned ConvNeXt-T seeds reach 75.0, 74.6 and 79.8 test macro-AP, and averaging
their probabilities gives 78.2 (\cref{tab:app_cls_full}). The fine-tuned ViT-S/14 seeds are lower
and more spread on validation (76.2, 74.9 and 67.0). Seed variation of fine-tuning is therefore
as large as some differences between read-outs, which is why fine-tuned rows use the seed
average and why C2 weights the fine-tuned model on validation. Per label
(\cref{tab:app_cls_labels}), hypodontia and mouth ulcer are near ceiling for every model, while
calculus, caries and tooth discoloration separate the models. C1 and C2 lift caries to 76.5 and
79.0 AP, against 63.1 for the fine-tuned ConvNeXt-T average and 44.8 for the fine-tuned ViT-S/14
average.

\begin{table}[!htbp]
\centering\scriptsize
\caption{\textbf{IO-CLS paired differences} in test macro-AP (points), 95\% intervals from a paired bootstrap over test lineages. $^{*}$: the interval excludes zero.}
\label{tab:app_cls_paired}
\begin{tabular}{lc}
\toprule
Difference & 95\% interval \\
\midrule
C2 $-$ ViT-S/14, last layer & [11.3, 22.0]$^{*}$ \\
C2 $-$ ViT-S/14, linear eval & [2.3, 12.2]$^{*}$ \\
C2 $-$ ViT-S/14, full-depth lattice & [-1.6, 4.3] \\
C2 $-$ ViT-B/14, last layer & [7.9, 17.8]$^{*}$ \\
C2 $-$ ViT-B/14, linear eval & [0.0, 8.8]$^{*}$ \\
C2 $-$ ViT-B/14, full-depth lattice & [-1.6, 5.1] \\
C2 $-$ ConvNeXt-T, last layer & [5.5, 14.1]$^{*}$ \\
C2 $-$ ConvNeXt-T, linear eval & [3.8, 11.9]$^{*}$ \\
C2 $-$ ConvNeXt-T, full-depth lattice & [0.4, 6.9]$^{*}$ \\
C2 $-$ C1 multi-encoder lattice & [-1.3, 1.8] \\
C2 $-$ FT ConvNeXt-T, seed average & [1.2, 8.6]$^{*}$ \\
C2 $-$ FT ViT-S/14, seed average & [5.3, 17.7]$^{*}$ \\
\midrule
C1 $-$ ViT-S/14, last layer & [11.2, 21.6]$^{*}$ \\
C1 $-$ ViT-S/14, linear eval & [2.3, 11.9]$^{*}$ \\
C1 $-$ ViT-S/14, full-depth lattice & [-1.8, 4.0] \\
C1 $-$ ViT-B/14, last layer & [7.5, 17.8]$^{*}$ \\
C1 $-$ ViT-B/14, linear eval & [-0.2, 8.2] \\
C1 $-$ ViT-B/14, full-depth lattice & [-1.8, 4.4] \\
C1 $-$ ConvNeXt-T, last layer & [4.8, 13.9]$^{*}$ \\
C1 $-$ ConvNeXt-T, linear eval & [2.8, 11.7]$^{*}$ \\
C1 $-$ ConvNeXt-T, full-depth lattice & [-0.3, 6.8] \\
C1 $-$ FT ConvNeXt-T, seed average & [-0.3, 9.1] \\
C1 $-$ FT ViT-S/14, seed average & [4.3, 18.0]$^{*}$ \\
C1 $-$ C2 (FT ConvNeXt-T + C1) & [-1.8, 1.3] \\
\midrule
ViT-S/14: lattice $-$ last layer (16.3) & [11.2, 19.9]$^{*}$ \\
ViT-B/14: lattice $-$ last layer (12.1) & [6.3, 16.2]$^{*}$ \\
ConvNeXt-T: lattice $-$ last layer (6.2) & [2.8, 9.0]$^{*}$ \\
\bottomrule
\end{tabular}
\end{table}

\paragraph{Paired differences.}
\Cref{tab:app_cls_paired} gives every paired interval behind the IO-CLS ties of
\mainref{sec:main}{Sec.~5.1}. C2 is above every last-layer and linear-evaluation read-out, the
ConvNeXt-T lattice and both fine-tuned models, and tied with the ViT-S/14 lattice, the ViT-B/14
lattice and C1. C1 is tied with more models than C2, including the fine-tuned ConvNeXt-T average
and the ViT-B/14 linear-evaluation read-out. The lattice gain over the last layer is significant
for every encoder.

\begin{table}[!htbp]
\centering\scriptsize
\setlength{\tabcolsep}{3pt}
\caption{\textbf{Fine-tuning curves.} Validation macro-AP (\%) after each epoch for every fine-tuning run (CNX-T: ConvNeXt-T, ViT-S: DINOv2 ViT-S/14, s: seed). Bold: the epoch kept; its test macro-AP is in the last row.}
\label{tab:app_cls_curves}
\begin{tabular}{ccccccc}
\toprule
epoch & CNX-T s0 & CNX-T s1 & CNX-T s2 & ViT-S s0 & ViT-S s1 & ViT-S s2 \\
\midrule
1 & 73.7 & 73.3 & 76.7 & 44.2 & 41.8 & 38.8 \\
2 & 77.1 & 80.8 & 80.8 & 51.4 & 48.3 & 45.3 \\
3 & 80.4 & 81.8 & 81.9 & 56.8 & 56.6 & 49.4 \\
4 & 80.3 & \textbf{84.6} & 81.9 & 62.9 & 59.2 & 48.8 \\
5 & 77.3 & 79.2 & 82.3 & 66.6 & 65.6 & 51.1 \\
6 & 78.7 & 81.7 & \textbf{85.2} & 66.9 & 64.4 & 56.5 \\
7 & 76.6 & 80.3 & 82.8 & 67.6 & 69.7 & 53.1 \\
8 & 78.6 & 80.3 & 82.1 & 70.1 & 72.1 & 58.6 \\
9 & \textbf{80.5} & 82.2 & 82.6 & 70.7 & 70.9 & 61.2 \\
10 & 80.1 & 82.4 & 83.4 & 72.3 & 73.9 & 63.1 \\
11 & 79.0 & 81.9 & 84.2 & 74.2 & 73.1 & 64.4 \\
12 & 79.8 & 81.6 & 83.6 & 74.8 & 74.4 & 66.7 \\
13 & 79.9 & 82.3 & 83.7 & \textbf{76.2} & \textbf{74.9} & 66.3 \\
14 & 79.5 & 82.4 & 83.8 & 75.6 & 74.2 & 66.8 \\
15 & 79.5 & 82.2 & 83.8 & 75.4 & 74.3 & \textbf{67.0} \\
\midrule
test AP & 75.0 & 74.6 & 79.8 & 68.3 & 68.3 & 65.8 \\
\bottomrule
\end{tabular}
\end{table}

\paragraph{Fine-tuning curves.}
ConvNeXt-T reaches its best validation macro-AP early, at epochs 9, 4 and 6 for seeds 0, 1 and
2, and then stays flat or declines (\cref{tab:app_cls_curves}). ViT-S/14 peaks late, at epochs
13, 13 and 15, close to the end of the 15-epoch schedule. The fine-tuned ViT-S/14 may thus be
under-trained at the frozen schedule, and its low score should not be read as a
ceiling for fine-tuned ViTs on IO-CLS. We kept the schedule because the plan froze it before any
test evaluation.

\begin{table}[!htbp]
\centering\scriptsize
\setlength{\tabcolsep}{2.5pt}
\caption{\textbf{IO-CLS read-outs under repeated lineage-level cross-validation} (macro-AP, \%; 3 repeats of 5-fold CV over 519 lineages, the largest lineage kept in training). Mean $\pm$ s.d. and range over folds. Best $-$ read-out: fold-paired 95\% interval. \cmark: top tier (interval includes zero). C is fixed from the original validation split.}
\label{tab:app_cls_cv}
\begin{tabular*}{\columnwidth}{@{\extracolsep{\fill}}lcccc}
\toprule
Read-out & macro-AP & range & best $-$ this & tier \\
\midrule
C1 multi-encoder lattice & 87.4 $\pm$ 3.2 & [81.2, 91.1] & -- & \cmark \\
ViT-B/14, lattice & 86.2 $\pm$ 3.2 & [80.4, 90.4] & [0.7, 1.7] &  \\
ViT-S/14, lattice & 84.6 $\pm$ 3.2 & [77.9, 87.8] & [2.3, 3.3] &  \\
ConvNeXt-T, lattice & 83.6 $\pm$ 3.3 & [75.0, 88.3] & [3.0, 4.6] &  \\
ViT-B/14, linear eval & 82.2 $\pm$ 3.9 & [74.7, 88.5] & [4.1, 6.4] &  \\
ConvNeXt-T, linear eval & 80.1 $\pm$ 3.4 & [71.0, 83.9] & [6.1, 8.5] &  \\
ViT-S/14, linear eval & 78.6 $\pm$ 3.3 & [72.3, 83.3] & [7.6, 10.0] &  \\
ConvNeXt-T, last layer & 77.4 $\pm$ 3.6 & [69.2, 82.3] & [8.5, 11.4] &  \\
ViT-B/14, last layer & 74.8 $\pm$ 4.3 & [65.3, 80.1] & [11.1, 14.0] &  \\
ViT-S/14, last layer & 70.9 $\pm$ 3.6 & [66.2, 77.5] & [14.8, 18.1] &  \\
\bottomrule
\end{tabular*}
\end{table}

\paragraph{Lineage-level cross-validation.}
A dated plan amendment repeated the IO-CLS evaluation of the frozen read-outs with lineage-level
5-fold cross-validation (3 repeats; the largest lineage stays in training, as in the split; the
regularisation chosen on the original validation split is kept). The ordering of the fixed split
holds: for every encoder the full-depth lattice scores above the linear-evaluation descriptor,
which scores above the last layer (\cref{tab:app_cls_cv}). C1 is first at 87.4 $\pm$ 3.2 macro-AP,
1.2 points above the ViT-B/14 lattice, and the fold-paired intervals of all other read-outs
exclude zero. These intervals treat overlapping folds as independent, so they are descriptive,
and the top of the ranking is better read as a narrow tier led by C1 and the ViT-B/14 lattice. The
fine-tuned networks and C2 need training and are not part of this check.

\begin{table}[!htbp]
\centering\scriptsize
\setlength{\tabcolsep}{2.5pt}
\caption{\textbf{Training-free references} (amendment of 2026-11-16). Zero-shot prompt sets: T1 ``a photo of \{label\}.'', T2 ``an intraoral photograph showing \{label\}.'', T3 ``a clinical photograph of the mouth with \{label\}.'', T4 the mean of T1--T3. Bold: selected on validation. Only the selected candidate is tested. SAM rows: box mAP recomputed / as recorded for the YOLO11s run, which must agree because only the masks change. The SAM run was stopped by the authors after seed 0.}
\label{tab:app_trainfree}
\begin{tabular*}{\columnwidth}{@{\extracolsep{\fill}}llccc}
\toprule
\multicolumn{5}{l}{\textit{IO-CLS zero-shot (macro-AP, \%; chance on test: 17.6)}} \\
Model & prompts & val & test & test AUROC \\
\midrule
BiomedCLIP~\cite{zhang2025multimodal} & T1 & 20.4 & -- & -- \\
BiomedCLIP~\cite{zhang2025multimodal} & T2 & 19.8 & -- & -- \\
BiomedCLIP~\cite{zhang2025multimodal} & T3 & 21.9 & -- & -- \\
BiomedCLIP~\cite{zhang2025multimodal} & T4 & 20.3 & -- & -- \\
CLIP ViT-B/16~\cite{radford2021learning} & T1 & 19.7 & -- & -- \\
CLIP ViT-B/16~\cite{radford2021learning} & T2 & 21.9 & -- & -- \\
CLIP ViT-B/16~\cite{radford2021learning} & T3 & \textbf{22.2} & 21.0 & 43.4 \\
CLIP ViT-B/16~\cite{radford2021learning} & T4 & 22.1 & -- & -- \\
\midrule
\multicolumn{5}{l}{\textit{PX-SEG, YOLO11s boxes + SAM ViT-B~\cite{kirillov2023segment} masks (mAP$_{50:95}$, \%)}} \\
Run & split & SAM mask & YOLO11s mask & box (check) \\
\midrule
YOLO11s seed 0 & val & 8.8 & 11.7 & 15.6 / 15.6 \\
YOLO11s seed 0 & test & 6.6 & 9.0 & 12.0 / 12.0 \\
\bottomrule
\end{tabular*}
\end{table}

\paragraph{Training-free references.}
A dated amendment of 2026-11-16, made after every other test score was known, added two
references that need no training on \name (\cref{tab:app_trainfree}). For IO-CLS, eight
zero-shot candidates (two CLIP-family models with four prompt sets) score each label by the
cosine similarity between the image and the label prompt. Validation selected CLIP ViT-B/16 with
prompt set T3. On test it reaches 21.0 macro-AP, close to the 17.6 of a constant score, and a
macro-AUROC of 43.4, below chance, so the six intraoral labels are not recoverable from generic
image-text alignment. A first run loaded the CLIP weights with the wrong activation function.
It was discarded and the whole procedure re-run, and both runs are logged in the plan. Both
models ran from a local copy, and no image left the machine.
For PX-SEG, SAM ViT-B prompted with the boxes of the YOLO11s run, whose box mAP the pipeline
reproduces exactly, gives masks that score below the YOLO11s masks on validation and on the
seed-0 test split (\cref{tab:app_trainfree}). We stopped the run before seed 1.

\section{Leakage experiments}
\label{sec:supp_leak}
\begin{figure*}[!htbp]
\centering
\includegraphics[width=\linewidth]{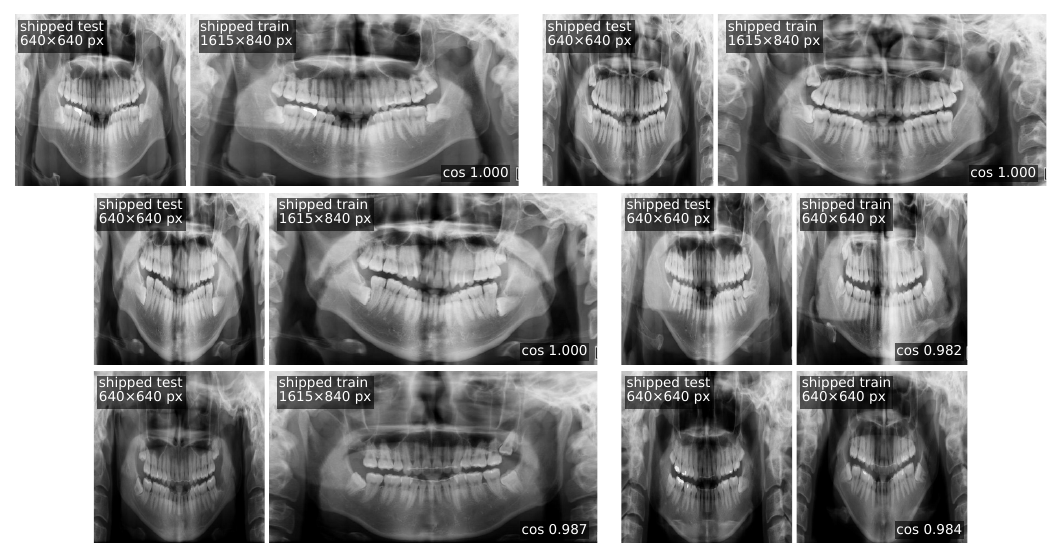}
\caption{\textbf{Copies across the shipped panoramic splits.} Pairs of a shipped test file and a shipped training file of the same lineage, with the cosine similarity of the linking descriptor and the stored image size. Top row and left of the middle row: the test file is a 640$\times$640 re-export of a training radiograph. Remaining pairs: different copy families joined by descriptor edges at or above the 0.981 threshold. Under our lineages, 96.1\% of the shipped test images have a copy in the shipped training split. No shown image has burned-in patient text, and no file name is used.}
\label{fig:supp_leakpx}
\end{figure*}

\mainref{sec:leak}{Sec.~5.2} reports what leaked splits change. Here we give the design of each analysis,
declared in the frozen plan, and all values (\cref{tab:supp_leak}). \Cref{fig:supp_leakpx} shows what
the copies behind L1 look like in the shipped panoramic split.

\paragraph{L1, controlled swap.}
The PX-DET validation and test splits stay fixed. The leaky training set replaces 1{,}602
randomly chosen canonical training radiographs with the 1{,}602 re-exports of test
radiographs. The clean control replaces the same images with re-exports of training
radiographs, so both arms have 4{,}150 images of the same type. After the swap, 1{,}003 of
the 1{,}062 test lineages and 1{,}127 of the 1{,}186 test images have a copy in the leaky
training set. Both arms train YOLO11n at 640 pixels for 15 passes. Both seeds are in
\cref{tab:supp_leak}, and the inflation is the paired difference of test mAP$_{50:95}$.

\paragraph{L2, intraoral hash split.}
The same frozen read-outs are trained on the hash-deduplicated IO-CLS split of the preliminary composite and on
our lineage split, and both are scored on the test images the two test sets share.

\paragraph{L3, shipped IO-DET split.}
YOLO11s is trained with our recipe on the shipped IO-DET training split and scored on the
shipped validation split, 61.1\% of which has a training copy under strict links (97.2\% with
recall links). Its images differ from our
test split, so this row is shown for scale only.

\paragraph{L4, cross-task leakage.}
When each intraoral task keeps its own split, a test image of one task can have a copy in
the training split of the other. The shares are reported in \mainref{tab:audit}{Tab.~3}.

\begin{table*}[t]
\centering\small
\caption{\textbf{Leakage experiments} (detection mAP$_{50:95}$ and classification macro-AP, \%). L1 keeps the test set and the training-set size fixed and swaps in copies of test images, L2 scores both models on the test images the two splits share, and L3 compares different evaluation images for scale. $\Delta$ is computed from unrounded scores.}
\label{tab:supp_leak}
\begin{tabular}{llccc}
\toprule
Setting & Test images & lineage-disjoint train & leaky train & $\Delta$ \\
\midrule
L1 controlled swap, seed 0 (YOLO11n) & same 1{,}186 & 9.9 & 10.5 & +0.7 \\
L1 controlled swap, seed 1 (YOLO11n) & same 1{,}186 & 10.4 & 11.3 & +0.9 \\
L2 IO-CLS hash vs lineage split (ViT-B/14 lattice) & 132 shared & 87.0 & 96.5 & +9.4 \\
L3 IO-DET shipped split vs ours (YOLO11s) & different & 14.9 & 29.0 & +14.1 \\
\bottomrule
\end{tabular}

\end{table*}

\section{DENTEX transfer protocol}
\label{sec:supp_dentex}
DENTEX~\cite{hamamci2023dentex} ships 705 fully labelled training images, 50 validation
images with the four diagnosis classes, and test images whose labels follow a different
clinical scheme. We therefore train on the training images and evaluate once, with the last
checkpoint, on the validation images that have no copy in \name. The copy check embeds every
DENTEX image with the panoramic linking descriptor and compares it with all 13{,}932 \name
panoramic files at the 0.981 threshold. Both arms share the recipe (YOLO11s, 640 pixels, 40
epochs, batch 8) and differ only in their initial weights. \Cref{tab:supp_dentex} lists the
values per seed.

\begin{table}[!htbp]
\centering\small
\setlength{\tabcolsep}{3pt}
\caption{\textbf{\name as training data: transfer to DENTEX}~\cite{hamamci2023dentex} (4 diagnosis classes, YOLO11s, 640\,px, 40 epochs, last checkpoint, trained on the 705 official training images, evaluated on the 50 official validation images with no copy in \name). Box mAP in \%, mean over seeds and per-seed mAP$_{50:95}$.}
\label{tab:supp_dentex}
\begin{tabular}{lccc}
\toprule
Initialisation & mAP$_{50:95}$ & mAP$_{50}$ & per seed \\
\midrule
COCO pretraining & 37.9 & 55.1 & 39.0, 36.7 \\
\rowcolor{oursbg}\name PX-DET pretraining & 40.5 & 60.7 & 39.6, 41.4 \\
\bottomrule
\end{tabular}
\end{table}

\section{Leakage and transfer, per model and per class}
\label{sec:app_leak}
\Cref{sec:supp_leak,sec:supp_dentex} give the designs and the headline values. Here we break
them down by read-out and by class.

\begin{table}[!htbp]
\centering\scriptsize
\setlength{\tabcolsep}{2.5pt}
\caption{\textbf{L2 for every frozen read-out} (macro-AP, \%). Full test: each model on its own split's test set. Shared: both models on the 132 test images the two splits share; $\Delta$ is the inflation on these shared images, computed from unrounded scores.}
\label{tab:app_leak_cls}
\begin{tabular}{lccccc}
\toprule
 & \multicolumn{2}{c}{full test} & \multicolumn{2}{c}{shared test} & \\
\cmidrule(lr){2-3}\cmidrule(lr){4-5}
Read-out & hash & lineage & hash & lineage & $\Delta$ \\
\midrule
ViT-S/14, last layer & 80.5 & 65.9 & 83.9 & 69.2 & +14.7 \\
ViT-S/14, linear eval & 88.8 & 75.9 & 92.9 & 77.4 & +15.4 \\
ViT-S/14, full-depth lattice & 89.1 & 82.3 & 95.5 & 86.2 & +9.3 \\
ViT-B/14, last layer & 84.6 & 69.3 & 88.8 & 71.5 & +17.3 \\
ViT-B/14, linear eval & 90.2 & 78.9 & 95.3 & 83.0 & +12.3 \\
ViT-B/14, full-depth lattice & 92.1 & 81.4 & 96.5 & 87.0 & +9.4 \\
ConvNeXt-T, last layer & 84.8 & 73.7 & 85.9 & 79.3 & +6.6 \\
ConvNeXt-T, linear eval & 88.3 & 75.9 & 89.4 & 80.9 & +8.5 \\
ConvNeXt-T, full-depth lattice & 88.4 & 79.9 & 92.4 & 84.1 & +8.3 \\
C1 multi-encoder lattice & 92.0 & 83.1 & 95.9 & 84.7 & +11.2 \\
\bottomrule
\end{tabular}
\end{table}

\paragraph{L2 for every read-out.}
Every frozen read-out scores higher when it is trained on the hash-deduplicated split
(\cref{tab:app_leak_cls}). On the test images that both splits share, the inflation ranges from
+6.6 macro-AP for the ConvNeXt-T last layer to +17.3 for the ViT-B/14 last layer, and it is +9.3
and +9.4 for the ViT-S/14 and ViT-B/14 lattices. The full test sets show the same direction,
with the caveat that they contain different images. The hash split would therefore have inflated
every frozen read-out, and the last-layer ViT read-outs more than the lattices. The best read-out
on the shared images is the ViT-B/14 lattice under both splits (96.5 and 87.0), but the hash
split compresses the spread: six read-outs exceed 92 macro-AP there, so differences that are
clear under the lineage split become small.

\begin{table}[!htbp]
\centering\scriptsize
\setlength{\tabcolsep}{3pt}
\caption{\textbf{L1 per class.} PX-DET test AP$_{50:95}$ (\%) of the YOLO11n trained on the copy-free control and on the leaky training set, per seed, on the same 1{,}186 test radiographs.}
\label{tab:app_leak_px}
\begin{tabular}{lcccc}
\toprule
concept & clean s0 & leaky s0 & clean s1 & leaky s1 \\
\midrule
filling & 26.2 & 26.7 & 26.4 & 28.1 \\
impacted tooth & 58.0 & 58.3 & 58.4 & 58.8 \\
root canal treatment & 28.1 & 28.9 & 27.5 & 29.4 \\
crown & 45.6 & 47.7 & 45.3 & 45.8 \\
caries & 1.2 & 1.0 & 0.8 & 0.9 \\
bone loss & 5.8 & 6.0 & 5.6 & 6.3 \\
missing tooth & 4.4 & 3.3 & 4.7 & 6.2 \\
periapical lesion & 0.8 & 0.2 & 0.9 & 0.7 \\
root piece & 8.8 & 8.7 & 8.5 & 9.6 \\
implant & 40.6 & 39.6 & 42.0 & 43.6 \\
mandibular canal & 19.1 & 23.4 & 18.8 & 27.8 \\
maxillary sinus & 14.2 & 23.3 & 17.4 & 21.4 \\
post-core & 0.0 & 0.0 & 0.0 & 0.0 \\
orthodontic wire & 6.6 & 6.7 & 8.4 & 11.8 \\
primary tooth & 6.1 & 11.8 & 10.2 & 10.2 \\
orthodontic bracket & 8.4 & 9.2 & 12.1 & 9.3 \\
retained root & 2.3 & 0.0 & 1.9 & 5.2 \\
metal band & 0.0 & 0.0 & 1.4 & 1.7 \\
supra-eruption & 0.0 & 0.0 & 0.0 & 0.0 \\
attrition & 0.0 & 0.0 & 0.0 & 0.0 \\
abutment & 0.0 & 0.0 & 0.0 & 0.0 \\
permanent tooth & 0.0 & 0.0 & 0.0 & 0.0 \\
gingival former & 0.0 & 0.0 & 0.0 & 0.0 \\
malaligned tooth & 0.0 & 0.0 & 0.0 & 0.0 \\
tooth fracture & 0.0 & 0.0 & 0.0 & 0.0 \\
permanent retainer & 0.0 & 0.0 & 0.0 & 0.0 \\
cyst & 0.0 & 0.0 & 0.0 & 0.0 \\
temporary anchorage device & 0.0 & 0.0 & 0.0 & 0.0 \\
\bottomrule
\end{tabular}
\end{table}

\paragraph{L1 per class.}
The controlled swap changes some classes much more than others (\cref{tab:app_leak_px}). The head
classes barely move: impacted tooth goes from 58.0 to 58.3 AP$_{50:95}$ for seed 0 and from 58.4
to 58.8 for seed 1, and filling from 26.2 to 26.7 and from 26.4 to 28.1. The anatomy classes gain
most in both seeds: the mandibular canal goes from 19.1 to 23.4 and from 18.8 to 27.8, and the
maxillary sinus from 14.2 to 23.3 and from 17.4 to 21.4. These classes have a few hundred training
boxes, and a copy of the test radiograph in training plausibly shows the model the exact outline
to be found. Many tail classes are at zero AP in both arms, so the overall mAP gain of
\mainref{sec:leak}{Sec.~5.2} averages large gains on a few classes with small changes in either
direction on the rest. A leaked split can therefore change which classes look solved, not only the mean.

\begin{table}[!htbp]
\centering\scriptsize
\setlength{\tabcolsep}{2.5pt}
\caption{\textbf{DENTEX per class}, AP$_{50:95}$ / AP$_{50}$ (\%) on the 50 validation images (182 boxes), per initialisation and seed. Boxes: evaluation boxes of the class.}
\label{tab:app_dentex}
\begin{tabular}{lrcccc}
\toprule
class & boxes & COCO s0 & COCO s1 & \name s0 & \name s1 \\
\midrule
Impacted & 40 & 57.8 / 84.8 & 61.8 / 89.6 & 57.7 / 88.7 & 60.1 / 88.3 \\
Caries & 101 & 30.1 / 42.1 & 26.6 / 38.3 & 29.5 / 43.1 & 30.9 / 45.5 \\
Periapical Lesion & 9 & 25.9 / 38.7 & 17.4 / 30.0 & 27.2 / 42.3 & 25.1 / 44.1 \\
Deep Caries & 32 & 42.3 / 60.4 & 41.0 / 56.6 & 43.9 / 65.0 & 49.5 / 69.1 \\
\bottomrule
\end{tabular}
\end{table}

\paragraph{DENTEX per class.}
On DENTEX (\cref{tab:app_dentex}) the clearest change from \name initialisation is on deep caries,
where both \name seeds (43.9 and 49.5 AP$_{50:95}$) are above both COCO seeds (42.3 and 41.0), and
the same holds for AP$_{50}$ (65.0 and 69.1 against 60.4 and 56.6). On impacted teeth, caries and
periapical lesions the seed ranges of the two initialisations overlap. Periapical lesions have
only 9 evaluation boxes, so their AP moves by several points between seeds of the same
initialisation (25.9 and 17.4 for COCO). With 50 evaluation images and two seeds per arm, these
per-class values are a description of where the mean change of \mainref{sec:transfer}{Sec.~5.3}
comes from, not separate findings.

\section{Model cards for the reference models}
\label{sec:app_cards}
We release one reference model per task. Following model cards~\cite{mitchell2019model}, this
section states what each model is, what it was trained and evaluated on, and where it fails.
The selected families and scores are filled from the result files, so they match the main
results (\mainref{tab:det}{Tab.~4}).

\begin{table*}[t]
\centering\scriptsize
\setlength{\tabcolsep}{3pt}
\caption{\textbf{Model cards} of the four reference models. Scores are on the copy-free test split of each task (\%). All models are research artefacts and are not intended for clinical use.}
\label{tab:app_cards}
\begin{tabularx}{\textwidth}{>{\raggedright\arraybackslash}p{1.2cm}>{\raggedright\arraybackslash}p{2.6cm}>{\raggedright\arraybackslash}p{3.6cm}>{\raggedright\arraybackslash}p{2.3cm}>{\raggedright\arraybackslash}X}
\toprule
Task & Model & Training data and selection & Test score & Known limitations \\
\midrule
IO-CLS & \clsSel & Frozen DINOv2 and ImageNet features with logistic read-outs, plus fine-tuned ConvNeXt-T, on the 2{,}697 IO-CLS training photographs. Ensemble weight \clsCTwoW chosen on validation & \clsSelAP macro-AP, \clsSelAUROC macro-AUROC & Calculus and tooth discoloration are the weakest labels. Tied with \clsTies. Photographs of unknown origin and device \\
IO-DET & \ioDetSel (COCO init.) & 963 IO-DET training photographs, 40 passes at 640 pixels, best validation fitness & \ioDetMap mAP$_{50:95}$, \ioDetMapFifty mAP$_{50}$ & Tied with the other YOLO11 size. Validation and test disagree on gingivitis. Small, low-resolution photographs \\
PX-DET & \pxDetSel (COCO init.) & 4{,}150 canonical training radiographs, 20 passes at 640 pixels, best validation fitness & \pxDetMap mAP$_{50:95}$, \pxDetMapFifty mAP$_{50}$ & Near-zero AP on tail classes and low AP on caries and periapical lesions. Trained at 640 pixels on 1{,}615-pixel-wide radiographs \\
PX-SEG & \pxSegSel (COCO init.) & 3{,}710 training radiographs with polygon outlines, 20 passes at 640 pixels, best validation fitness & \pxSegMap mask mAP$_{50:95}$, \pxSegMapFifty mask mAP$_{50}$ & Masks below boxes for nearly every class. No anatomy class in test. Pathology masks near zero \\
\bottomrule
\end{tabularx}
\end{table*}

\paragraph{Intended use.}
The models are baselines for research on dental vision: a starting point to compare new methods
on \name, to initialise models for other panoramic datasets as in the DENTEX experiment, and to
study the effect of copies and label noise. They are not medical devices, were not validated by
clinicians, and must not be used to make or support a decision about a patient.

\begin{figure*}[!htbp]
\centering
\includegraphics[width=\linewidth]{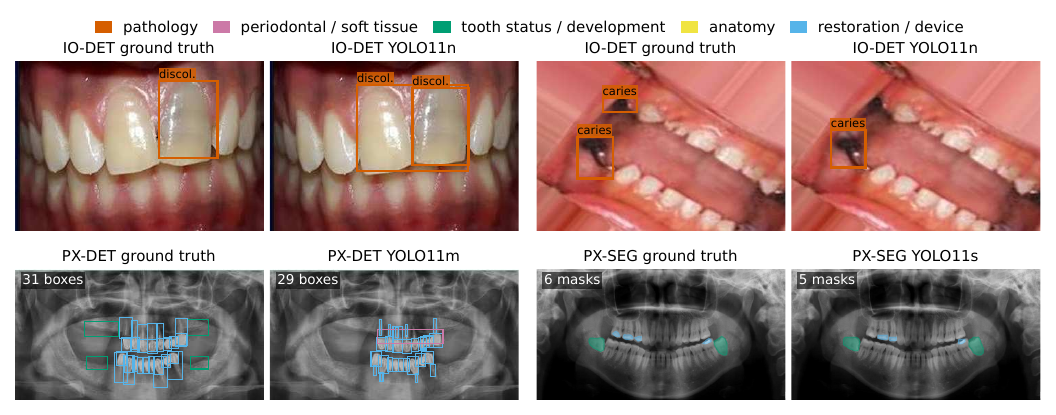}
\caption{\textbf{Reference models on \name test images.} Ground truth (left of each pair) and predictions at confidence 0.25 (right) of the released IO-DET YOLO11n, PX-DET YOLO11m and PX-SEG YOLO11s weights (seed 0), coloured by clinical family. Test images were drawn in a seeded random order among those without detected text, not by prediction quality. No shown image has burned-in patient text, and no file name is used.}
\label{fig:supp_pred}
\end{figure*}

\Cref{fig:supp_pred} shows the predictions of three reference models on test images.

\paragraph{Factors and evaluation data.}
The training and test images come from two community releases with no documented population,
device, site or annotation protocol (\cref{sec:datasheet}). Scores therefore describe agreement
with the release labels on held-out lineages of the same releases, and they say nothing about
performance on a clinical population. The only external evaluation is DENTEX, on which only the
PX-DET initialisation was tested.

\paragraph{Ethical considerations.}
Some panoramic file names upstream contain apparent personal names, and some radiographs carry
burned-in text. The released weights were trained on these images, and we did not test whether they
retain any of this text. We release the weights under the AGPL-3.0 licence of the training code
with the statement that they are for research only.

\paragraph{Caveats.}
Model sizes were set by a single GPU with 16\,GB of memory, so the reference models may not be the strongest models
the data can support. A larger detector, a higher input size or a longer schedule may raise the
dense scores (YOLO11m scores above YOLO11s on PX-DET test but not on PX-SEG), and the fine-tuning
curves suggest that the ViT-S/14 schedule was short
(\cref{sec:app_results}).

\section{Limitations and threats to validity}
\label{sec:app_limits}
\name removes the copies it can find and documents what it cannot fix. This section lists the
threats that remain, in the order in which they affect a user of the benchmark.

\paragraph{Lineages are not patients.}
Neither source ships patient identifiers, so \name splits copies of one image, not images of
one patient. Two different radiographs of the same patient, taken on different days, are
separate lineages unless the graph links them, and they can fall on both sides of a split. The
leakage we remove is the copy leakage measured in \mainref{tab:audit}{Tab.~3}, which reaches most
evaluation images of the shipped splits. Patient-level leakage cannot be measured on these
sources.

\paragraph{Copies the graph misses.}
The lineage graph links exact, re-exported, registered and embedding-similar copies. A copy that
was cropped hard, mirrored and recoloured beyond the calibrated thresholds would be missed, and
the reported 0.0\% contamination covers only detected copies (\cref{sec:app_linking}). The
planted-copy test and the separation of random and known-copy pairs in \cref{tab:app_linkqc}
bound this risk for the transformations we planted, not for every possible edit.

\paragraph{Label quality.}
We map labels but do not relabel images. The intraoral folders are not mutually exclusive, 79
exact-duplicate groups of the detection subset carried conflicting boxes, and no source documents
its annotators or protocol. Our random image grids (2 of 18 panoramic test images with burned-in
text, 1 of 8 IO-DET images with a watermark, 6 of 16 IO-CLS images rotated or augmented-looking)
are a spot check, not a clinical review. Low scores on pathologies may partly reflect label noise,
and a clinician-adjudicated test subset is the most useful next step.

\paragraph{Scope of the sources.}
This version unifies two community releases. The other datasets of \cref{tab:app_survey} are not
merged, and several of them would add modalities, institutions or clinical label schemes. The
taxonomy is designed to grow: a new source adds rows to \cref{tab:taxonomy}, and its files join
the lineage graph before any split is drawn.

\paragraph{Provenance and licences.}
Neither release documents its upstream sources, consent or a clear licence
(\cref{sec:licence}), so we release a build kit instead of images. If an upstream page changes or
disappears, the manifests show which files are missing, but the dataset cannot then be rebuilt in
full. The licence questions we could not resolve from public metadata are listed for the rights
holders in the code release.

\paragraph{Compute and seeds.}
All models were trained on a single GPU with 16\,GB of memory. Model size, input size and schedule were set by
that budget (\cref{tab:app_speed}), dense families have one or two seeds, and RT-DETR-l was
planned but not run. Seed variation is reported wherever two seeds exist, and the frozen claim
rule turns overlapping seed ranges into ties. Some amendments of the plan were made after test
scores were known; they are dated in \cref{sec:training} so that readers can discount them.

\paragraph{External evaluation.}
The only external benchmark is DENTEX, evaluated on its 50 official validation images because its
test labels follow a different clinical scheme. The transfer result is therefore a direction, as
stated in \mainref{sec:transfer}{Sec.~5.3}, and it covers only panoramic detection.

\paragraph{Broader impact.}
Copy-free splits make dental benchmark numbers more trustworthy, and the audit shows how far
leaked splits can mislead. The risks are privacy and misuse. Some upstream file names and images
carry personal information, so the build kit stores content hashes only and never a file name.
Models trained on \name are research baselines from data of unknown clinical origin, and a score
on \name is not evidence of clinical performance.

\section{Building \name}
\label{sec:supp_build}
Code, result files and the build kit (manifests, splits, labels) are available at
\url{https://github.com/Zangir/dentunity}. They let any user rebuild the dataset without receiving an image from
us. The reference model weights are also in the repository
(\texttt{weights/}, AGPL-3.0). The build kit is released under CC BY-NC 4.0 and the
code under MIT (\cref{sec:datasheet}).
\begin{enumerate}[leftmargin=*,nosep]
\item Download the two upstream releases from their public pages under their own terms.
\item Run the inventory script. It hashes every file and matches it to the sha256
manifests, and it reports any file that is missing or changed upstream.
\item Run the build script. It writes the unified labels, the lineage ids and the splits as
YOLO trees and CSV manifests, with optional re-exports on the training side only.
\item Run the evaluation script on a model's predictions to obtain the metrics of the paper.
\end{enumerate}
The manifests store, per image, the content hash, task, split, lineage id, image size and
unified class ids. They never store an original file name, so no personal identifier
leaves the upstream pages.

\section{Post-plan analyses}
\label{sec:supp_postplan}
The analyses in this section were added after the plan was frozen and after all
registered results were reported. Each one was added to the released plan
(\texttt{plan.json}) as a dated amendment before it was run. They change no number, table or figure above. Intervals are 95\% percentile intervals
from a paired image bootstrap with 2{,}000 resamples. Each per-image recomputation reproduces
the reported mAP of its model exactly.

\begin{figure}[!htbp]
\centering
\includegraphics[width=\linewidth]{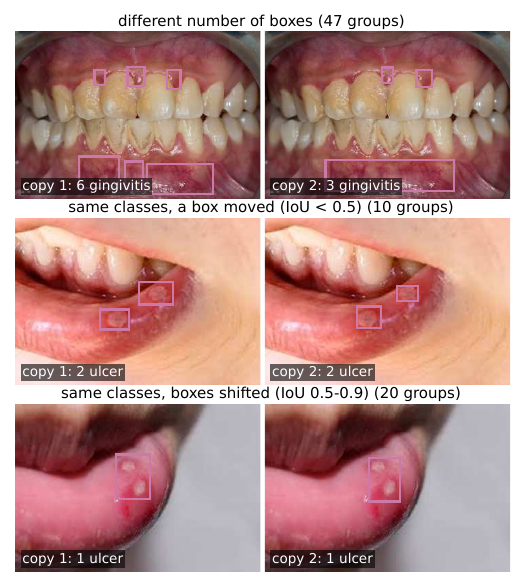}
\caption{\textbf{Label conflicts among byte-identical IO-DET copies.} Each row shows two files with the same sha256 and the boxes each file ships with; the header gives the conflict type and its number of groups (\cref{tab:pp_conflict}). No shown image has burned-in patient text, and no file name is used.}
\label{fig:supp_conflict}
\end{figure}

\paragraph{Label conflicts among exact copies in IO-DET.}
Of the 101 groups of byte-identical files in the IO-DET source, 79 carry
different box lists on their copies (\cref{tab:pp_conflict}). We give each conflicting group one
type, checked in a fixed order over all pairs of its copies: the number of boxes differs; else
the class lists differ; else, after optimal same-class matching, some box has IoU below 0.5;
else the smallest matched IoU lies between 0.5 and 0.9. Most groups differ in the number of
boxes (47). Counting every type a group shows over its pairs, 47 groups differ in count,
17 contain a box matched below IoU 0.5 and 2 differ in class. \name keeps one copy per group
(the one with the most boxes) and does not adjudicate the conflict. The kept copies fall into
the train, validation and test splits as 67/5/7. \Cref{fig:supp_conflict} shows three groups.

\begin{table}[!htbp]
\centering\small
\setlength{\tabcolsep}{3pt}
\caption{\textbf{Conflict types among the 79 IO-DET exact-duplicate groups with differing
labels}, by the \name split of the kept copy. Each group has one type, assigned in the row order.}
\label{tab:pp_conflict}
\begin{tabular}{lrrrr}
\toprule
Conflict type & train & val & test & all \\
\midrule
box count differs & 39 & 4 & 4 & 47 \\
same count, class differs & 2 & 0 & 0 & 2 \\
same classes, a box with IoU $<0.5$ & 9 & 0 & 1 & 10 \\
same classes, min IoU 0.5--0.9 & 17 & 1 & 2 & 20 \\
same classes, all IoU $\geq 0.9$ & 0 & 0 & 0 & 0 \\
\midrule
all conflicting groups & 67 & 5 & 7 & 79 \\
\bottomrule
\end{tabular}
\end{table}

To see whether the 7 conflicting test images move the IO-DET result, we evaluated the
validation-selected YOLO11n models (seed 0 is the released weight) on all 273 test images and
on the 266 others, with no retraining (\cref{tab:pp_conflict_map}). The kept copies of
these images hold 26 of the test boxes. Without them, mAP rises by less than one point
for both seeds, and every interval of the difference includes zero.

\begin{table}[!htbp]
\centering\small
\setlength{\tabcolsep}{2.5pt}
\caption{\textbf{IO-DET test mAP (\%) with and without the 7 test images from conflicting
duplicate groups}, YOLO11n (validation-selected family), existing weights. $\Delta$ = all minus
without, with its 95\% paired image-bootstrap interval.}
\label{tab:pp_conflict_map}
\begin{tabular}{llccc}
\toprule
Seed & Metric & all 273 & without 7 & $\Delta$ [95\% CI] \\
\midrule
0 & mAP$_{50:95}$ & 14.4 & 14.9 & $-$0.4 [$-$1.2, +0.2] \\
 & mAP$_{50}$ & 35.1 & 35.8 & $-$0.7 [$-$2.0, +0.4] \\
1 & mAP$_{50:95}$ & 15.1 & 15.6 & $-$0.5 [$-$1.4, +0.2] \\
 & mAP$_{50}$ & 36.8 & 37.6 & $-$0.8 [$-$2.3, +0.3] \\
\bottomrule
\end{tabular}
\end{table}

\paragraph{DENTEX transfer: intervals.}
\Cref{tab:supp_dentex} reports two seeds per initialisation. We add a paired image-bootstrap
interval for the difference on the 50 evaluation images, with the same runs and recipe (YOLO11s,
640 pixels, 40 epochs, batch 8, last checkpoint).
With the two existing seeds, \name initialisation is ahead by +2.6 mAP$_{50:95}$ points [$-$0.6, +6.0], an interval that includes zero, and by +5.7 mAP$_{50}$ points [+1.1, +11.1]. Per seed, the mAP$_{50:95}$ difference is +0.6 [$-$5.8, +5.4] for seed 0 and +4.7 [+0.8, +9.5] for seed 1.

\begin{table}[!htbp]
\centering\small
\setlength{\tabcolsep}{3pt}
\caption{\textbf{DENTEX, 2 seeds per initialisation}: box mAP$_{50:95}$ (\%) on the 50 evaluation images and the
paired difference \name minus COCO with its 95\% image-bootstrap interval. Seeds 0--1 are the
runs of \cref{tab:supp_dentex}.}
\label{tab:pp_dentex}
\begin{tabular}{lccc}
\toprule
Seed & COCO & \name & $\Delta$ [95\% CI] \\
\midrule
0 & 39.0 & 39.6 & +0.6 [$-$5.8, +5.4] \\
1 & 36.7 & 41.4 & +4.7 [+0.8, +9.5] \\
\midrule
mean & 37.9 & 40.5 & +2.6 [$-$0.6, +6.0] \\
mean mAP$_{50}$ & 55.1 & 60.7 & +5.7 [+1.1, +11.1] \\
\bottomrule
\end{tabular}
\end{table}

\paragraph{RT-DETR-l on IO-DET.}
RT-DETR-l was planned for PX-DET and dropped because it exceeded the memory cap at batch 4
(\cref{sec:training}). On request we trained it on IO-DET, the smallest detection task, with the
YOLO11 protocol where the hardware allows: the same splits, 640 pixels, 40 epochs, COCO initialisation, the checkpoint with
the best validation fitness and one test evaluation, but batch 2 instead of 8 and full precision,
because mixed precision is not available on our accelerator and larger batches exceed its
memory cap. One seed was run. It reaches 15.0 test mAP$_{50:95}$ and 37.3 mAP$_{50}$ (validation 13.1 and 33.0). Against the released YOLO11n (seed 0) on the same test images, the difference is +0.6 mAP$_{50:95}$ points [$-$1.8, +2.9]. Peak accelerator memory was 4.1\,GB. It used batch 2, so it is not a like-for-like comparison with the YOLO11 runs at batch 8.

\paragraph{Same-patient candidates across the panoramic splits.}
Copy links cannot detect two different radiographs of the same patient. As a bound on how
often such pairs could cross the splits, we counted cross-split pairs of canonical panoramic
images whose linking similarity lies just below the copy threshold, in $[0.95, 0.981)$
(\cref{tab:pp_patient}). On its own this band says little: radiographs look alike to the
descriptor, and 28.4\% of all test--train pairs fall in it. Even above the
threshold, 0.09\% of the test--train pairs reach 0.981, close to the random-pair rate that sets the
threshold, and none of these pairs is a link, since links also require mutual nearest neighbours.
We therefore apply the link rule except for the threshold: a pair is a candidate if the two
images are mutual top-3 nearest neighbours with similarity in $[0.95, 0.981)$. Under this rule,
89 of the 1{,}186 canonical test images and 34 of the 593 validation images have a candidate
partner in training. These are candidates only. They may be the same patient at another visit,
or different patients with similar anatomy; no identity information or clinical check was used,
and we did not inspect the images.

\begin{table}[!htbp]
\centering\small
\setlength{\tabcolsep}{2.5pt}
\caption{\textbf{Cross-split panoramic pairs near the copy threshold} (canonical images; train 4{,}150,
validation 593, test 1{,}186). Band = similarity in $[0.95, 0.981)$. Candidates =
band pairs, over all files including re-exports, that are mutual top-3 nearest neighbours;
images = evaluation images (copy families, i.e.\ a canonical image with its re-exports)
with at least one candidate. Counts only; not confirmed same-patient pairs.}
\label{tab:pp_patient}
\begin{tabular}{lrrrr}
\toprule
Splits & band pairs & $\geq$0.981 pairs & candidates & images \\
\midrule
val--train & 667{,}766 & 1{,}853 & 71 & 34 \\
test--train & 1{,}396{,}154 & 4{,}250 & 162 & 89 \\
test--val & 195{,}474 & 558 & 23 & 13 \\
\bottomrule
\end{tabular}
\end{table}
\FloatBarrier

\end{document}